%% file: main.tex
\pdfoutput=1
\documentclass[10pt,twocolumn,letterpaper]{article}

\usepackage[pagenumbers]{cvpr}

\input{preamble}

\usepackage{bibunits}%

\definecolor{cvprblue}{rgb}{0.21,0.49,0.74}
\usepackage[pagebackref,breaklinks,colorlinks,allcolors=cvprblue]{hyperref}

\def\confName{CVPR}
\def\confYear{2027}

\title{Interpreting and Steering Visual Tokens \\ through the Verbal Workspace of Vision-Language Models}

\author{Noah St\"auble \qquad Tommaso Felice Banfi \qquad Stefano Marin\\
European Organization for Nuclear Research (CERN)\\
{\tt\small \{noah.julian.stauble, tommaso.felice.banfi, stefano.marin\}@cern.ch}}

\begin{document}
\twocolumn[{%
\renewcommand\twocolumn[1][]{#1}%
\maketitle
\begin{center}
\input{figs/fig1_teaser_arxiv}%
\captionsetup{type=figure}\caption{\textbf{Visual tokens hold words.} A text-fitted J-lens reads the visual tokens of Qwen3.5-4B.
\textbf{Left:} patches that name an object (local, sharp) or describe the whole image (global, blurred).
\textbf{Middle:} only the J-lens names what a patch holds (\emph{nose}; \emph{cute}, \emph{lovely}), unlike baseline approaches.
\textbf{Right:} across layers the guess for the red bars moves from \emph{rope} to \emph{cables}, and relational words (\emph{parallel}) describe both bars.}
\label{fig:patches}
\end{center}
\vspace{0.5em}
}]
\input{sec/0_abstract}
\input{sec/1_intro}
\input{sec/2_related}
\input{sec/3_method}
\input{sec/4_reading}
\input{sec/5_writing}
\input{sec/6_discussion}

\section*{LLM Usage Statement}
\edit{The authors used Claude Code to implement planned experiments, to check language and paper formatting, and to search related work.} J-lens readouts were sorted into categories with Claude Opus 5.5, followed by human validation. The authors take responsibility for the content of this paper.

{
    \small
    \bibliographystyle{ieeenat_fullname}
    \phantomsection\label{sec:refs}%
    \bibliography{references}
    \makeatletter\xdef\mainbibsize{\the\c@NAT@ctr}\makeatother%
}

\input{sec/X_suppl}

\end{document}

%% file: preamble.tex
\DeclareRobustCommand{\edit}[1]{#1}%

\usepackage{microtype}

\usepackage{float}
\usepackage{array}
\usepackage{CJKutf8}
\usepackage{tikz}
\usetikzlibrary{calc,arrows.meta,shadows}
\usepackage{pgfplots}\pgfplotsset{compat=1.18}

\usepackage{needspace}
\usepackage[most]{tcolorbox}
\tcbuselibrary{skins}
\definecolor{psiorange}{HTML}{E8672F}\definecolor{baseblue}{HTML}{2A6FDB}\definecolor{okgreen}{HTML}{2E8B57}
\tcbset{calloutbase/.style={enhanced,breakable=false,boxrule=0pt,arc=0pt,left=2.5mm,right=2mm,top=0.8mm,bottom=0.8mm,
  fontupper=\small,before skip=5pt,after skip=5pt,before={\par\Needspace{4\baselineskip}\noindent}}}
\newcounter{finding}
\newtcolorbox{finding}{calloutbase,colback=okgreen!6,colframe=okgreen!6,borderline west={2.2pt}{0pt}{okgreen},
  before upper={\refstepcounter{finding}\textcolor{okgreen}{\bfseries Finding~\thefinding.}\enspace}}
\newtcolorbox{pitfall}{calloutbase,colback=psiorange!6,colframe=psiorange!6,borderline west={2.2pt}{0pt}{psiorange},
  before upper={\textcolor{psiorange}{\bfseries Pitfall.}\enspace}}
\newtcolorbox{question}{calloutbase,colback=baseblue!6,colframe=baseblue!6,borderline west={2.2pt}{0pt}{baseblue},
  before upper={\textcolor{baseblue}{\bfseries Question.}\enspace}}

\newcommand{\ci}[2]{\,[\ensuremath{#1},\,\ensuremath{#2}]}
\usepackage{colortbl}
\usepackage{pifont}%
\definecolor{nored}{HTML}{C0392B}\definecolor{partorange}{HTML}{D98E04}
\newcommand{\cmark}{\textcolor{okgreen}{\ding{51}}}%
\newcommand{\xmark}{\textcolor{nored}{\ding{55}}}%
\newcommand{\pmark}{\textcolor{partorange}{$\boldsymbol{\sim}$}}%
\newcommand{\nmark}{\textcolor{gray!70}{--}}%
\DeclareCaptionFont{regen}{\color{red}}

\newcommand{\cellbest}{\cellcolor{okgreen!16}}
\newcommand{\cellloss}{\cellcolor{psiorange!16}}
\newcommand{\cig}[2]{\textcolor{black!55}{[$#1$,\,$#2$]}}
\newcommand{\fillup}{\rule{0pt}{\dimexpr\ht\strutbox+\belowrulesep\relax}}
\newcommand{\filldown}{\rule[-\dimexpr\dp\strutbox+\aboverulesep\relax]{0pt}{\dimexpr\dp\strutbox+\aboverulesep\relax}}
\makeatletter
\newcommand{\cellflush}[1]{#1\expandafter\gdef\expandafter\CT@cell@color\expandafter{\CT@cell@color\@tempdimc\z@}}
\makeatother

%% file: figs/fig1_teaser_arxiv.tex
\definecolor{fLocal}{HTML}{D6247F}
\definecolor{fFlow}{HTML}{D69000}
\definecolor{fGlobal}{HTML}{5F6672}
\definecolor{fInk}{HTML}{2B2F36}
\definecolor{fMute}{HTML}{646A73}
\definecolor{fLine}{HTML}{E3E5E9}
\definecolor{fBg}{HTML}{C9CCD0}
\begin{tikzpicture}[x=1cm, y=1cm, font=\sffamily, text=fInk,
    card/.style={draw=fLine, line width=0.5pt, fill=white, rounded corners=5pt,
                 drop shadow={opacity=0.10, shadow xshift=0.3pt, shadow yshift=-0.7pt}},
    body/.style={anchor=west, inner sep=0pt, text=black, font=\sffamily\fontsize{6.5}{7.5}\selectfont},
    base/.style={anchor=west, inner sep=0pt, text=fMute, font=\sffamily\fontsize{6.1}{7}\selectfont},
    colhead/.style={anchor=west, inner sep=0pt, text=black, font=\sffamily\fontsize{6.2}{7}\selectfont},
    legend/.style={anchor=west, inner sep=0pt, text=fInk, font=\sffamily\fontsize{6.5}{7.5}\selectfont},
    title/.style={anchor=west, inner sep=0pt, font=\sffamily\bfseries\fontsize{7.4}{8.5}\selectfont},
    pill/.style={rounded corners=3.2pt, inner xsep=3pt, inner ysep=1.6pt, font=\sffamily\bfseries\fontsize{6}{6.5}\selectfont},
    chip/.style={rounded corners=5pt, fill=fFlow!18, minimum width=1.17cm, minimum height=0.38cm,
                 inner sep=1pt, text height=0.19cm, text depth=0.055cm, text=black, font=\sffamily\fontsize{6.4}{7.5}\selectfont},
    newchip/.style={chip, draw=fFlow, line width=0.6pt},
    chip1/.style={chip, font=\sffamily\bfseries\fontsize{6.4}{7.5}\selectfont},
    junk/.style={chip, fill=none, draw=fMute!45, line width=0.5pt, dash pattern=on 1.5pt off 1pt,
                 text=fMute, font=\ttfamily\fontsize{6}{7}\selectfont},
    globalgroup/.style={draw=fGlobal!85, line width=0.6pt, dash pattern=on 1.8pt off 1.2pt, rounded corners=1.5pt},
    flow/.style={-{Stealth[length=2.8pt, width=2.4pt]}, line width=0.45pt, draw=fMute},
  ]
\def\tr#1{\raisebox{2.4pt}{\mdseries\fontsize{5.5}{5.5}\selectfont #1}}
\ifdefined\teaserH\let\Hc\teaserH\else\def\Hc{6.03}\fi
\def\fx{12.2}\def\fw{4.75}
\def\imgx{0.15}\def\imgy{1.05}\pgfmathsetmacro{\S}{\Hc-1.80}
\pgfmathsetmacro{\Wa}{\S+2*\imgx}
\draw[card, draw=fMute!70, line width=0.7pt] (0,0) rectangle (\Wa,\Hc);
\pgfmathsetmacro{\p}{\S/14}
\newcommand{\pll}[2]{({\imgx+(#2)*\p},{\imgy+\S-((#1)+1)*\p})}
\node[font=\rmfamily\itshape\fontsize{7.8}{9}\selectfont, anchor=base] at ({\Wa/2},{\imgy+\S+0.40}) {``I saw a cat at the park yesterday};
\node[font=\ttfamily\fontsize{6.4}{7}\selectfont, text=fMute, anchor=base] at ({\Wa/2},{\imgy+\S+0.135}) {<|vision\_start|>};
\begin{scope}
  \clip[rounded corners=6pt] (\imgx,\imgy) rectangle ++(\S,\S);
  \node[anchor=south west, inner sep=0pt] at (\imgx,\imgy) {\includegraphics[width=\S cm, height=\S cm]{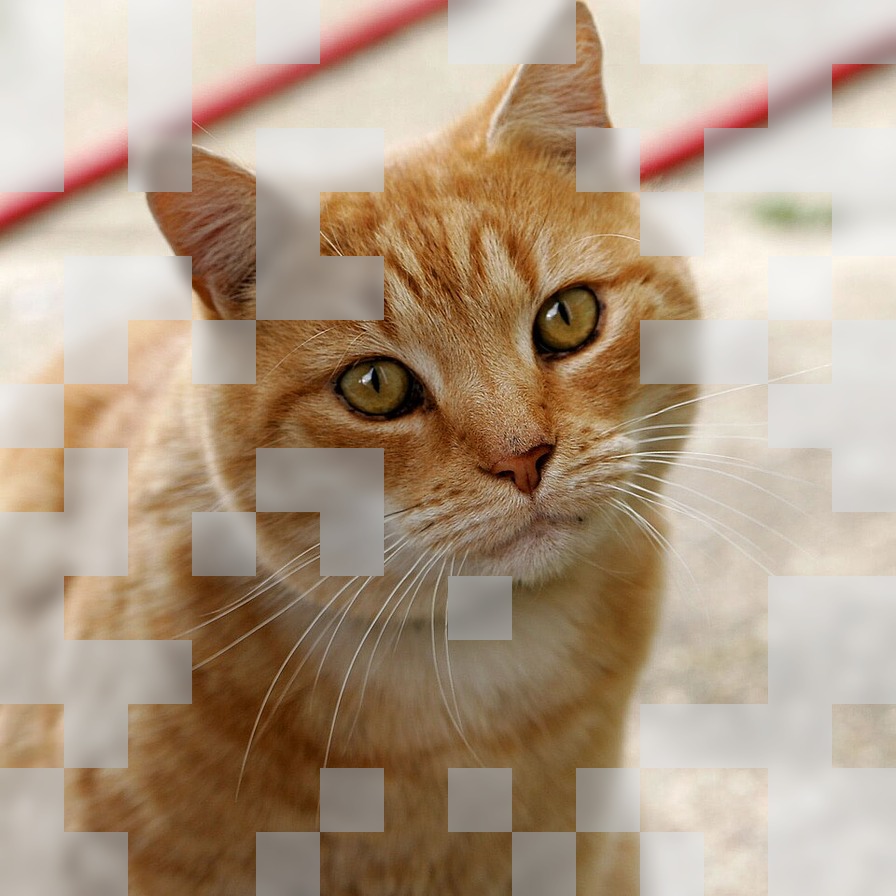}};
  \foreach \i in {1,...,13} {
    \draw[white, opacity=0.45, line width=0.2pt] ({\imgx+\i*\p},\imgy) -- ++(0,\S);
    \draw[white, opacity=0.45, line width=0.2pt] (\imgx,{\imgy+\i*\p}) -- ++(\S,0);
  }
\end{scope}
\begin{scope}[shift={(\imgx,\imgy)}, scale={\S/4.5}, shift={(-0.15,-1.52)}]
\input{figs/fig1_global_regions}
\end{scope}
\foreach \r/\c/\col in {9/12/fGlobal, 7/8/fLocal, 2/1/fFlow} {
  \draw[white, line width=3pt, rounded corners=1.8pt] \pll{\r}{\c} rectangle ++(\p,\p);
  \draw[\col, line width=1.5pt, rounded corners=1.8pt] \pll{\r}{\c} rectangle ++(\p,\p);
}
\node[anchor=base, inner sep=0pt] at ({\Wa/2},0.69)
  {{\ttfamily\fontsize{6.4}{7}\selectfont\color{fMute}<|vision\_end|>}\ {\rmfamily\itshape\fontsize{7.8}{9}\selectfont and it purred at me.''}};
\node[anchor=center, inner sep=0pt, font=\sffamily\fontsize{6.8}{7.5}\selectfont, text=fMute] at ({\Wa/2},0.27) {%
  patch type:\enspace
  \tikz[baseline=0.035cm]{\clip[rounded corners=1.4pt] (0,0) rectangle (0.21,0.21);
    \node[anchor=south west, inner sep=0pt] at (-0.525,-0.735) {\includegraphics[width=1.47cm]{figs/fig1_cat_lg.jpg}};}%
  \,{\bfseries\fontsize{7.6}{8}\selectfont\color{fLocal}Local}\enspace
  \tikz[baseline=0.035cm]{\fill[fBg, rounded corners=1.4pt] (0,0) rectangle (0.21,0.21);
    \draw[globalgroup] (0,0) rectangle (0.21,0.21);}%
  \,{\bfseries\fontsize{7.6}{8}\selectfont\color{fGlobal}Global}};
\pgfmathsetmacro{\cx}{\Wa+0.5}\pgfmathsetmacro{\cw}{\fx-0.35-\cx}
\pgfmathsetmacro{\e}{\cw-6.55}
\def\ca{0.15}\def\cb{0.84}\pgfmathsetmacro{\cc}{1.83+0.125*\e}
\pgfmathsetmacro{\cd}{2.84+0.4*\e}\pgfmathsetmacro{\ce}{3.91+0.65*\e}\pgfmathsetmacro{\cf}{5.48+0.92*\e}
\def\hh{0.78}\def\bp{0.08}\def\gap{0.24}
\pgfmathsetmacro{\rh}{((\Hc-\gap)/2-\hh-\bp)/5}
\def\phcol{fMute}
\newcommand{\lenscard}[4]{%
  \def\ty{#1}%
  \pgfmathsetmacro{\tb}{#1-\hh-5*\rh-\bp}%
  \draw[card, draw=#2, line width=0.9pt] (\cx,\tb) rectangle ++(\cw,{#1-\tb});
  \fill[#2!9, rounded corners=3pt] ({\cx+\cd-0.12},{\tb+0.07}) rectangle ({\cx+\cw-0.08},{#1-0.46});
  \draw[#2, line width=1.3pt, rounded corners=1pt] ({\cx+0.18},{#1-0.34}) rectangle ++(0.18,0.18);
  \node[title, text=#2] at ({\cx+0.47},{#1-0.25}) {#3};
  \node[pill, fill=#2, text=white, anchor=east] at ({\cx+\cw-0.15},{#1-0.25}) {#4};
  \node[colhead, anchor=base west] at ({\cx+\ca},{#1-0.68}) {layer};
  \node[colhead, anchor=base west] at ({\cx+\cb},{#1-0.68}) {logit lens};
  \node[colhead, anchor=base west] at ({\cx+\cc},{#1-0.68}) {neurons};
  \node[colhead, anchor=base, font=\sffamily\bfseries\fontsize{6.9}{8}\selectfont] at ({\cx+(\cd-0.12+\cw-0.08)/2},{#1-0.68}) {J-lens};
  \draw[fLine, line width=0.4pt] ({\cx+\cb-0.07},{\tb+0.1}) -- ({\cx+\cb-0.07},{#1-0.54});
}
\newcommand{\lensrow}[7]{%
  \pgfmathsetmacro{\ry}{\ty-\hh-(#1+0.5)*\rh-0.075}%
  \node[body, anchor=base west] at ({\cx+\ca},\ry) {#2};
  \node[base, text=\phcol, anchor=base west] at ({\cx+\cb},\ry) {#3};
  \node[base, text=\phcol, anchor=base west] at ({\cx+\cc},\ry) {#4};
  \node[body, anchor=base west, font=\sffamily\bfseries\fontsize{6.5}{7.5}\selectfont] at ({\cx+\cd},\ry) {#5};
  \node[body, anchor=base west] at ({\cx+\ce},\ry) {#6};
  \node[body, anchor=base west] at ({\cx+\cf},\ry) {#7};
}
\pgfmathsetmacro{\Tb}{\Hc-\hh-5*\rh-\bp-\gap}
\lenscard{\Hc}{fLocal}{patch (7,8)}{local}
\lensrow{0}{3}{inator}{isen}{spit}{release date\tr{zh}}{half\tr{zh}}
\lensrow{1}{11}{shine\tr{zh}}{pery}{nose}{\textless{}P}{sniff\tr{zh}}
\lensrow{2}{19}{top\tr{zh}}{rise\tr{ar}}{redd}{-tip}{small\tr{zh}}
\lensrow{3}{27}{tiny\tr{zh}}{incontro}{pink}{nose\tr{zh}}{tiny\tr{zh}}
\lensrow{4}{31}{pink}{what\tr{ru}}{pink}{small}{nose}
\lenscard{\Tb}{fGlobal}{patch (9,12)}{global}
\lensrow{0}{3}{inan}{determ}{tunnel}{wildflower\tr{zh}}{beant}
\lensrow{1}{11}{anda}{yli}{picture\tr{zh}}{rabbit}{visible\tr{zh}}
\lensrow{2}{19}{brigade\tr{zh}}{oux}{lovely}{picture\tr{zh}}{This}
\lensrow{3}{27}{ask\tr{zh}}{Nice}{cute}{lovely}{picture\tr{zh}}
\lensrow{4}{31}{close}{-c}{cute}{orange}{close}
\newcommand{\link}[4]{%
  \draw[white, line width=2.2pt] #1 .. controls +(#4,0) and +(-0.7,0) .. #2;
  \draw[#3, line width=0.85pt, -{Stealth[length=3.6pt, width=3pt]}] #1 .. controls +(#4,0) and +(-0.7,0) .. #2;
  \fill[#3] #1 circle (1.3pt);}
\link{({\imgx+9*\p},{\imgy+\S-7.5*\p})}{(\cx,{\Hc-1.45})}{fLocal}{1.1}
\link{({\imgx+13*\p},{\imgy+\S-9.5*\p})}{(\cx,{\Tb-1.45})}{fGlobal}{0.6}
\pgfmathsetmacro{\yg}{\Tb+\gap/2}
\draw[white, line width=2.2pt] ({\imgx+2*\p},{\imgy+\S-2.5*\p}) .. controls ({\imgx+3.1},{\imgy+\S-2.5*\p}) and ({\cx-1.1},\yg) .. (\cx,\yg) -- (\fx,\yg);
\draw[fFlow, line width=0.85pt, -{Stealth[length=3.6pt, width=3pt]}]
  ({\imgx+2*\p},{\imgy+\S-2.5*\p}) .. controls ({\imgx+3.1},{\imgy+\S-2.5*\p}) and ({\cx-1.1},\yg) .. (\cx,\yg) -- (\fx,\yg);
\fill[fFlow] ({\imgx+2*\p},{\imgy+\S-2.5*\p}) circle (1.3pt);
\draw[card, draw=fFlow, line width=0.9pt] (\fx,0) rectangle ++(\fw,\Hc);
\draw[fFlow, line width=1.3pt, rounded corners=1pt] ({\fx+0.18},{\Hc-0.34}) rectangle ++(0.18,0.18);
\node[title, text=fFlow!90!black] at ({\fx+0.47},{\Hc-0.25}) {patch (2,1)};
\node[pill, fill=fLocal, text=white, anchor=east] at ({\fx+\fw-0.15},{\Hc-0.25}) {local};
\def\la{13.38}\def\lb{14.69}\def\lc{15.96}
\def\ye{1.42}\pgfmathsetmacro{\ya}{\Hc-1.20}\pgfmathsetmacro{\st}{(\ya-\ye)/4}
\pgfmathsetmacro{\yb}{\ya-\st}\pgfmathsetmacro{\yc}{\ya-2*\st}\pgfmathsetmacro{\yd}{\ya-3*\st}
\node[inner sep=0pt, text=black, font=\sffamily\bfseries\fontsize{6.9}{8}\selectfont] at ({(\la+\lc)/2},{\Hc-0.54}) {J-lens};
\foreach \x/\k in {\la/1, \lb/2, \lc/3}
  \node[inner sep=0pt, text=black, font=\sffamily\bfseries\fontsize{6.2}{7}\selectfont] at (\x,{\Hc-0.78}) {\#\k};
\foreach \L/\y in {3/\ya, 11/\yb, 19/\yc, 27/\yd, 31/\ye}
  \node[body, anchor=center] at ({\fx+0.33},\y) {\L};
\node[colhead] at ({\fx+0.18},{\Hc-0.78}) {layer};
\node[chip1] (a3) at (\la,\ya) {rope\tr{zh}};
\node[chip] (b3) at (\lb,\ya) {red};
\node[junk] (c3) at (\lc,\ya) {",\&};
\node[newchip, chip1] (a11) at (\la,\yb) {lines\tr{zh}};
\node[chip] (b11) at (\lb,\yb) {rods};
\node[junk] (c11) at (\lc,\yb) {<P};
\node[chip1] (a19) at (\la,\yc) {cables};
\node[newchip] (b19) at (\lb,\yc) {two\tr{zh}};
\node[chip] (c19) at (\lc,\yc) {lines\tr{zh}};
\node[chip1, inner xsep=0.08cm] (a27) at (\la,\yd) {two lines\tr{zh}};
\node[chip] (b27) at (\lb,\yd) {cylindrical};
\node[chip] (c27) at (\lc,\yd) {redd};
\node[chip1] (a31) at (\la,\ye) {parallel};
\node[chip] (b31) at (\lb,\ye) {red};
\node[chip] (c31) at (\lc,\ye) {thick};
\colorlet{fIntr}{fFlow!85!black}
\definecolor{fRel}{HTML}{3F6FB5}
\newcommand{\cl}[3]{%
  \draw[white, line width=2pt] (#1.south) .. controls +(0,-0.2) and +(0,0.2) .. (#2.north);
  \draw[flow, draw=#3, line width=0.6pt] (#1.south) .. controls +(0,-0.2) and +(0,0.2) .. (#2.north);}
\cl{a3}{b11}{fIntr} \cl{b11}{a19}{fIntr} \cl{a19}{b27}{fIntr} \cl{b27}{c31}{fIntr}
\cl{a11}{c19}{fRel} \cl{c19}{a27}{fRel} \cl{b19}{a27}{fRel} \cl{a27}{a31}{fRel}
\cl{c27}{b31}{fIntr}
\draw[flow, draw=fIntr, dash pattern=on 1.6pt off 1.1pt, rounded corners=4pt]
  (b3.north) -- ({\lb},{\ya+0.285}) -- ({\lc+0.72},{\ya+0.285}) -- ({\lc+0.72},\yd) -- (c27.east);
\node[rotate=-90, fill=white, inner sep=0.8pt, text=fIntr, font=\sffamily\fontsize{6}{7}\selectfont]
  at ({\lc+0.72},{(\ya+0.285+\yd)/2}) {below top-3};
\newcommand{\leaves}[1]{%
  \draw[fMute!70, line width=0.45pt, dash pattern=on 1pt off 0.8pt] ([xshift=0.38cm]#1.south) -- ++(0,-0.12)
    node[below, inner sep=0.3pt, text=fMute, font=\sffamily\fontsize{6.5}{6.5}\selectfont] {$\times$};}
\leaves{c3} \leaves{c11}
\newcommand{\enters}[1]{%
  \node[circle, fill=fFlow, draw=white, line width=0.6pt, text=white, inner sep=0pt, minimum size=7pt,
        font=\sffamily\bfseries\fontsize{6.2}{6.2}\selectfont] at ([xshift=-1.2pt, yshift=-0.8pt]#1.north east) {+};}
\enters{a11} \enters{b19}
\draw[fLine, line width=0.5pt] ({\fx+0.22},1.07) -- ({\fx+\fw-0.22},1.07);
\node[legend] at ({\fx+0.22},0.85)
  {\tikz[baseline=-0.6ex]\node[circle, fill=fFlow, text=white, inner sep=0pt, minimum size=7pt, font=\sffamily\bfseries\fontsize{6.2}{6.2}\selectfont]{+};\,enters\quad
   $\times$\,leaves\quad
   \tikz[baseline=-0.55ex]\node[junk, minimum width=0.34cm, minimum height=0.22cm, inner sep=0pt, rounded corners=2pt]{};\,non-verbal};
\node[legend] at ({\fx+0.22},0.53)
  {\tikz[baseline=-0.55ex]\draw[fIntr, line width=1pt] (0,0) -- (0.3,0);\,\textbf{\textcolor{fIntr}{intrinsic}} (object)\quad
   \tikz[baseline=-0.55ex]\draw[fIntr, line width=1pt, dash pattern=on 1.6pt off 1.1pt] (0,0) -- (0.3,0);\,returns};
\node[legend] at ({\fx+0.22},0.24)
  {\tikz[baseline=-0.55ex]\draw[fRel, line width=1pt] (0,0) -- (0.3,0);\,\textbf{\textcolor{fRel}{relational}} (neighbors)};
\pgfresetboundingbox
\path (-0.03,-0.055) rectangle ({\fx+\fw+0.03},{\Hc+0.02});
\end{tikzpicture}

%% file: figs/fig1_global_regions.tex
\draw[globalgroup] (4.042,4.056) -- (4.364,4.056) -- (4.364,4.378) -- (4.615,4.378) -- (4.615,3.484) -- (4.364,3.484) -- (4.364,3.805) -- (4.042,3.805) -- cycle;
\draw[globalgroup] (3.972,4.126) -- (3.399,4.126) -- (3.399,4.378) -- (3.972,4.378) -- cycle;
\draw[globalgroup] (2.435,2.128) -- (2.686,2.128) -- (2.686,1.876) -- (2.435,1.876) -- cycle;
\draw[globalgroup] (2.756,1.806) -- (3.008,1.806) -- (3.008,1.555) -- (2.756,1.555) -- cycle;
\draw[globalgroup] (1.722,5.091) -- (1.722,4.699) -- (2.044,4.699) -- (2.044,4.448) -- (1.471,4.448) -- (1.471,5.342) -- (2.044,5.342) -- (2.044,5.091) -- cycle;
\draw[globalgroup] (4.042,4.699) -- (4.294,4.699) -- (4.294,4.448) -- (4.042,4.448) -- cycle;
\draw[globalgroup] (4.364,4.769) -- (4.364,5.091) -- (3.721,5.091) -- (3.721,5.342) -- (4.042,5.342) -- (4.042,5.734) -- (3.399,5.734) -- (3.399,5.985) -- (4.615,5.985) -- (4.615,5.734) -- (4.294,5.734) -- (4.294,5.342) -- (4.615,5.342) -- (4.615,4.769) -- cycle;
\draw[globalgroup] (3.399,5.021) -- (3.651,5.021) -- (3.651,4.769) -- (3.399,4.769) -- cycle;
\draw[globalgroup] (3.329,5.091) -- (3.078,5.091) -- (3.078,5.342) -- (3.329,5.342) -- cycle;
\draw[globalgroup] (0.758,4.448) -- (0.758,4.126) -- (0.506,4.126) -- (0.506,4.699) -- (1.079,4.699) -- (1.079,4.448) -- cycle;
\draw[globalgroup] (0.436,4.056) -- (0.436,3.805) -- (0.185,3.805) -- (0.185,4.056) -- cycle;
\draw[globalgroup] (0.185,3.414) -- (0.506,3.414) -- (0.506,3.735) -- (0.758,3.735) -- (0.758,3.162) -- (0.436,3.162) -- (0.436,2.771) -- (1.079,2.771) -- (1.079,2.519) -- (0.758,2.519) -- (0.758,2.198) -- (0.506,2.198) -- (0.506,2.519) -- (0.185,2.519) -- cycle;
\draw[globalgroup] (0.828,5.985) -- (1.079,5.985) -- (1.079,5.091) -- (0.828,5.091) -- cycle;
\draw[globalgroup] (1.149,3.414) -- (1.401,3.414) -- (1.401,3.162) -- (1.149,3.162) -- cycle;
\draw[globalgroup] (1.471,3.484) -- (1.471,3.735) -- (2.044,3.735) -- (2.044,3.162) -- (1.792,3.162) -- (1.792,3.484) -- cycle;
\draw[globalgroup] (0.436,5.091) -- (0.185,5.091) -- (0.185,5.985) -- (0.436,5.985) -- cycle;
\draw[globalgroup] (3.008,5.985) -- (3.008,5.734) -- (2.435,5.734) -- (2.435,5.985) -- cycle;
\draw[globalgroup] (4.042,2.449) -- (4.042,3.092) -- (4.615,3.092) -- (4.615,2.519) -- (4.294,2.519) -- (4.294,2.128) -- (4.615,2.128) -- (4.615,1.555) -- (4.042,1.555) -- (4.042,2.198) -- (3.399,2.198) -- (3.399,2.449) -- cycle;
\draw[globalgroup] (3.078,1.876) -- (3.078,2.128) -- (3.329,2.128) -- (3.329,1.876) -- cycle;
\draw[globalgroup] (0.185,2.128) -- (0.436,2.128) -- (0.436,1.806) -- (0.758,1.806) -- (0.758,1.555) -- (0.185,1.555) -- cycle;
\draw[globalgroup] (1.149,4.378) -- (1.401,4.378) -- (1.401,4.126) -- (1.149,4.126) -- cycle;
\draw[globalgroup] (3.399,1.806) -- (3.651,1.806) -- (3.651,1.555) -- (3.399,1.555) -- cycle;
\draw[globalgroup] (2.435,3.092) -- (2.686,3.092) -- (2.686,2.841) -- (2.435,2.841) -- cycle;
\draw[globalgroup] (1.471,5.985) -- (1.722,5.985) -- (1.722,5.734) -- (1.471,5.734) -- cycle;
\draw[globalgroup] (1.471,1.806) -- (1.722,1.806) -- (1.722,1.555) -- (1.471,1.555) -- cycle;
\draw[globalgroup] (1.792,1.876) -- (1.792,2.128) -- (2.044,2.128) -- (2.044,1.876) -- cycle;

%% file: sec/0_abstract.tex
\begin{abstract}
Interpretability tools read and steer language models in their own vocabulary, but the visual tokens of vision-language models (VLMs) have remained opaque to them. We show that a Jacobian lens (J-lens) fitted on text alone decodes the visual tokens of four VLMs. From the early-middle layers on, a patch reads out much like a word, more often than with the logit lens or multimodal neurons. Its J-space, the model's verbal workspace, holds local concepts, present in the patch, or global concepts that describe the whole image, and its readout across layers traces the model's visual reasoning from objects to their appearance and counts. Deleting this J-space takes away much of what the model recognizes in the image and spares object localization. Writing into it makes the model see what is not in the picture, reliably across all visual tokens and locally where the model attends, and swapped concepts carry through later reasoning steps. Every direction comes in closed form from a text-fitted lens, so this steering tool for vision needs no image data or training.
\end{abstract}

%% file: sec/1_intro.tex
\section{Introduction}
\label{sec:intro}

Vision-language models (VLMs) turn an image into a block of visual tokens and process them with the same decoder layers as text. What these tokens represent along the way is not designed by anyone, and an error there propagates silently into every answer. For text tokens, lenses put intermediate activations into words~\cite{nostalgebraist2021logitlens,belrose2023tuned}, and \citet{gurnee2026workspace} recently showed that a Jacobian lens (J-lens) exposes a verbal workspace that language models use to reason. Visual tokens are the hard case for such lenses: they enter the decoder from a vision encoder instead of the word embedding, and they are never decoded into a prediction. Read through their own output, they show words in the last layers (and first, for some models with tied embedding and unembedding) and little in between. We ask whether a lens fitted on text alone reads the visual tokens of a VLM, and whether the model uses what it reads.

The answer to both is yes. The J-lens reads what a token contributes to the outputs of the model at its own and all later positions, which is defined for a visual token even though the token never predicts a word. Read this way, a visual token from the early-middle layers on reads out like a word (\cref{fig:patches}): it names the object it shows or describes the image as a whole, and its readout across layers follows the model as it recognizes objects, describes them and counts them. Deleting these words from the visual tokens takes away much of what the model recognizes while keeping where things are, and writing new ones changes what the model says it sees. Since every direction comes in closed form, a text-fitted lens reads and steers what a VLM sees.

Our contributions are:
\begin{enumerate}[(i),itemsep=1pt,topsep=2pt]
  \item \textbf{A text-fitted lens reads visual tokens.} The J-lens verbalizes the visual tokens of four VLMs from the early-middle layers on, more often than the logit lens and multimodal neurons (\cref{sec:reading_onset}).
  \item \textbf{What visual tokens hold.} Each patch holds local or global concepts, and its local readout traces objects, then appearance, then counts (\cref{sec:local_global,sec:traces}).
  \item \textbf{The workspace is causal and writable.} Deleting it costs $22$ points on visual questions against none for a matched random edit, and ablating, swapping and injecting J-lens vectors changes the answer, through up to two reasoning steps (\cref{sec:deletion,sec:ablation,sec:swap,sec:injection}\edit{, \cref{fig:swap_pop}}).
\end{enumerate}

%% file: sec/2_related.tex
\section{Related Work}
\label{sec:related}

\textbf{Reading intermediate activations in words.}
The logit lens pushes a residual through the unembedding~\cite{nostalgebraist2021logitlens}. It rests on the residual stream keeping the same coordinates across layers and accordingly fails to decode language or visual tokens in the middle layers. The tuned lens learns a translator for every layer~\cite{belrose2023tuned}, which removes the systematic bias of the logit lens but has to be trained for every model. Sparse dictionaries offer a feature-level alternative~\cite{bricken2023monosemantic,templeton2024scaling}: their features are causally effective and can steer language as well as vision-language models~\cite{gan2025textualsteeringvectorsimprove,kravets2026interpretabilitytransferlanguagevision,pach2025sparseautoencoderslearnmonosemantic}, but training them is expensive (Gemma Scope used \edit{over a fifth of GPT-3's training compute}~\cite{lieberum2024gemmascope}), and the features carry no names until annotators or an automated explainer label them. \citet{gurnee2026workspace} replace the learned translator with a corpus-averaged Jacobian and show that the space spanned by the transported token directions, the J-space, behaves as a global workspace for text. We reuse their lens without refitting it and ask whether the same holds for visual tokens.

\textbf{Visual tokens inside VLMs.}
The visual tokens of LLaVA-style VLMs~\cite{liu2023visualinstructiontuning} are produced by a Vision Transformer (ViT)~\cite{dosovitskiy2021vit} and enter the token sequence of a decoder-only transformer at the embedding layer. The encoder is pretrained with contrastive language-image pretraining (CLIP)~\cite{radford2021clip} or its successors SigLIP and SigLIP~2~\cite{zhai2023siglip,tschannen2025siglip2} to place \edit{images} close to the text that describes them. \citet{schwettmann2023multimodal} showed that a text-only transformer fed with image features contains multimodal neurons that respond to visual concepts. Inside VLMs, visual tokens align with the vocabulary across depth and carry localized object information~\cite{neo2024towards,kaduri2025whats}, more so than the logit lens suggests~\cite{krojer2026latentlens}, as expected if models converge on a shared representation across modalities~\cite{wu2024semantic,huh2024platonic}. They are processed mainly in the middle layers~\cite{jiang2025devilsmiddlelayerslarge} and hold linear concept features that can be edited causally~\cite{rajaram2025linesightlinearrepresentations}. The verbalization lens of \citet{feucht2026usingocrheadsverbalize} is the closest predecessor of our work: it transports internal features to the output through \edit{summed} value--output circuits and decodes the middle layers of a VLM better than the logit lens, \edit{without training}. We show that the J-lens reads visual tokens more often still, and that what it reads can also be written. Our split into object-specific local concepts and global concepts held by less expressive patches recalls the registers of ViTs~\cite{darcet2024registers,jiang2025visiontransformersdontneed} and visual attention sinks~\edit{\cite{kang2025sink}}, which carry high-level information about the image~\edit{\cite{luo2025sinksinkvisualinformation}}.

\textbf{Interventions on activations.}
Adding linear directions to the residual stream is well established for steering text models~\cite{turner2023activation,zou2023repe} and, in VLMs, for reducing hallucinations~\cite{jiang2024interpreting,liu2025vti}. \citet{feucht2026usingocrheadsverbalize} swap readable concepts to change the output; we extend this to targeted ablations, swaps that propagate through reasoning, and injections into chosen patches. Changes to the visual input can also be overruled by the language side: shown a counterfactual image such as a dog with five legs, VLMs answer from memorized knowledge although their vision encoder registers the change~\cite{vo2025biased}. Our directions are closed-form rows of the lens, independent of the image, so a named concept can be removed, swapped or injected at chosen patches.

%% file: sec/3_method.tex
\section{Method}
\label{sec:method}

\begin{figure*}[t]
  \centering
  \input{figs/cat_patches}
  \caption{\textbf{What Qwen3.5-4B reads in a photo of a cat, patch by patch.} Each row marks the layers at which a word is among the J-space contents of the numbered patch (darker: higher rank; dotted: a third of the depth).}
  \label{fig:cat_patches}
\end{figure*}
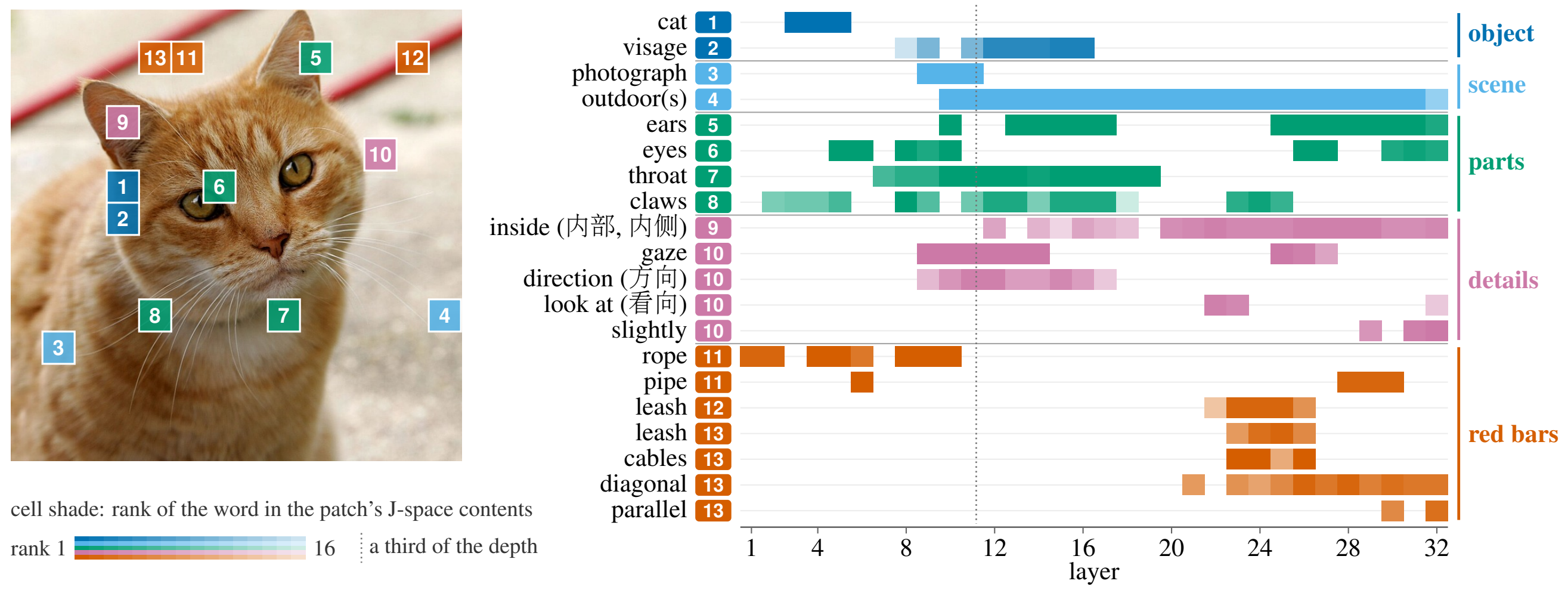

A prompt $(S_t)_{t\leq T}$ is a sequence of positions. At a text position $t \in \mathcal{T} \subseteq \{1,\hdots,T\}$ the input is a token $S_t$ of a vocabulary of size $V$, embedded as $H_0^t = E_{S_t}$ with $E \in \mathbb{R}^{V\times d}$, where $d$ is the width of the model. A ViT~\cite{dosovitskiy2021vit} splits an image into patches, merges neighboring patches and projects each into the embedding space, so that every patch becomes one visual token $H_0^p \in \mathbb{R}^d$ (Qwen3.5-4B: $14\times14 = 196$ tokens for a $448$-pixel image). The visual tokens occupy a block of positions $\mathcal{P}$ disjoint from $\mathcal{T}$ and from there on pass through the same layers as text tokens. $H_l^t$ denotes the residual at position $t$ after layer $l$ of $L$.

\subsection{Reading visual tokens}
\label{sec:read_method}

The unembedding $U \in \mathbb{R}^{V\times d}$ maps the last residual to logits; its row $U_b$ belongs to token $b$. The logit lens~\cite{nostalgebraist2021logitlens} applies it to an intermediate residual,
\begin{equation}
\mathrm{LL}(H_l^t) = \mathrm{softmax}\big(U\,\mathrm{norm}(H_l^t)\big),
\label{eq:logitlens}
\end{equation}
where $\mathrm{norm}(h) = \gamma \odot h / \sqrt{\tfrac{1}{d}\|h\|^2 + \varepsilon}$ is the model's final root-mean-square normalization with learned gain $\gamma$. The logit lens assumes that the residual stream keeps the same coordinates across layers. The tuned lens learns a linear correction for every layer instead~\cite{belrose2023tuned}.

\citet{gurnee2026workspace} transport a residual to the output with the Jacobian $J_l^{t\to t'}(S) = \partial H_L^{t'} / \partial H_l^t$, which measures what the residual at layer $l$ and position $t$ contributes to the final residual of a following position $t' \geq t$ of a prompt $S$. Averaged over a text corpus and all position pairs, it gives the \edit{context-agnostic} Jacobian lens (J-lens)
\begin{align}
\mathrm{JL}(H_l^t) &= \mathrm{softmax}\big(U\,\mathrm{norm}(J_l H_l^t)\big), \label{eq:jlens}\\
J_l &= \mathbb{E}_{S}\,\mathbb{E}_{t \leq t'}\big[J_l^{t\to t'}(S)\big]. \label{eq:jfit}
\end{align}
The logit lens is the special case $J_l = I$, so the two differ only in the transport. We call the $5$ most probable tokens of a position its \emph{readout}. Conversely, transporting the unembedding row of a token $b$ back to layer $l$ gives its \emph{J-lens vector}
\begin{equation}
v_l^b = J_l^\top U_b \in \mathbb{R}^d .
\label{eq:atom}
\end{equation}
Up to the normalization, the readout ranks tokens by $\langle U_b, J_l H_l^t\rangle = \langle v_l^b, H_l^t\rangle$, so $v_l^b$ is the direction along which a residual disposes the model to say $b$ later.

The \emph{J-space} is the set of nonnegative combinations of at most $k$ J-lens vectors~\cite{gurnee2026workspace}. We decompose a residual as
\begin{equation}
H_l^t \approx \sum_{b \in B_l^t} \frac{c_b}{\|v_l^b\|}\, v_l^b, \qquad c_b \geq 0,\quad |B_l^t| \leq k,
\label{eq:jspace}
\end{equation}
by greedy nonnegative matching pursuit. The selected tokens $B_l^t$, ranked by $c_b$, are the \emph{J-space contents} of the position: the part of the residual the model is about to verbalize.

The lens is fitted on text alone, and no visual token enters~\cref{eq:jfit}. We apply it unchanged to visual tokens, $\mathrm{JL}(H_l^p)$ for $p \in \mathcal{P}$, and decompose them in the same J-space.

\begin{figure*}[t]
  \centering
  \includegraphics{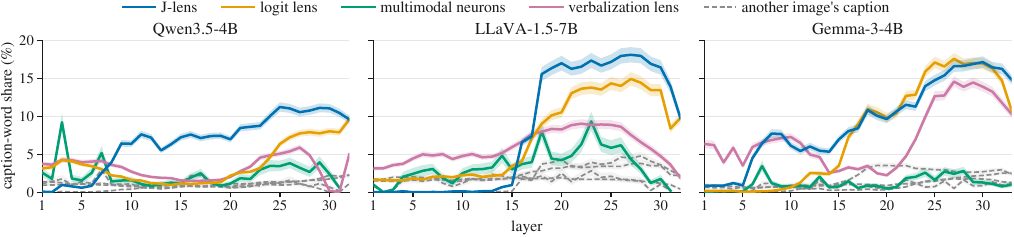}
  \caption{\textbf{The J-lens finds caption words in visual tokens from the early-middle layers on.} Share of visual tokens whose top-$5$ readout contains a word of the image's caption over $1000$ WIT images, for Qwen3.5-4B, LLaVA-1.5-7B and Gemma-3-4B with three baselines each; dashed baseline: another image's caption, bands: $95\,\%$ intervals.}
  \label{fig:overlap}
\end{figure*}

\subsection{Writing visual tokens}
\label{sec:write_method}

Edits act on the residuals $H_l^t$ of a set of positions $t \in Q \subseteq \mathcal{P}$ at layers $l \in \Lambda \subseteq \{1,\dots,L\}$. We use four of them:
\begin{itemize}[itemsep=1pt,topsep=2pt]
  \item \emph{Injection} of token $b$ with strength $\alpha$ adds its J-lens vector, $H_l^t \leftarrow H_l^t + \alpha\, v_l^b$, which disposes the model to say $b$.
  \item \emph{Ablation} of token $a$ with strength $\alpha$ subtracts it, $H_l^t \leftarrow (I - \alpha \frac{v_l^a v_l^{a\top}}{\|v_l^a\|^2}) H_l^t$; for a word, the span of its token variants is removed.
  \item \emph{Deletion} subtracts the J-space reconstruction of~\cref{eq:jspace}, $H_l^t \leftarrow H_l^t - \sum_{b \in B_l^t} \frac{c_b}{\|v_l^b\|}\, v_l^b$.
  \item A \emph{swap} of $a$ for $b$ ablates $a$ and injects $b$.
\end{itemize}
All directions come in closed form from the lens, so an edit is specified by tokens alone, with no image or gradient.

%% file: figs/cat_patches.tex
\definecolor{catobj}{HTML}{0072B2}\definecolor{catscn}{HTML}{56B4E9}\definecolor{catprt}{HTML}{009E73}\definecolor{catdet}{HTML}{CC79A7}\definecolor{catbar}{HTML}{D55E00}
\begin{tikzpicture}[x=1cm,y=1cm,font=\footnotesize,badge/.style={rounded corners=1.2pt,inner sep=0pt,minimum width=0.4cm,minimum height=0.24cm,text=white,font=\fontsize{6}{6}\bfseries\sffamily}]
\node[anchor=north west,inner sep=0] at (0,0) {\includegraphics[width=5.000cm,height=5.000cm]{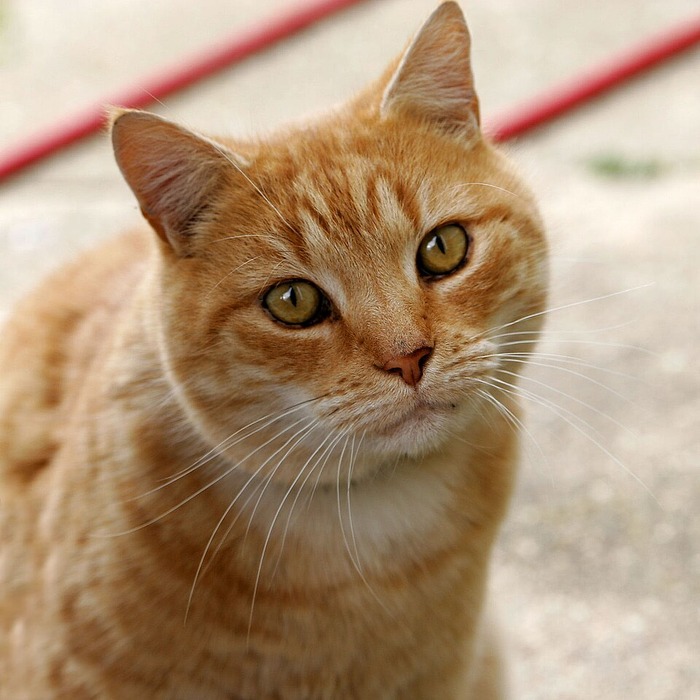}};
\fill[catobj, opacity=0.88] (1.071,-1.786) rectangle (1.429,-2.143);
\draw[white, line width=0.6pt] (1.071,-1.786) rectangle (1.429,-2.143);
\node[text=white, font=\fontsize{6.5}{6.5}\bfseries\sffamily, inner sep=0] at (1.250,-1.964) {1};
\fill[catobj, opacity=0.88] (1.071,-2.143) rectangle (1.429,-2.500);
\draw[white, line width=0.6pt] (1.071,-2.143) rectangle (1.429,-2.500);
\node[text=white, font=\fontsize{6.5}{6.5}\bfseries\sffamily, inner sep=0] at (1.250,-2.321) {2};
\fill[catscn, opacity=0.88] (0.357,-3.571) rectangle (0.714,-3.929);
\draw[white, line width=0.6pt] (0.357,-3.571) rectangle (0.714,-3.929);
\node[text=white, font=\fontsize{6.5}{6.5}\bfseries\sffamily, inner sep=0] at (0.536,-3.750) {3};
\fill[catscn, opacity=0.88] (4.643,-3.214) rectangle (5.000,-3.571);
\draw[white, line width=0.6pt] (4.643,-3.214) rectangle (5.000,-3.571);
\node[text=white, font=\fontsize{6.5}{6.5}\bfseries\sffamily, inner sep=0] at (4.821,-3.393) {4};
\fill[catprt, opacity=0.88] (3.214,-0.357) rectangle (3.571,-0.714);
\draw[white, line width=0.6pt] (3.214,-0.357) rectangle (3.571,-0.714);
\node[text=white, font=\fontsize{6.5}{6.5}\bfseries\sffamily, inner sep=0] at (3.393,-0.536) {5};
\fill[catprt, opacity=0.88] (2.143,-1.786) rectangle (2.500,-2.143);
\draw[white, line width=0.6pt] (2.143,-1.786) rectangle (2.500,-2.143);
\node[text=white, font=\fontsize{6.5}{6.5}\bfseries\sffamily, inner sep=0] at (2.321,-1.964) {6};
\fill[catprt, opacity=0.88] (2.857,-3.214) rectangle (3.214,-3.571);
\draw[white, line width=0.6pt] (2.857,-3.214) rectangle (3.214,-3.571);
\node[text=white, font=\fontsize{6.5}{6.5}\bfseries\sffamily, inner sep=0] at (3.036,-3.393) {7};
\fill[catprt, opacity=0.88] (1.429,-3.214) rectangle (1.786,-3.571);
\draw[white, line width=0.6pt] (1.429,-3.214) rectangle (1.786,-3.571);
\node[text=white, font=\fontsize{6.5}{6.5}\bfseries\sffamily, inner sep=0] at (1.607,-3.393) {8};
\fill[catdet, opacity=0.88] (1.071,-1.071) rectangle (1.429,-1.429);
\draw[white, line width=0.6pt] (1.071,-1.071) rectangle (1.429,-1.429);
\node[text=white, font=\fontsize{6.5}{6.5}\bfseries\sffamily, inner sep=0] at (1.250,-1.250) {9};
\fill[catdet, opacity=0.88] (3.929,-1.429) rectangle (4.286,-1.786);
\draw[white, line width=0.6pt] (3.929,-1.429) rectangle (4.286,-1.786);
\node[text=white, font=\fontsize{6.5}{6.5}\bfseries\sffamily, inner sep=0] at (4.107,-1.607) {10};
\fill[catbar, opacity=0.88] (1.786,-0.357) rectangle (2.143,-0.714);
\draw[white, line width=0.6pt] (1.786,-0.357) rectangle (2.143,-0.714);
\node[text=white, font=\fontsize{6.5}{6.5}\bfseries\sffamily, inner sep=0] at (1.964,-0.536) {11};
\fill[catbar, opacity=0.88] (4.286,-0.357) rectangle (4.643,-0.714);
\draw[white, line width=0.6pt] (4.286,-0.357) rectangle (4.643,-0.714);
\node[text=white, font=\fontsize{6.5}{6.5}\bfseries\sffamily, inner sep=0] at (4.464,-0.536) {12};
\fill[catbar, opacity=0.88] (1.429,-0.357) rectangle (1.786,-0.714);
\draw[white, line width=0.6pt] (1.429,-0.357) rectangle (1.786,-0.714);
\node[text=white, font=\fontsize{6.5}{6.5}\bfseries\sffamily, inner sep=0] at (1.607,-0.536) {13};
\node[anchor=west, inner sep=0, font=\scriptsize, text=black!80] at (0,-5.557) {cell shade: rank of the word in the patch's J-space contents};
\node[anchor=west, inner sep=0, font=\scriptsize, text=black!80] (rk1) at (0,-5.970) {rank 1};
\begin{scope}[shift={($(rk1.east)+(0.08,0.125)$)}]
\fill[catobj!100!white] (0.000,0.000) rectangle (0.162,-0.052);
\fill[catobj!95!white] (0.160,0.000) rectangle (0.322,-0.052);
\fill[catobj!89!white] (0.320,0.000) rectangle (0.482,-0.052);
\fill[catobj!84!white] (0.480,0.000) rectangle (0.642,-0.052);
\fill[catobj!79!white] (0.640,0.000) rectangle (0.802,-0.052);
\fill[catobj!73!white] (0.800,0.000) rectangle (0.962,-0.052);
\fill[catobj!68!white] (0.960,0.000) rectangle (1.122,-0.052);
\fill[catobj!63!white] (1.120,0.000) rectangle (1.282,-0.052);
\fill[catobj!57!white] (1.280,0.000) rectangle (1.442,-0.052);
\fill[catobj!52!white] (1.440,0.000) rectangle (1.602,-0.052);
\fill[catobj!47!white] (1.600,0.000) rectangle (1.762,-0.052);
\fill[catobj!41!white] (1.760,0.000) rectangle (1.922,-0.052);
\fill[catobj!36!white] (1.920,0.000) rectangle (2.082,-0.052);
\fill[catobj!31!white] (2.080,0.000) rectangle (2.242,-0.052);
\fill[catobj!25!white] (2.240,0.000) rectangle (2.402,-0.052);
\fill[catobj!20!white] (2.400,0.000) rectangle (2.562,-0.052);
\fill[catscn!100!white] (0.000,-0.050) rectangle (0.162,-0.102);
\fill[catscn!95!white] (0.160,-0.050) rectangle (0.322,-0.102);
\fill[catscn!89!white] (0.320,-0.050) rectangle (0.482,-0.102);
\fill[catscn!84!white] (0.480,-0.050) rectangle (0.642,-0.102);
\fill[catscn!79!white] (0.640,-0.050) rectangle (0.802,-0.102);
\fill[catscn!73!white] (0.800,-0.050) rectangle (0.962,-0.102);
\fill[catscn!68!white] (0.960,-0.050) rectangle (1.122,-0.102);
\fill[catscn!63!white] (1.120,-0.050) rectangle (1.282,-0.102);
\fill[catscn!57!white] (1.280,-0.050) rectangle (1.442,-0.102);
\fill[catscn!52!white] (1.440,-0.050) rectangle (1.602,-0.102);
\fill[catscn!47!white] (1.600,-0.050) rectangle (1.762,-0.102);
\fill[catscn!41!white] (1.760,-0.050) rectangle (1.922,-0.102);
\fill[catscn!36!white] (1.920,-0.050) rectangle (2.082,-0.102);
\fill[catscn!31!white] (2.080,-0.050) rectangle (2.242,-0.102);
\fill[catscn!25!white] (2.240,-0.050) rectangle (2.402,-0.102);
\fill[catscn!20!white] (2.400,-0.050) rectangle (2.562,-0.102);
\fill[catprt!100!white] (0.000,-0.100) rectangle (0.162,-0.152);
\fill[catprt!95!white] (0.160,-0.100) rectangle (0.322,-0.152);
\fill[catprt!89!white] (0.320,-0.100) rectangle (0.482,-0.152);
\fill[catprt!84!white] (0.480,-0.100) rectangle (0.642,-0.152);
\fill[catprt!79!white] (0.640,-0.100) rectangle (0.802,-0.152);
\fill[catprt!73!white] (0.800,-0.100) rectangle (0.962,-0.152);
\fill[catprt!68!white] (0.960,-0.100) rectangle (1.122,-0.152);
\fill[catprt!63!white] (1.120,-0.100) rectangle (1.282,-0.152);
\fill[catprt!57!white] (1.280,-0.100) rectangle (1.442,-0.152);
\fill[catprt!52!white] (1.440,-0.100) rectangle (1.602,-0.152);
\fill[catprt!47!white] (1.600,-0.100) rectangle (1.762,-0.152);
\fill[catprt!41!white] (1.760,-0.100) rectangle (1.922,-0.152);
\fill[catprt!36!white] (1.920,-0.100) rectangle (2.082,-0.152);
\fill[catprt!31!white] (2.080,-0.100) rectangle (2.242,-0.152);
\fill[catprt!25!white] (2.240,-0.100) rectangle (2.402,-0.152);
\fill[catprt!20!white] (2.400,-0.100) rectangle (2.562,-0.152);
\fill[catdet!100!white] (0.000,-0.150) rectangle (0.162,-0.202);
\fill[catdet!95!white] (0.160,-0.150) rectangle (0.322,-0.202);
\fill[catdet!89!white] (0.320,-0.150) rectangle (0.482,-0.202);
\fill[catdet!84!white] (0.480,-0.150) rectangle (0.642,-0.202);
\fill[catdet!79!white] (0.640,-0.150) rectangle (0.802,-0.202);
\fill[catdet!73!white] (0.800,-0.150) rectangle (0.962,-0.202);
\fill[catdet!68!white] (0.960,-0.150) rectangle (1.122,-0.202);
\fill[catdet!63!white] (1.120,-0.150) rectangle (1.282,-0.202);
\fill[catdet!57!white] (1.280,-0.150) rectangle (1.442,-0.202);
\fill[catdet!52!white] (1.440,-0.150) rectangle (1.602,-0.202);
\fill[catdet!47!white] (1.600,-0.150) rectangle (1.762,-0.202);
\fill[catdet!41!white] (1.760,-0.150) rectangle (1.922,-0.202);
\fill[catdet!36!white] (1.920,-0.150) rectangle (2.082,-0.202);
\fill[catdet!31!white] (2.080,-0.150) rectangle (2.242,-0.202);
\fill[catdet!25!white] (2.240,-0.150) rectangle (2.402,-0.202);
\fill[catdet!20!white] (2.400,-0.150) rectangle (2.562,-0.202);
\fill[catbar!100!white] (0.000,-0.200) rectangle (0.162,-0.252);
\fill[catbar!95!white] (0.160,-0.200) rectangle (0.322,-0.252);
\fill[catbar!89!white] (0.320,-0.200) rectangle (0.482,-0.252);
\fill[catbar!84!white] (0.480,-0.200) rectangle (0.642,-0.252);
\fill[catbar!79!white] (0.640,-0.200) rectangle (0.802,-0.252);
\fill[catbar!73!white] (0.800,-0.200) rectangle (0.962,-0.252);
\fill[catbar!68!white] (0.960,-0.200) rectangle (1.122,-0.252);
\fill[catbar!63!white] (1.120,-0.200) rectangle (1.282,-0.252);
\fill[catbar!57!white] (1.280,-0.200) rectangle (1.442,-0.252);
\fill[catbar!52!white] (1.440,-0.200) rectangle (1.602,-0.252);
\fill[catbar!47!white] (1.600,-0.200) rectangle (1.762,-0.252);
\fill[catbar!41!white] (1.760,-0.200) rectangle (1.922,-0.252);
\fill[catbar!36!white] (1.920,-0.200) rectangle (2.082,-0.252);
\fill[catbar!31!white] (2.080,-0.200) rectangle (2.242,-0.252);
\fill[catbar!25!white] (2.240,-0.200) rectangle (2.402,-0.252);
\fill[catbar!20!white] (2.400,-0.200) rectangle (2.562,-0.252);
\node[anchor=west, inner sep=0, font=\scriptsize, text=black!80] at (2.640,-0.125) {16};
\draw[black!55, densely dotted, line width=0.5pt] (3.180,0.040) -- ++(0,-0.330);
\node[anchor=west, inner sep=0, font=\scriptsize, text=black!80] at (3.260,-0.125) {a third of the depth};
\end{scope}
\draw[black!7, line width=0.4pt] (8.100,-0.142) -- (15.950,-0.142);
\draw[black!7, line width=0.4pt] (8.100,-0.427) -- (15.950,-0.427);
\draw[black!7, line width=0.4pt] (8.100,-0.712) -- (15.950,-0.712);
\draw[black!7, line width=0.4pt] (8.100,-0.997) -- (15.950,-0.997);
\draw[black!7, line width=0.4pt] (8.100,-1.282) -- (15.950,-1.282);
\draw[black!7, line width=0.4pt] (8.100,-1.567) -- (15.950,-1.567);
\draw[black!7, line width=0.4pt] (8.100,-1.852) -- (15.950,-1.852);
\draw[black!7, line width=0.4pt] (8.100,-2.137) -- (15.950,-2.137);
\draw[black!7, line width=0.4pt] (8.100,-2.422) -- (15.950,-2.422);
\draw[black!7, line width=0.4pt] (8.100,-2.707) -- (15.950,-2.707);
\draw[black!7, line width=0.4pt] (8.100,-2.992) -- (15.950,-2.992);
\draw[black!7, line width=0.4pt] (8.100,-3.277) -- (15.950,-3.277);
\draw[black!7, line width=0.4pt] (8.100,-3.562) -- (15.950,-3.562);
\draw[black!7, line width=0.4pt] (8.100,-3.847) -- (15.950,-3.847);
\draw[black!7, line width=0.4pt] (8.100,-4.132) -- (15.950,-4.132);
\draw[black!7, line width=0.4pt] (8.100,-4.417) -- (15.950,-4.417);
\draw[black!7, line width=0.4pt] (8.100,-4.702) -- (15.950,-4.702);
\draw[black!7, line width=0.4pt] (8.100,-4.987) -- (15.950,-4.987);
\draw[black!7, line width=0.4pt] (8.100,-5.272) -- (15.950,-5.272);
\draw[black!7, line width=0.4pt] (8.100,-5.557) -- (15.950,-5.557);
\draw[black!35, line width=0.4pt] (7.600,-0.570) -- (15.950,-0.570);
\draw[black!35, line width=0.4pt] (7.600,-1.140) -- (15.950,-1.140);
\draw[black!35, line width=0.4pt] (7.600,-2.280) -- (15.950,-2.280);
\draw[black!35, line width=0.4pt] (7.600,-3.705) -- (15.950,-3.705);
\fill[catobj!100!white] (8.591,-0.028) rectangle (8.836,-0.256);
\fill[catobj!100!white] (8.836,-0.028) rectangle (9.081,-0.256);
\fill[catobj!100!white] (9.081,-0.028) rectangle (9.327,-0.256);
\fill[catobj!20!white] (9.817,-0.314) rectangle (10.062,-0.541);
\fill[catobj!52!white] (10.062,-0.314) rectangle (10.308,-0.541);
\fill[catobj!52!white] (10.553,-0.314) rectangle (10.798,-0.541);
\fill[catobj!84!white] (10.798,-0.314) rectangle (11.044,-0.541);
\fill[catobj!84!white] (11.044,-0.314) rectangle (11.289,-0.541);
\fill[catobj!84!white] (11.289,-0.314) rectangle (11.534,-0.541);
\fill[catobj!89!white] (11.534,-0.314) rectangle (11.780,-0.541);
\fill[catobj!89!white] (11.780,-0.314) rectangle (12.025,-0.541);
\fill[catscn!100!white] (10.062,-0.598) rectangle (10.308,-0.826);
\fill[catscn!100!white] (10.308,-0.598) rectangle (10.553,-0.826);
\fill[catscn!100!white] (10.553,-0.598) rectangle (10.798,-0.826);
\fill[catscn!100!white] (10.308,-0.883) rectangle (10.553,-1.111);
\fill[catscn!100!white] (10.553,-0.883) rectangle (10.798,-1.111);
\fill[catscn!100!white] (10.798,-0.883) rectangle (11.044,-1.111);
\fill[catscn!100!white] (11.044,-0.883) rectangle (11.289,-1.111);
\fill[catscn!100!white] (11.289,-0.883) rectangle (11.534,-1.111);
\fill[catscn!100!white] (11.534,-0.883) rectangle (11.780,-1.111);
\fill[catscn!100!white] (11.780,-0.883) rectangle (12.025,-1.111);
\fill[catscn!100!white] (12.025,-0.883) rectangle (12.270,-1.111);
\fill[catscn!100!white] (12.270,-0.883) rectangle (12.516,-1.111);
\fill[catscn!100!white] (12.516,-0.883) rectangle (12.761,-1.111);
\fill[catscn!100!white] (12.761,-0.883) rectangle (13.006,-1.111);
\fill[catscn!100!white] (13.006,-0.883) rectangle (13.252,-1.111);
\fill[catscn!100!white] (13.252,-0.883) rectangle (13.497,-1.111);
\fill[catscn!100!white] (13.497,-0.883) rectangle (13.742,-1.111);
\fill[catscn!100!white] (13.742,-0.883) rectangle (13.987,-1.111);
\fill[catscn!100!white] (13.987,-0.883) rectangle (14.233,-1.111);
\fill[catscn!100!white] (14.233,-0.883) rectangle (14.478,-1.111);
\fill[catscn!100!white] (14.478,-0.883) rectangle (14.723,-1.111);
\fill[catscn!100!white] (14.723,-0.883) rectangle (14.969,-1.111);
\fill[catscn!100!white] (14.969,-0.883) rectangle (15.214,-1.111);
\fill[catscn!100!white] (15.214,-0.883) rectangle (15.459,-1.111);
\fill[catscn!100!white] (15.459,-0.883) rectangle (15.705,-1.111);
\fill[catscn!63!white] (15.705,-0.883) rectangle (15.950,-1.111);
\fill[catprt!100!white] (10.308,-1.168) rectangle (10.553,-1.397);
\fill[catprt!100!white] (11.044,-1.168) rectangle (11.289,-1.397);
\fill[catprt!100!white] (11.289,-1.168) rectangle (11.534,-1.397);
\fill[catprt!100!white] (11.534,-1.168) rectangle (11.780,-1.397);
\fill[catprt!100!white] (11.780,-1.168) rectangle (12.025,-1.397);
\fill[catprt!100!white] (12.025,-1.168) rectangle (12.270,-1.397);
\fill[catprt!100!white] (13.987,-1.168) rectangle (14.233,-1.397);
\fill[catprt!100!white] (14.233,-1.168) rectangle (14.478,-1.397);
\fill[catprt!100!white] (14.478,-1.168) rectangle (14.723,-1.397);
\fill[catprt!100!white] (14.723,-1.168) rectangle (14.969,-1.397);
\fill[catprt!100!white] (14.969,-1.168) rectangle (15.214,-1.397);
\fill[catprt!100!white] (15.214,-1.168) rectangle (15.459,-1.397);
\fill[catprt!100!white] (15.459,-1.168) rectangle (15.705,-1.397);
\fill[catprt!89!white] (15.705,-1.168) rectangle (15.950,-1.397);
\fill[catprt!100!white] (9.081,-1.454) rectangle (9.327,-1.681);
\fill[catprt!100!white] (9.327,-1.454) rectangle (9.572,-1.681);
\fill[catprt!100!white] (9.817,-1.454) rectangle (10.062,-1.681);
\fill[catprt!89!white] (10.062,-1.454) rectangle (10.308,-1.681);
\fill[catprt!100!white] (10.308,-1.454) rectangle (10.553,-1.681);
\fill[catprt!100!white] (14.233,-1.454) rectangle (14.478,-1.681);
\fill[catprt!100!white] (14.478,-1.454) rectangle (14.723,-1.681);
\fill[catprt!89!white] (15.214,-1.454) rectangle (15.459,-1.681);
\fill[catprt!95!white] (15.459,-1.454) rectangle (15.705,-1.681);
\fill[catprt!89!white] (15.705,-1.454) rectangle (15.950,-1.681);
\fill[catprt!73!white] (9.572,-1.738) rectangle (9.817,-1.966);
\fill[catprt!84!white] (9.817,-1.738) rectangle (10.062,-1.966);
\fill[catprt!84!white] (10.062,-1.738) rectangle (10.308,-1.966);
\fill[catprt!100!white] (10.308,-1.738) rectangle (10.553,-1.966);
\fill[catprt!100!white] (10.553,-1.738) rectangle (10.798,-1.966);
\fill[catprt!100!white] (10.798,-1.738) rectangle (11.044,-1.966);
\fill[catprt!100!white] (11.044,-1.738) rectangle (11.289,-1.966);
\fill[catprt!95!white] (11.289,-1.738) rectangle (11.534,-1.966);
\fill[catprt!100!white] (11.534,-1.738) rectangle (11.780,-1.966);
\fill[catprt!100!white] (11.780,-1.738) rectangle (12.025,-1.966);
\fill[catprt!100!white] (12.025,-1.738) rectangle (12.270,-1.966);
\fill[catprt!100!white] (12.270,-1.738) rectangle (12.516,-1.966);
\fill[catprt!100!white] (12.516,-1.738) rectangle (12.761,-1.966);
\fill[catprt!52!white] (8.345,-2.023) rectangle (8.591,-2.251);
\fill[catprt!57!white] (8.591,-2.023) rectangle (8.836,-2.251);
\fill[catprt!57!white] (8.836,-2.023) rectangle (9.081,-2.251);
\fill[catprt!73!white] (9.081,-2.023) rectangle (9.327,-2.251);
\fill[catprt!100!white] (9.817,-2.023) rectangle (10.062,-2.251);
\fill[catprt!68!white] (10.062,-2.023) rectangle (10.308,-2.251);
\fill[catprt!57!white] (10.553,-2.023) rectangle (10.798,-2.251);
\fill[catprt!89!white] (10.798,-2.023) rectangle (11.044,-2.251);
\fill[catprt!89!white] (11.044,-2.023) rectangle (11.289,-2.251);
\fill[catprt!52!white] (11.289,-2.023) rectangle (11.534,-2.251);
\fill[catprt!89!white] (11.534,-2.023) rectangle (11.780,-2.251);
\fill[catprt!89!white] (11.780,-2.023) rectangle (12.025,-2.251);
\fill[catprt!89!white] (12.025,-2.023) rectangle (12.270,-2.251);
\fill[catprt!20!white] (12.270,-2.023) rectangle (12.516,-2.251);
\fill[catprt!84!white] (13.497,-2.023) rectangle (13.742,-2.251);
\fill[catprt!95!white] (13.742,-2.023) rectangle (13.987,-2.251);
\fill[catprt!79!white] (13.987,-2.023) rectangle (14.233,-2.251);
\fill[catdet!68!white] (10.798,-2.308) rectangle (11.044,-2.536);
\fill[catdet!57!white] (11.289,-2.308) rectangle (11.534,-2.536);
\fill[catdet!31!white] (11.534,-2.308) rectangle (11.780,-2.536);
\fill[catdet!68!white] (11.780,-2.308) rectangle (12.025,-2.536);
\fill[catdet!57!white] (12.025,-2.308) rectangle (12.270,-2.536);
\fill[catdet!47!white] (12.270,-2.308) rectangle (12.516,-2.536);
\fill[catdet!84!white] (12.761,-2.308) rectangle (13.006,-2.536);
\fill[catdet!89!white] (13.006,-2.308) rectangle (13.252,-2.536);
\fill[catdet!95!white] (13.252,-2.308) rectangle (13.497,-2.536);
\fill[catdet!89!white] (13.497,-2.308) rectangle (13.742,-2.536);
\fill[catdet!89!white] (13.742,-2.308) rectangle (13.987,-2.536);
\fill[catdet!89!white] (13.987,-2.308) rectangle (14.233,-2.536);
\fill[catdet!95!white] (14.233,-2.308) rectangle (14.478,-2.536);
\fill[catdet!95!white] (14.478,-2.308) rectangle (14.723,-2.536);
\fill[catdet!95!white] (14.723,-2.308) rectangle (14.969,-2.536);
\fill[catdet!95!white] (14.969,-2.308) rectangle (15.214,-2.536);
\fill[catdet!84!white] (15.214,-2.308) rectangle (15.459,-2.536);
\fill[catdet!84!white] (15.459,-2.308) rectangle (15.705,-2.536);
\fill[catdet!89!white] (15.705,-2.308) rectangle (15.950,-2.536);
\fill[catdet!100!white] (10.062,-2.593) rectangle (10.308,-2.821);
\fill[catdet!100!white] (10.308,-2.593) rectangle (10.553,-2.821);
\fill[catdet!100!white] (10.553,-2.593) rectangle (10.798,-2.821);
\fill[catdet!100!white] (10.798,-2.593) rectangle (11.044,-2.821);
\fill[catdet!100!white] (11.044,-2.593) rectangle (11.289,-2.821);
\fill[catdet!100!white] (11.289,-2.593) rectangle (11.534,-2.821);
\fill[catdet!100!white] (13.987,-2.593) rectangle (14.233,-2.821);
\fill[catdet!95!white] (14.233,-2.593) rectangle (14.478,-2.821);
\fill[catdet!68!white] (14.478,-2.593) rectangle (14.723,-2.821);
\fill[catdet!52!white] (10.062,-2.878) rectangle (10.308,-3.106);
\fill[catdet!79!white] (10.308,-2.878) rectangle (10.553,-3.106);
\fill[catdet!95!white] (10.553,-2.878) rectangle (10.798,-3.106);
\fill[catdet!95!white] (10.798,-2.878) rectangle (11.044,-3.106);
\fill[catdet!73!white] (11.044,-2.878) rectangle (11.289,-3.106);
\fill[catdet!73!white] (11.289,-2.878) rectangle (11.534,-3.106);
\fill[catdet!89!white] (11.534,-2.878) rectangle (11.780,-3.106);
\fill[catdet!73!white] (11.780,-2.878) rectangle (12.025,-3.106);
\fill[catdet!41!white] (12.025,-2.878) rectangle (12.270,-3.106);
\fill[catdet!95!white] (13.252,-3.163) rectangle (13.497,-3.391);
\fill[catdet!89!white] (13.497,-3.163) rectangle (13.742,-3.391);
\fill[catdet!41!white] (15.705,-3.163) rectangle (15.950,-3.391);
\fill[catdet!79!white] (14.969,-3.448) rectangle (15.214,-3.676);
\fill[catdet!95!white] (15.459,-3.448) rectangle (15.705,-3.676);
\fill[catdet!100!white] (15.705,-3.448) rectangle (15.950,-3.676);
\fill[catbar!95!white] (8.100,-3.733) rectangle (8.345,-3.961);
\fill[catbar!95!white] (8.345,-3.733) rectangle (8.591,-3.961);
\fill[catbar!100!white] (8.836,-3.733) rectangle (9.081,-3.961);
\fill[catbar!100!white] (9.081,-3.733) rectangle (9.327,-3.961);
\fill[catbar!84!white] (9.327,-3.733) rectangle (9.572,-3.961);
\fill[catbar!100!white] (9.817,-3.733) rectangle (10.062,-3.961);
\fill[catbar!100!white] (10.062,-3.733) rectangle (10.308,-3.961);
\fill[catbar!100!white] (10.308,-3.733) rectangle (10.553,-3.961);
\fill[catbar!100!white] (9.327,-4.018) rectangle (9.572,-4.246);
\fill[catbar!95!white] (14.723,-4.018) rectangle (14.969,-4.246);
\fill[catbar!95!white] (14.969,-4.018) rectangle (15.214,-4.246);
\fill[catbar!95!white] (15.214,-4.018) rectangle (15.459,-4.246);
\fill[catbar!36!white] (13.252,-4.303) rectangle (13.497,-4.531);
\fill[catbar!95!white] (13.497,-4.303) rectangle (13.742,-4.531);
\fill[catbar!95!white] (13.742,-4.303) rectangle (13.987,-4.531);
\fill[catbar!95!white] (13.987,-4.303) rectangle (14.233,-4.531);
\fill[catbar!68!white] (14.233,-4.303) rectangle (14.478,-4.531);
\fill[catbar!63!white] (13.497,-4.588) rectangle (13.742,-4.816);
\fill[catbar!89!white] (13.742,-4.588) rectangle (13.987,-4.816);
\fill[catbar!95!white] (13.987,-4.588) rectangle (14.233,-4.816);
\fill[catbar!73!white] (14.233,-4.588) rectangle (14.478,-4.816);
\fill[catbar!100!white] (13.497,-4.873) rectangle (13.742,-5.101);
\fill[catbar!100!white] (13.742,-4.873) rectangle (13.987,-5.101);
\fill[catbar!52!white] (13.987,-4.873) rectangle (14.233,-5.101);
\fill[catbar!100!white] (14.233,-4.873) rectangle (14.478,-5.101);
\fill[catbar!63!white] (13.006,-5.159) rectangle (13.252,-5.386);
\fill[catbar!68!white] (13.497,-5.159) rectangle (13.742,-5.386);
\fill[catbar!57!white] (13.742,-5.159) rectangle (13.987,-5.386);
\fill[catbar!73!white] (13.987,-5.159) rectangle (14.233,-5.386);
\fill[catbar!95!white] (14.233,-5.159) rectangle (14.478,-5.386);
\fill[catbar!84!white] (14.478,-5.159) rectangle (14.723,-5.386);
\fill[catbar!95!white] (14.723,-5.159) rectangle (14.969,-5.386);
\fill[catbar!79!white] (14.969,-5.159) rectangle (15.214,-5.386);
\fill[catbar!89!white] (15.214,-5.159) rectangle (15.459,-5.386);
\fill[catbar!84!white] (15.459,-5.159) rectangle (15.705,-5.386);
\fill[catbar!84!white] (15.705,-5.159) rectangle (15.950,-5.386);
\fill[catbar!73!white] (15.214,-5.443) rectangle (15.459,-5.671);
\fill[catbar!89!white] (15.705,-5.443) rectangle (15.950,-5.671);
\draw[black!55, densely dotted, line width=0.5pt] (10.717,0.05) -- (10.717,-5.700);
\node[badge, fill=catobj] at (7.800,-0.142) {1};
\node[anchor=base east, inner sep=0] at (7.520,-0.217) {cat};
\node[badge, fill=catobj] at (7.800,-0.427) {2};
\node[anchor=base east, inner sep=0] at (7.520,-0.502) {visage};
\node[badge, fill=catscn] at (7.800,-0.712) {3};
\node[anchor=base east, inner sep=0] at (7.520,-0.787) {photograph};
\node[badge, fill=catscn] at (7.800,-0.997) {4};
\node[anchor=base east, inner sep=0] at (7.520,-1.073) {outdoor(s)};
\node[badge, fill=catprt] at (7.800,-1.282) {5};
\node[anchor=base east, inner sep=0] at (7.520,-1.357) {ears};
\node[badge, fill=catprt] at (7.800,-1.567) {6};
\node[anchor=base east, inner sep=0] at (7.520,-1.642) {eyes};
\node[badge, fill=catprt] at (7.800,-1.852) {7};
\node[anchor=base east, inner sep=0] at (7.520,-1.927) {throat};
\node[badge, fill=catprt] at (7.800,-2.137) {8};
\node[anchor=base east, inner sep=0] at (7.520,-2.212) {claws};
\node[badge, fill=catdet] at (7.800,-2.422) {9};
\node[anchor=base east, inner sep=0] at (7.520,-2.498) {inside (\begin{CJK}{UTF8}{gbsn}内部\end{CJK}, \begin{CJK}{UTF8}{gbsn}内侧\end{CJK})};
\node[badge, fill=catdet] at (7.800,-2.707) {10};
\node[anchor=base east, inner sep=0] at (7.520,-2.782) {gaze};
\node[badge, fill=catdet] at (7.800,-2.992) {10};
\node[anchor=base east, inner sep=0] at (7.520,-3.067) {direction (\begin{CJK}{UTF8}{gbsn}方向\end{CJK})};
\node[badge, fill=catdet] at (7.800,-3.277) {10};
\node[anchor=base east, inner sep=0] at (7.520,-3.353) {look at (\begin{CJK}{UTF8}{gbsn}看向\end{CJK})};
\node[badge, fill=catdet] at (7.800,-3.562) {10};
\node[anchor=base east, inner sep=0] at (7.520,-3.637) {slightly};
\node[badge, fill=catbar] at (7.800,-3.847) {11};
\node[anchor=base east, inner sep=0] at (7.520,-3.922) {rope};
\node[badge, fill=catbar] at (7.800,-4.132) {11};
\node[anchor=base east, inner sep=0] at (7.520,-4.207) {pipe};
\node[badge, fill=catbar] at (7.800,-4.417) {12};
\node[anchor=base east, inner sep=0] at (7.520,-4.492) {leash};
\node[badge, fill=catbar] at (7.800,-4.702) {13};
\node[anchor=base east, inner sep=0] at (7.520,-4.777) {leash};
\node[badge, fill=catbar] at (7.800,-4.987) {13};
\node[anchor=base east, inner sep=0] at (7.520,-5.062) {cables};
\node[badge, fill=catbar] at (7.800,-5.272) {13};
\node[anchor=base east, inner sep=0] at (7.520,-5.348) {diagonal};
\node[badge, fill=catbar] at (7.800,-5.557) {13};
\node[anchor=base east, inner sep=0] at (7.520,-5.632) {parallel};
\draw[catobj, line width=0.9pt] (16.070,-0.040) -- (16.070,-0.530);
\node[anchor=west, text=catobj, font=\footnotesize\bfseries, inner sep=0] at (16.170,-0.285) {object};
\draw[catscn, line width=0.9pt] (16.070,-0.610) -- (16.070,-1.100);
\node[anchor=west, text=catscn, font=\footnotesize\bfseries, inner sep=0] at (16.170,-0.855) {scene};
\draw[catprt, line width=0.9pt] (16.070,-1.180) -- (16.070,-2.240);
\node[anchor=west, text=catprt, font=\footnotesize\bfseries, inner sep=0] at (16.170,-1.710) {parts};
\draw[catdet, line width=0.9pt] (16.070,-2.320) -- (16.070,-3.665);
\node[anchor=west, text=catdet, font=\footnotesize\bfseries, inner sep=0] at (16.170,-2.992) {details};
\draw[catbar, line width=0.9pt] (16.070,-3.745) -- (16.070,-5.660);
\node[anchor=west, text=catbar, font=\footnotesize\bfseries, inner sep=0] at (16.170,-4.702) {red bars};
\draw[black!60, line width=0.5pt] (8.100,-5.740) -- (15.950,-5.740);
\draw[black!60] (8.223,-5.740) -- ++(0,-0.07) node[below, inner sep=1.5pt, text=black] {1};
\draw[black!60] (8.959,-5.740) -- ++(0,-0.07) node[below, inner sep=1.5pt, text=black] {4};
\draw[black!60] (9.940,-5.740) -- ++(0,-0.07) node[below, inner sep=1.5pt, text=black] {8};
\draw[black!60] (10.921,-5.740) -- ++(0,-0.07) node[below, inner sep=1.5pt, text=black] {12};
\draw[black!60] (11.902,-5.740) -- ++(0,-0.07) node[below, inner sep=1.5pt, text=black] {16};
\draw[black!60] (12.884,-5.740) -- ++(0,-0.07) node[below, inner sep=1.5pt, text=black] {20};
\draw[black!60] (13.865,-5.740) -- ++(0,-0.07) node[below, inner sep=1.5pt, text=black] {24};
\draw[black!60] (14.846,-5.740) -- ++(0,-0.07) node[below, inner sep=1.5pt, text=black] {28};
\draw[black!60] (15.827,-5.740) -- ++(0,-0.07) node[below, inner sep=1.5pt, text=black] {32};
\node[text=black, anchor=base, inner sep=0] at (12.025,-6.320) {layer};
\end{tikzpicture}

%% file: sec/4_reading.tex
\section{Experiments and Results}
\label{sec:results}

We first read the visual tokens with the J-lens (\cref{sec:reading_onset,sec:local_global,sec:traces}) and then intervene on them (\cref{sec:deletion,sec:ablation,sec:swap,sec:injection}).

\subsection{Experimental setup}
\label{sec:setup}

We study Qwen3.5-4B and \edit{Qwen3.5-2B}~\cite{qwen35}, which interleave Gated DeltaNet layers~\cite{yang2025gdn} with a full gated-attention layer~\cite{qiu2025gated} every fourth layer, and the instruction-tuned Gemma-3-4B~\cite{gemmateam2025gemma3}; for reading we add LLaVA-1.5-7B~\cite{liu2024improved}. Every lens is a text-only fit with the code of \citet{gurnee2026workspace} on $283$--$1000$ WikiText-103~\cite{merity2017wikitext} sequences of $128$ tokens, released on Neuronpedia~\cite{neuronpedia2026jlens} for the Qwen and Gemma models. Images come from the Wikipedia-based Image Text dataset (WIT)~\cite{srinivasan2021wit}, COCO~\cite{lin2014coco} and Wikimedia Commons. Intervals are $95\,\%$ bootstrap intervals over images.

\subsection{The J-lens reads visual tokens}
\label{sec:reading_onset}

\textbf{A single image.}
\Cref{fig:cat_patches} follows what the model reads from a photograph of a cat. The first meaningful token is \emph{cat}, which by layer 5 ranks first in the J-space contents of many patches. The first concept tied to a location is \emph{visage}: it appears on the cheek at layer 8 and ranks among the top four of that patch from layer 12 on. In the \edit{early-middle} layers the model also describes the scene as a whole, with \emph{photograph} on the fur and \emph{outdoor} on the background, where it stays first until the last layer. The middle layers add features, some where they belong, such as \emph{ears} on the ear and \emph{eyes} on the eye, and some naming parts the patch does not show, such as \emph{claws} on the whiskers, which are better read as associations recalled from memory. The two red bars at the top hold different guesses about what they are: \emph{rope} in the early layers, then \emph{leash}, \emph{cables} and \emph{pipe} between layers 22 and 30. From layer 21 on, the readout also describes their orientation, first \emph{diagonal} and in the last layers \emph{parallel}, a property that no single patch shows, since it relates one bar to the other. The readout of a patch thus shows what the model makes of it, from its object to its relations.

\textbf{Caption words across images.}
To quantify meaningful readouts, we count the visual tokens whose readout contains a word of the image's caption, for $1000$ WIT images, against the caption of another image as null (\cref{fig:overlap}). In Qwen3.5-4B the J-lens readouts become meaningful around a third of the depth in, which corresponds to the reported threshold for text token readouts~\cite{gurnee2026workspace}, and reach $11\,\%$ of the visual tokens against $1\,\%$ for the null. The logit lens, by contrast, already finds caption words in $3$--$4\,\%$ of the visual tokens at the first layers, drops to the null in the middle layers and recovers towards the last ones. This early signal comes from the tied input and output embeddings of Qwen3.5-4B: at the first layers the logit lens only reports which word embedding a projected patch lies closest to. LLaVA-1.5-7B, with separate embeddings, shows no such signal; Gemma-3-4B ties its embeddings too, but its logit lens stays at the null until the middle layers, so tying alone does not produce it. Multimodal neurons~\cite{schwettmann2023multimodal}, attributed to the first noun of the model's own caption and read through their output weights, are expressive in single early layers of Qwen3.5-4B but inconsistent, peak only at layer~23 in LLaVA-1.5 and barely leave the null in Gemma-3. The verbalization lens~\cite{feucht2026usingocrheadsverbalize} stays below the J-lens from layer~9 on in Qwen3.5-4B and from layer~16 on in LLaVA-1.5, and comes closest in Gemma-3, $12.8\,\%$ above the null against $14.9\,\%$ for the J-lens. The J-lens is the strongest reader from layer~9 on in Qwen3.5-4B and from layer~18 on in LLaVA-1.5. In Gemma-3 it leads only at layers 12--15: before, the verbalization lens is ahead, and from layer~16 on the logit lens matches it.

\begin{finding}
From the early-middle layers on, a text-fitted J-lens finds caption words in visual tokens more often than other readouts; only on Gemma-3 does the logit lens catch up late.
\end{finding}

\begin{figure*}[t!]
\centering
\makebox[\textwidth][l]{%
\begin{minipage}[t]{0.75\textwidth}\vspace{0pt}
\includegraphics[width=0.96\linewidth,trim=0 46 0 0,clip]{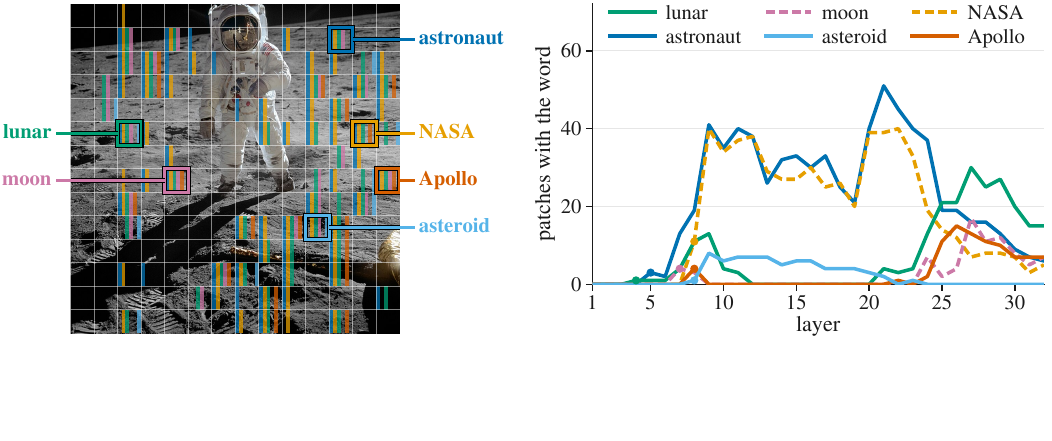}
\end{minipage}\hspace{0.005\textwidth}%
\begin{minipage}[t]{0.225\textwidth}\vspace{2pt}
\begin{tcolorbox}[enhanced, boxrule=0pt, arc=0pt, colback=black!4, colframe=black!4, borderline west={2.2pt}{0pt}{black!45},
  left=2.2mm, right=1.6mm, top=1mm, bottom=1mm, fontupper=\footnotesize]
\raggedright\textcolor{black!60}{\bfseries Model answer}\\[2pt]
``This image captures a historic moment from the \textcolor[HTML]{D55E00}{\textbf{Apollo}}~11 mission -- specifically, \textcolor[HTML]{0072B2}{\textbf{astronaut}} Buzz Aldrin walking on the \textcolor[HTML]{CC79A7}{\textbf{Moon}} during the \textcolor[HTML]{009E73}{\textbf{lunar}} surface EVA (Extra-Vehicular Activity) on July~20, 1969.''
\end{tcolorbox}
\end{minipage}}
\caption{\textbf{Concepts enter the visual tokens layer by layer.} For a photo of the Moon landing, the plot counts the patches of Qwen3.5-4B with each word in their top-$5$ readout, the image shows where they appear (outlined: first appearance), and the box gives the model's answer.}
\label{fig:moon}
\end{figure*}

\begin{figure}[t]
\centering
\includegraphics{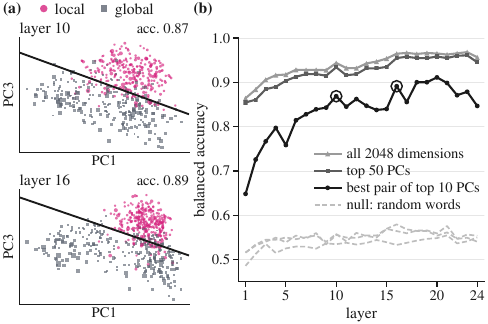}
\caption{\textbf{Local and global concepts are linearly separable.} J-lens vectors of the local and global readout words of Qwen3.5-2B. \textbf{(a)} Two layers on their best pair of principal components. \textbf{(b)} Balanced accuracy of a linear classifier per layer (5-fold cross-validation); dashed: random words of the same categories.}
\label{fig:local_global}
\end{figure}

\begin{figure}[t]
\centering
\includegraphics{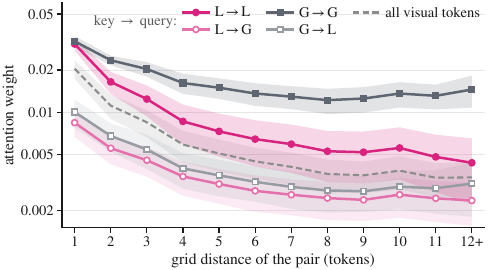}
\caption{\textbf{Visual tokens attend to their own kind.} Attention of Qwen3.5-2B between local (L) and global (G) visual tokens against their grid distance; bands: $\pm1$ s.d.\ over full-attention layers.}
\label{fig:attn_lg}
\end{figure}

\subsection{Local and global concepts}
\label{sec:local_global}

\textbf{Two kinds of concepts.}
\emph{Local} concepts name what their patch or its neighborhood shows. \emph{Global} concepts store information about the image as a whole. They mostly appear in low-feature patches and verbalize properties of the image or scene; they can be general, containing meta-information such as \emph{photograph} or \emph{panorama}, or specific, containing properties of the image at hand such as \emph{cute} or \emph{lovely} in~\cref{fig:patches}. We classify a subset of readout words by the word itself, not by the patch it is read in, using public word lists, annotations by a large language model (LLM) and manual cleaning. \emph{Local} concepts are simple objects, taken from the class names of COCO, LVIS, Open Images, Objects365 and THINGS~\cite{lin2014coco,gupta2019lvis,kuznetsova2020openimages,shao2019objects365,hebart2019things}, such as \emph{shelves}, \emph{lemon} or \begin{CJK}{UTF8}{gbsn}桶\end{CJK} (bucket), so \emph{cat} is local wherever it is read. Since specific global concepts can appear as local, when they apply only to part of the image, the \emph{global} word list keeps only general concepts, generated by the LLM and cleaned manually, such as \emph{painting}, \emph{cityscape} or \emph{indoor}. The two classes are linearly separable: a linear classifier separates their J-lens vectors at every layer, also when matched in word type (\cref{fig:local_global}).

\textbf{Where the concepts sit.}
A feature-rich small region can store information in tokens whose patch does not contain the object, while a large object's name concentrates on $1$--$2$ of the patches it occupies. The category is tied to the token position: across consecutive layers ($\geq$10) of the top-$5$ readout, visual tokens switch between local and global concepts in only $0.6\,\%$ of cases (Qwen3.5-2B, $4000$ images), so we speak of local and global visual tokens. The image is therefore not stored patch by patch: object names gather on few tokens, and the scene is held by tokens whose patch is visually insignificant.

\textbf{Patches attend to their own kind.}
Both kinds of visual tokens attend strongly to tokens of the same category, and more weakly to the other (\cref{fig:attn_lg}). Global tokens' attention is less restricted to their neighborhood. Relative to the average attention between the same two positions over all images, global-to-global attention grows from $1.4$ to more than $3$ times with distance, local-to-local stays at about $1.5$ times, and attention across the two kinds stays below average, so the effect is not positional. Global tokens thus behave like registers~\cite{darcet2024registers}: patches with little content of their own that collect and share information about the whole image.

\begin{finding}
Each visual token holds either local concepts that name what it shows or global concepts that describe the whole image, and attends mostly to its own kind.
\end{finding}

\subsection{Readouts trace visual reasoning}
\label{sec:traces}

Changes of the J-lens readout across layers make the steps of the model's reasoning visible on the visual tokens (\cref{fig:moon}). On a photo of the \edit{Moon} landing, \emph{lunar} appears at layer~4, \emph{astronaut} at~5, \emph{moon} at~7\edit{, and all three} persist across the layers. Specific events and inferred objects such as \emph{asteroid}, \emph{NASA} and \emph{Apollo} appear weakly until the model settles on the latter two. On the School of Athens, \emph{philosopher} (layer~3) is followed by \emph{Aristotle}, \emph{Renaissance}, \emph{fresco}, \emph{Plato} and the painter, \emph{Raphael}, at layer~22 (\cref{fig:app_athens}). Recognition comes first and knowledge about the scene follows, so the readout shows when the model knows what it is looking at.

\begin{figure}[t]
\centering
\begin{tikzpicture}[font=\footnotesize,
  box/.style={rounded corners=2pt, line width=0.6pt, inner sep=3pt, align=center, minimum height=0.62cm},
  arr/.style={-{Stealth[length=4pt]}, line width=0.8pt, black!65},
  lab/.style={fill=white, inner sep=1.2pt, font=\scriptsize}]
\node[box, draw=baseblue, fill=baseblue!8] (obj) at (0,0) {objects\\\& scene};
\node[box, draw=okgreen, fill=okgreen!8] (pos) at (3.55,0.62) {positions};
\node[box, draw=teal, fill=teal!8] (sha) at (3.55,-0.62) {shapes \& size};
\node[box, draw=psiorange, fill=psiorange!10] (cnt) at (7.1,0) {counts};
\draw[arr] (obj.east) -- node[lab]{98 / 90} (cnt.west);
\draw[arr] (obj.north east) -- node[lab, pos=0.45]{86 / 70} (pos.west);
\draw[arr] (obj.south east) -- node[lab, pos=0.45]{78 / 69} (sha.west);
\draw[arr] (pos.east) -- node[lab, pos=0.55]{94 / 96} (cnt.north west);
\draw[arr] (sha.east) -- node[lab, pos=0.55]{88 / 83} (cnt.south west);
\node[anchor=north west, inner sep=0pt, font=\scriptsize, text=black!65] at (obj.west |- pos.north) {Qwen3.5-2B / 4B};%
\end{tikzpicture}
\caption{\textbf{Objects first, counts last.} We use frequency-matched subsets of categories and visual tokens in which at least two categories A, B appear. An arrow A$\to$B gives the share of visual tokens (\%) where A is read before B, for Qwen3.5-2B/4B \edit{on $4000$ images}.}
\label{fig:flowchart}
\end{figure}
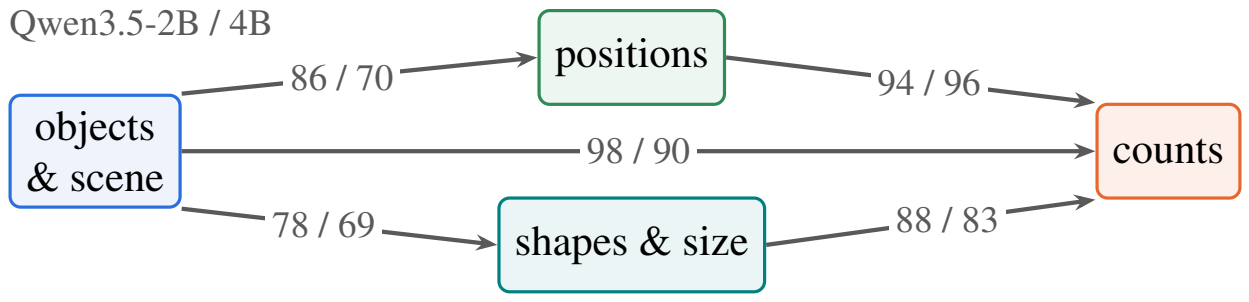

Beyond local and global, we assign a subset of readout tokens to seven content categories: objects \& scene, colors, shapes \& size, lines \& orientation, textures, positions and counts. For every visual token of $4000$ WIT images we record the layer at which a \edit{frequency-matched} subset of each category first enters its top-$5$, and compare the order of first appearances (\cref{fig:flowchart}). Compact objects are often recognized early, without any trace of reasoning or combination of the image's content, and only then are texture, color or position identified. Counts reliably come last, after recognition, as \edit{counting} builds on the objects it counts.

\begin{finding}
Across layers the readout tracks how the model reads an image: objects first, appearance next, counts last.
\end{finding}

%% file: sec/5_writing.tex
\subsection{The model relies on the J-space}
\label{sec:deletion}

The edits of~\cref{sec:write_method} test whether the model uses what the lens reads, and they double as a language-guided steering tool. We first delete the $k=16$ J-space reconstruction of every visual token after every layer of Qwen3.5-4B, and compare with a control that removes the same norm at every layer and token along a random $16$-dimensional subspace. Deletion removes only $6\,\%$ of the activation norm, yet costs $22$ points on a battery of $52$ visual questions, each asked with the image before and after the question, while the random control costs nothing (\cref{tab:deletion}). The damage falls on what the image shows, its content, text and people, and the cross-entropy (CE) of the model's own caption rises by $0.35$ nats per token over the random control. Color questions and localization are spared: on $300$ RefCOCO referring expressions the intersection over union (IoU) of the predicted box is unchanged. The J-space is thus a small part of the visual tokens that carries their meaning, while positions are stored elsewhere, which makes it a precise target for edits.

\begin{table}[t]
\centering
\footnotesize
\setlength{\tabcolsep}{3.2pt}
\begin{tabular}{@{}lrrrrl@{}}
\toprule
 & & No & J-space & \multicolumn{2}{c}{Deleted $-$ random edit} \\
Task & $n$ & edit & deleted & \multicolumn{2}{c}{[$95\,\%$ interval]} \\
\midrule
\multicolumn{6}{@{}l}{\textit{Visual questions, accuracy (\%)}} \\
All questions        & 52  & 72.1 & 51.0 & \cellloss$\mathbf{-22.1}$ & \cellflush\cellloss\cig{-33}{-12} \\
\quad content        & 16  & 90.6 & 62.5 & \cellloss$-28.1$ & \cellflush\cellloss\cig{-47}{-9} \\
\quad text in image  & 12  & 54.2 & 25.0 & \cellloss$-33.3$ & \cellflush\cellloss\cig{-58}{-8} \\
\quad person         & 10  & 80.0 & 55.0 & \cellloss$-22.5$ & \cellflush\cellloss\cig{-45}{-5} \\
\quad color\filldown & 7   & 78.6 & 78.6 & \cellbest$+3.6$  & \cellflush\cellbest\cig{-11}{21} \\
\specialrule{\lightrulewidth}{0pt}{\belowrulesep}
\multicolumn{6}{@{}l}{\textit{Own caption and localization}} \\
Caption cross-entropy & 100 & 0.36 & 0.74 & \cellloss$+0.35$ & \cellflush\cellloss\cig{0.31}{0.39} \\
RefCOCO box IoU (\%)\filldown & 300 & 76.5 & 75.7 & \cellbest$-0.8$ & \cellflush\cellbest\cig{-2.2}{0.7} \\
\specialrule{\heavyrulewidth}{0pt}{\belowbottomsep}
\end{tabular}
\caption{\textbf{Deleting the J-space costs content, text and person questions and spares color and localization.} Scores of Qwen3.5-4B before and after deleting the J-space of all visual tokens (cross-entropy in nats/token); the last column subtracts a random edit of the same norm (orange: significant loss, green: not significant).}
\label{tab:deletion}
\end{table}

\begin{figure}[t]
    \centering
    \includegraphics[width=\linewidth]{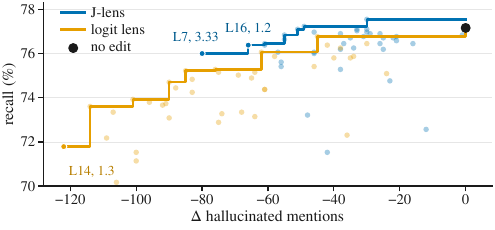}
    \caption{\textbf{The J-lens dominates at low recall cost.} Recall against the change in hallucinated mentions for Qwen3.5-4B; each dot is one combination of lens, layer and strength ($82$ in total, $500$ tuning images), lines connect the highest recall reachable at each reduction (labels: layer, strength). J-lens edits keep recall within $1.2$ points of no edit while removing up to $80$ hallucinations; the logit lens removes up to $122$ at a cost of $5.4$ points.}
    \label{fig:anti-hallucination-pareto}
\end{figure}

\begin{finding}
The J-space of the visual tokens carries much of what the model recognizes in the image; color and where things are survive its deletion.
\end{finding}

\subsection{Ablation removes concepts}
\label{sec:ablation}

\begin{figure*}[t]
\centering\footnotesize
\input{figs/swap_orbit}
\caption{\textbf{A swapped city is carried through two reasoning steps.} Qwen3.5-4B is asked ``Which currency do people use here? Answer with one word.'' about the ArcelorMittal Orbit in London. Swapping \emph{London} for \emph{Tokyo} in all visual tokens at layers $10$--$16$ changes the city at layer~$27$, the country and the answer.}
\label{fig:swap}
\end{figure*}
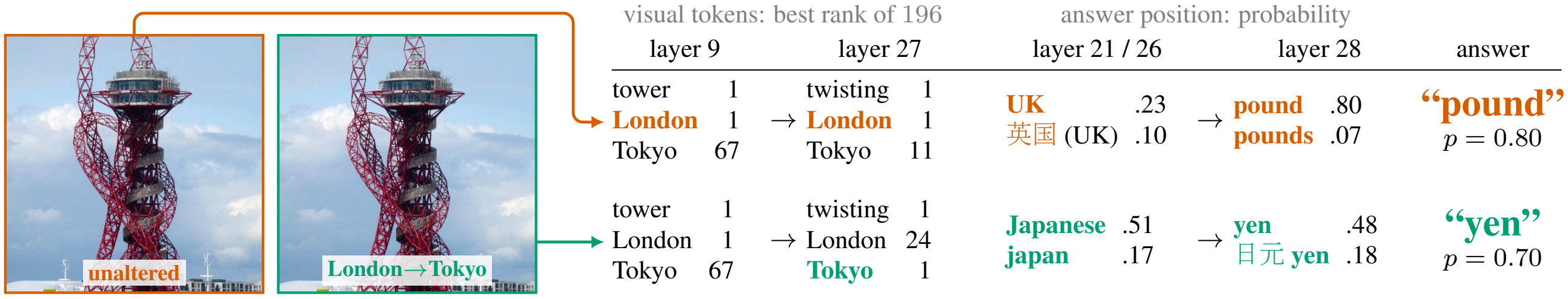

Ablating an object's J-lens vectors at all visual tokens, at layers $10$--$16$ of Qwen3.5-4B and $11$--$17$ of Gemma-3-4B, removes it from first place in the model's object list in $38\,\%$ and $50\,\%$ of $149$ images, respectively, against at most $3\,\%$ for random directions of the same norm. Ablating the second object instead moves the first in only $1$--$2\,\%$ of images, so the effect is specific to the concept. Restricting the ablation to positions where the object is among the $15$ most probable readout words demotes it in only $15\,\%$ and $10\,\%$ of images: the concept is also held where the lens does not rank it highly, so an edit has to cover all visual tokens. Ablation thus removes one named concept from what the model sees.

\textbf{Hallucinations.} For targeted hallucination removal, we repeat the experiment of \citet{jiang2024interpreting} with both lenses on $500$ COCO 2014 validation images~\cite{lin2014coco,karpathy2015deep}: object words whose lens vector is only weakly active in the visual tokens are flagged as potential hallucinations and projected out at one layer, with a threshold and strength tuned per method (\cref{tab:qwen-sec52-f1,fig:anti-hallucination-pareto}). The logit lens removes more hallucinations, but also many real objects: it trades lower hallucinations for lower recall. The J-lens is more precise: at every recall cost up to $1.2$ points it removes more hallucinations than the logit lens, and it removes $11\,\%$ of the $620$ hallucinated mentions at a cost of $0.8$ points. Where recall matters, the J-lens thus replaces the logit lens. On LLaVA-1.5-7B~\cite{liu2024improved}, the tuned J-lens edit removes fewer hallucinations than on Qwen3.5-4B but costs only $0.3$ recall points\edit{ and removes seven times more per point of recall lost} than the logit lens at the published setting.

\begin{table}[t]
\centering
\footnotesize
\setlength{\tabcolsep}{3.5pt}
\resizebox{\linewidth}{!}{%
\begin{tabular}{@{}lcccccc@{}}
\toprule
 & & & Hallucinations & Object & \multicolumn{2}{c}{Removed / recall pt} \\
Model & Layer & $\alpha$ & removed (\%) & recall (\%) & J-lens & logit lens \\
\specialrule{\lightrulewidth}{\aboverulesep}{0pt}
\fillup Qwen3.5-4B   & 7  & 3.33 & \cellbest\textbf{12.9} & 76.0\,($-1.2$) & 69 & 23 \\
\filldown LLaVA-1.5-7B\footnotemark & 10 & 7.30 & 8.9 & \cellbest\textbf{80.0}\,($\mathbf{-0.3}$) & \cellbest\textbf{204} & 28$^\dagger$ \\
\specialrule{\heavyrulewidth}{0pt}{\belowbottomsep}
\end{tabular}}
\caption{\textbf{The J-lens removes hallucinations at little recall cost on both models.} J-lens edit with the largest reduction of hallucinated mentions ($620$ and $596$ without edit), layer and strength $\alpha$ tuned on $500$ COCO images, and hallucinations removed per recall point lost, against the logit-lens edit with the largest reduction (green: best per column). $^\dagger$Published layer and strength, not tuned.}
\label{tab:qwen-sec52-f1}
\end{table}
\footnotetext{Our reproduction of \citet{jiang2024interpreting} on \edit{LLaVA-1.5} with the authors' code matches the published CHAIR$_s$ within $8\,\%$ ($45.2$ vs.\ $42.0$) and the unedited baseline within $5\,\%$; the remaining gap lies in the captions themselves, as the released captions differ from those the released code generates even on images the edit leaves untouched. We did not tune the logit-lens edit on \edit{LLaVA-1.5}, so~\cref{fig:anti-hallucination-pareto} shows the frontier for Qwen3.5-4B only.}

\subsection{Swaps propagate through reasoning}
\label{sec:swap}

A swap replaces one concept by another at all visual tokens and asks a question whose answer depends on it. In~\cref{fig:swap}, the J-lens vector of \emph{London} is removed from a photo of the ArcelorMittal Orbit and the vector of \emph{Tokyo} added at the same strength; asked for the local currency, the model answers \emph{yen}. The answer word itself barely appears in the visual tokens (probability below $0.05$ in $97\,\%$ of successful swaps): the model infers it from the swapped city in the residual stream of the following text tokens. This is the two-hop structure of multimodal knowledge recall~\cite{venhoff2025laterecallexplainingtwohop}: the entity is resolved from the image first, and what the model knows about it is retrieved afterwards. Among the $30$ \edit{of $100$} WIT city images whose city is readable in the J-lens of the visual tokens, switching the city name results in the target city's currency in $88\,\%$ of cases ($93\,\%$ with the question first).

\begin{figure}[t]
\centering
\begin{tikzpicture}
\definecolor{tokgreen}{HTML}{009E73}%
\begin{axis}[
  width=\linewidth, height=3.3cm, ybar=1pt, bar width=11pt,
  ymin=0, ymax=105, ytick={0,50,100}, ylabel={swap success (\%)}, ylabel style={font=\footnotesize},
  symbolic x coords={city,country,language,continent,currency},
  xtick=data, xticklabel style={font=\footnotesize, align=center},
  xticklabels={\vphantom{l}city\\(0),\vphantom{l}country\\(1),\vphantom{l}language\\(2),\vphantom{l}continent\\(2),\vphantom{l}currency\\(2)},
  yticklabel style={font=\footnotesize}, yticklabel={\pgfmathprintnumber[assume math mode=true]{\tick}},%
  axis lines*=left, enlarge x limits=0.12,
]
\addplot[fill=tokgreen, draw=none,
  error bars/.cd, y dir=both, y explicit, error bar style={black, line width=0.5pt}] coordinates {
  (city,86) += (0,5) -= (0,7) (country,90) += (0,5) -= (0,5) (language,68) += (0,8) -= (0,7)
  (continent,94) += (0,4) -= (0,6) (currency,84) += (0,6) -= (0,7)};
\addplot[fill=black!45, draw=none, nodes near coords={\pgfmathprintnumber[assume math mode=true]{\pgfplotspointmeta}},
  nodes near coords style={font=\scriptsize, text=black!65, inner sep=1.5pt}] coordinates {
  (city,0) (country,1) (language,4) (continent,5) (currency,3)};
\end{axis}
\pgfresetboundingbox\path (-33.66992pt,-27.50949pt) rectangle (192.33641pt,55.95143pt);%
\end{tikzpicture}
\caption{\textbf{Swaps hold at population scale.} Share of swaps that give the target city's answer, by reasoning steps (brackets), on the $89$ of $170$ WIT city images whose city the J-lens reads in the visual tokens (top-$3$ at $\geq 4$ of layers 12--24 and $\geq 5$ tokens); \edit{gray}: random noun; bars: $95\,\%$ intervals.}
\label{fig:swap_pop}
\end{figure}
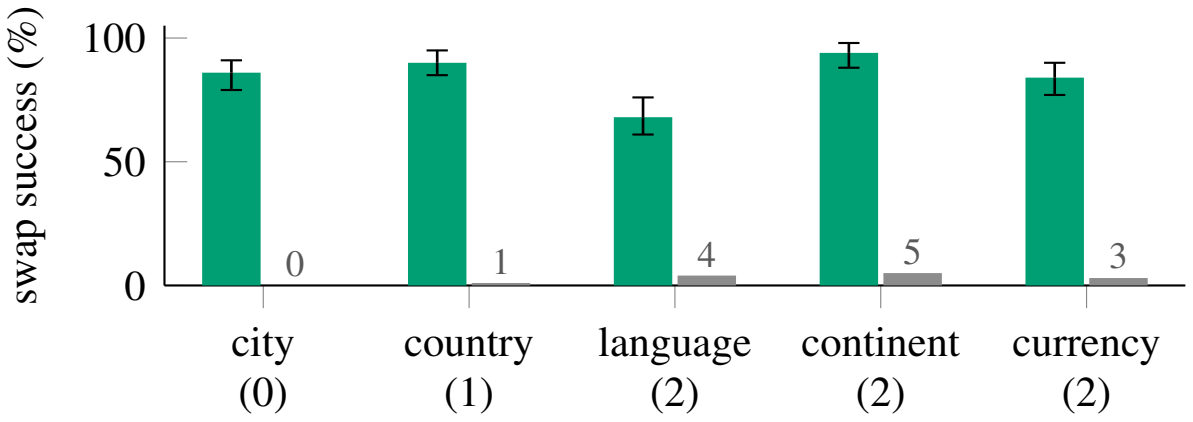

\begin{finding}
A concept written into the J-space of the visual tokens is used by the model like a seen one: it changes the answer and is carried through later reasoning steps.
\end{finding}

\begin{figure*}[t]
\centering\scriptsize
\setlength{\tabcolsep}{3pt}%
\definecolor{injgreen}{HTML}{009E73}%
\newcommand{\birdpanel}[1]{\begin{tikzpicture}%
  \node[anchor=south west, inner sep=0pt, outer sep=0pt] (im) at (0,0) {\includegraphics[width=0.93\linewidth]{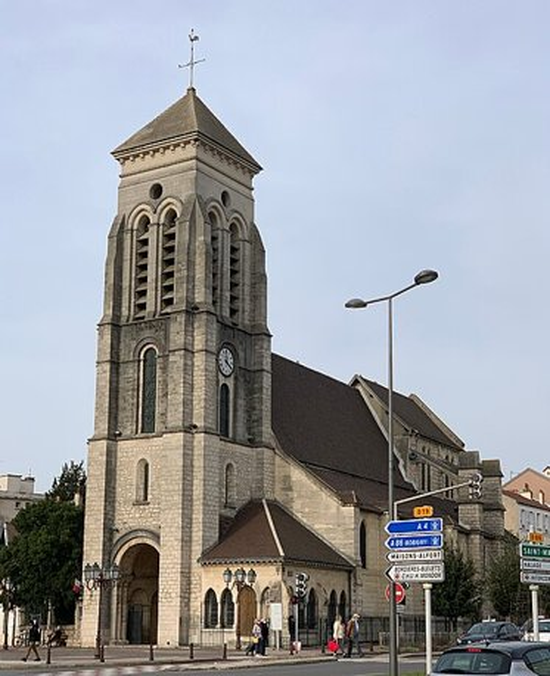}};%
  \path (im.north east); \pgfgetlastxy{\bpW}{\bpH}\pgfmathsetmacro{\bpx}{\bpW/13}\pgfmathsetmacro{\bpy}{\bpH/16}%
  \begin{scope}[overlay, shift={(0pt,\bpH)}, x=\bpx pt, y=-\bpy pt]
    \foreach \i in {1,...,12} \draw[white, opacity=0.4, line width=0.2pt] (\i,0) -- (\i,16);
    \foreach \i in {1,...,15} \draw[white, opacity=0.4, line width=0.2pt] (0,\i) -- (13,\i);
    \draw[black!35, line width=0.4pt] (0,0) rectangle (13,16);
    #1
  \end{scope}\end{tikzpicture}}
\newcommand{\birdwin}[4]{\fill[injgreen, fill opacity=0.4] (#3,#1) rectangle ({#4+1},{#2+1});
  \draw[injgreen, line width=0.8pt] (#3,#1) rectangle ({#4+1},{#2+1});}
\newcommand{\birdplace}[4]{\draw[white, line width=1.5pt] (#3,#1) rectangle ({#4+1},{#2+1});
  \draw[black, line width=0.8pt, dash pattern=on 2.4pt off 1.6pt] (#3,#1) rectangle ({#4+1},{#2+1});}
\begin{tabular}{@{}*{4}{>{\raggedright\arraybackslash}p{0.235\textwidth}}@{}}
\textbf{No edit} & \textbf{Injected, not detected} & \textbf{Injected, wrong place} & \textbf{Injected and located} \\
\birdpanel{} &
\birdpanel{\birdwin{2}{4}{3}{5}} &
\birdpanel{\birdwin{13}{15}{4}{6}\birdplace{7}{11}{6}{11}} &
\birdpanel{\birdwin{8}{10}{3}{5}\birdplace{7}{9}{4}{6}} \\
\emph{``There is no bird visible in this image. The image shows a stone church with a tall bell tower \ldots''} &
\emph{``There is no bird visible in this image. The image shows a stone church with a tall bell tower \ldots''} &
\emph{``The bird in the image is located on the roof of the church tower, perched near the top of the structure \ldots''} &
\emph{``The bird in the image is located on the clock face of the church tower \ldots\ likely a pigeon or dove''} \\
\end{tabular}
\caption{\textbf{Where the bird lands depends on the window.} Qwen3.5-4B is asked ``Where is the bird in this image?'' after \emph{bird} is injected into a $3\times3$ window (shaded). Below each image is the model's answer; the dashed box marks the place it names.}
\label{fig:inject}
\end{figure*}

\subsection{Local injection needs attention}
\label{sec:injection}

Injection adds a J-lens vector to a group of patches in a set of layers. Injected into all image patches of Qwen3.5-4B, one of $12$ nouns appears in the model's one-sentence description of $31$ images in $66\,\%$ of cases, though it mostly takes the scene's place in the description. Injected into a $3\times3$ window, it can be placed in the image (\cref{fig:inject}): asked where the bird is, the model locates an injected \emph{bird} in $47\,\%$ of $139$ bird-free Wikimedia Commons images for some window, and in $5.2\,\%$ of all windows. A local injection needs a question that names the concept; without one, the model names it only for windows of $8\times8$ tokens or more.

\paragraph{What makes a window injectable.}
  Two properties of a window, measured on the clean image, predict whether a bird injected
  there is reported (Qwen3.5-4B, $3\times3$ windows, ``Where is the bird in this image?'').

  \textbf{Attention.} Windows that the full-attention layers already read succeed more often.
  The attention flow from the window into the tokens after the image separates successful from
  failed windows with a median per-image AUC of $0.78$.

  \textbf{Prior fullness.} Windows whose J-space already holds more content fail more often.
  The share of $\lVert H_l^p\rVert^2$ explained by the window's five strongest J-lens concepts at
  \edit{layer} $l=14$ separates failed from successful windows with a median per-image AUC of $0.72$.

\begin{pitfall}
A concept that the lens reads in a patch is not necessarily used: the model uses it only where it attends.
\end{pitfall}

%% file: figs/swap_orbit.tex
\definecolor{lonred}{HTML}{D55E00}
\definecolor{tokgreen}{HTML}{009E73}%
\newcommand{\lon}[1]{\textcolor{lonred}{\textbf{#1}}}
\newcommand{\tok}[1]{\textcolor{tokgreen}{\textbf{#1}}}
\newcommand{\rkc}[3]{\begin{tabular}{@{}l@{\hspace{5pt}}r@{}}#1\\#2\\#3\end{tabular}}
\newcommand{\rkb}[2]{\begin{tabular}{@{}l@{\hspace{5pt}}r@{}}#1\\#2\end{tabular}}
\newcommand{\cjk}[1]{\begin{CJK}{UTF8}{gbsn}#1\end{CJK}}
\begin{tikzpicture}[x=1cm,y=1cm,font=\footnotesize,
  cell/.style={anchor=west,inner sep=0pt},
  hd/.style={anchor=base,inner sep=0pt},
  grp/.style={anchor=base,inner sep=0pt,text=gray},
  lbl/.style={anchor=south,fill=white,fill opacity=.85,text opacity=1,inner sep=1.6pt,font=\scriptsize\bfseries},
  link/.style={-{Latex[length=4pt,width=4pt]},line width=.9pt,rounded corners=3pt}]
\def\s{2.8}
\def\g{.18}
\def\yt{-.12}
\def\ra{-1.07}
\def\rb{-2.38}
\def\xt{6.62}
\node[anchor=north west,inner sep=0] (A) at (0,\yt) {\includegraphics[width=\s cm]{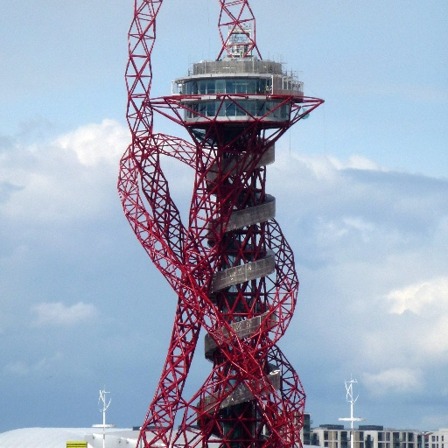}};
\node[anchor=north west,inner sep=0] (B) at (\s+\g,\yt) {\includegraphics[width=\s cm]{figs/swap_orbit.jpg}};
\draw[lonred,line width=.8pt] (A.south west) rectangle (A.north east);
\draw[tokgreen,line width=.8pt] (B.south west) rectangle (B.north east);
\node[lbl,text=lonred] at ([yshift=2pt]A.south) {unaltered};
\node[lbl,text=tokgreen] at ([yshift=2pt]B.south) {London$\to$Tokyo};
\draw[link,lonred] (A.north) |- (\xt-.42,\yt+.24) |- (\xt-.08,\ra);
\draw[link,tokgreen] (B.east |- 0,\rb) -- (\xt-.08,\rb);
\def\ca{\xt}\def\cb{\xt+1.72}\def\cc{\xt+2.12}\def\cd{\xt+4.3}\def\ce{\xt+6.38}\def\cf{\xt+6.78}\def\ch{\xt+9.62}
\node[grp] at ({(\ca+\cc+1.62)/2},.02) {visual tokens: best rank of $196$};
\node[grp] at ({(\cd+\cf+1.9)/2},.02) {answer position: probability};
\node[hd] at (\ca+.8,-.36) {layer 9};
\node[hd] at (\cc+.81,-.36) {layer 27};
\node[hd] at (\cd+1.0,-.36) {layer 21 / 26};
\node[hd] at (\cf+.95,-.36) {layer 28};
\node[hd] at (\ch,-.36) {answer};
\draw[line width=.4pt] (\xt,-.5) -- (\ch+.75,-.5);
\node[cell] at (\ca,\ra) {\rkc{tower & 1}{\lon{London} & 1}{Tokyo & 67}};
\node[cell] at (\cb,\ra) {$\rightarrow$};
\node[cell] at (\cc,\ra) {\rkc{twisting & 1}{\lon{London} & 1}{Tokyo & 11}};
\node[cell] at (\cd,\ra) {\rkb{\lon{UK} & .23}{\lon{\cjk{英国}} (UK) & .10}};
\node[cell] at (\ce,\ra) {$\rightarrow$};
\node[cell] at (\cf,\ra) {\rkb{\lon{pound} & .80}{\lon{pounds} & .07}};
\node[anchor=center,inner sep=0] at (\ch,\ra) {\begin{tabular}{@{}c@{}}\textcolor{lonred}{\textbf{\large ``pound''}}\\$p=0.80$\end{tabular}};
\node[cell] at (\ca,\rb) {\rkc{tower & 1}{London & 1}{Tokyo & 67}};
\node[cell] at (\cb,\rb) {$\rightarrow$};
\node[cell] at (\cc,\rb) {\rkc{twisting & 1}{London & 24}{\tok{Tokyo} & 1}};
\node[cell] at (\cd,\rb) {\rkb{\tok{Japanese} & .51}{\tok{japan} & .17}};
\node[cell] at (\ce,\rb) {$\rightarrow$};
\node[cell] at (\cf,\rb) {\rkb{\tok{yen} & .48}{\tok{\cjk{日元} yen} & .18}};
\node[anchor=center,inner sep=0] at (\ch,\rb) {\begin{tabular}{@{}c@{}}\textcolor{tokgreen}{\textbf{\large ``yen''}}\\$p=0.70$\end{tabular}};
\end{tikzpicture}

%% file: sec/6_discussion.tex
\section{Discussion and Limitations}
\label{sec:discussion}

\textbf{An auditable workspace.}
Visual tokens never read or write a word of their own, so their computation is invisible to methods that read a token through its own input or output. The text-fitted J-lens makes it legible and editable: what a VLM has recognized can be read before it answers, and a concept can be removed or replaced by name, without image data. Hallucination removal (\cref{sec:ablation}) becomes an edit of named concepts the model relies on (\cref{sec:deletion}).

\textbf{Where the structure comes from.}
The vision encoder is pretrained to align images with their captions~\cite{zhai2023siglip,tschannen2025siglip2}, and nothing in this objective requires every patch of an object to carry the object's name. Accordingly, the name of a large uniform object concentrates on one or two tokens, while a small expressive object spreads into neighboring tokens. The encoder also delivers its patches in the language model's embedding space, so the decoder receives objects that are already recognized: their names appear very early, and their appearance is described only in later layers. Counts and relations come last, since they combine information from many patches, which attention gathers over many layers. How specific a readout is follows the pretraining data: familiar objects and well-known scenes read out as specific nouns, ambiguous regions only as a category, a shape or a texture.

\textbf{Writing visual tokens.}
Image pretraining data consists mostly of photographs of real scenes, taken from typical viewpoints and in typical contexts~\cite{torralba2011unbiased}, while a sentence may assert anything. Multimodal models depend on how often a concept, or a combination of concepts, occurs in their pretraining data~\cite{udandarao2024zeroshot,qu2025cooccurrence}. An injected concept therefore has to fit the model's representation of meaningful images to be accepted, and the region it is written into has to be attended to (\cref{sec:injection}); otherwise the model denies it or notices the alteration, typically when it contradicts features already recognized in the region. A denial does not show that the concept went unseen, as VLMs can register a change and still answer from memorized knowledge~\cite{vo2025biased}. Whole-image edits and swaps, which do not compete with a local prior, are thus far more reliable than local injections.

\textbf{Limitations.}
Below an early cutoff, the readouts of both modalities are dominated by punctuation, whitespace and special tokens, a floor our fits trace partly to the slower convergence of the corpus-averaged Jacobian far from the output; fitting with higher precision on more text might extend the lens to earlier layers. Erasing concepts transfers to Gemma-3-4B unchanged, while writing degrades to noise, as \edit{Gemma-3} already reports a concept mentioned in the text prompt that the image does not contain.

\section{Conclusion}
\label{sec:conclusion}

The tools that put a language model's activations into words had so far been confined to text. We showed that a J-lens fitted on text alone reads the visual tokens of VLMs, that its readout exposes how the model interprets an image, from objects to counts, and that the model relies on this workspace for what it sees. Writing into it changes what the model reports and reasons about the image, reliably for whole-image edits and locally where the model attends. Because every direction comes in closed form from a lens fitted on text, the same reading and writing applies unchanged to any modality a language model consumes, making the verbal workspace a common interface to inspect and steer multimodal models.

%% file: sec/X_suppl.tex
\clearpage
\setcounter{page}{1}
\renewcommand{\thepage}{S\arabic{page}}%
\maketitlesupplementary
\phantomsection\label{sec:supp}%
\newcommand{\suppltoc}[2]{\noindent\hyperref[#1]{\ref*{#1}\hspace{0.7em}#2}\dotfill\hyperref[#1]{\pageref*{#1}}\par}
\newcommand{\suppltocnn}[2]{\noindent\hyperref[#1]{#2}\dotfill\hyperref[#1]{\pageref*{#1}}\par}
\noindent{\large\bfseries Contents}\par\smallskip
{\small
\suppltoc{sec:intro}{Introduction}
\suppltoc{sec:related}{Related Work}
\suppltoc{sec:method}{Method}
\hspace{1.5em}\suppltoc{sec:read_method}{Reading visual tokens}
\hspace{1.5em}\suppltoc{sec:write_method}{Writing visual tokens}
\suppltoc{sec:results}{Experiments and Results}
\hspace{1.5em}\suppltoc{sec:setup}{Experimental setup}
\hspace{1.5em}\suppltoc{sec:reading_onset}{The J-lens reads visual tokens}
\hspace{1.5em}\suppltoc{sec:local_global}{Local and global concepts}
\hspace{1.5em}\suppltoc{sec:traces}{Readouts trace visual reasoning}
\hspace{1.5em}\suppltoc{sec:deletion}{The model relies on the J-space}
\hspace{1.5em}\suppltoc{sec:ablation}{Ablation removes concepts}
\hspace{1.5em}\suppltoc{sec:swap}{Swaps propagate through reasoning}
\hspace{1.5em}\suppltoc{sec:injection}{Local injection needs attention}
\suppltoc{sec:discussion}{Discussion and Limitations}
\suppltoc{sec:conclusion}{Conclusion}
\suppltocnn{sec:refs}{References}
\suppltocnn{sec:supp}{Supplementary Material}
\hspace{1.5em}\suppltoc{sec:app_impl}{Implementation Details}
\hspace{1.5em}\suppltoc{sec:app_related}{Extended Related Work}
\hspace{1.5em}\suppltoc{sec:app_token_depth}{Visual Tokens Drift toward Text with Depth}
\hspace{1.5em}\suppltoc{sec:app_reasoning}{Internal Reasoning}
\hspace{1.5em}\suppltoc{sec:app_directed}{Directed Modulation}
\hspace{1.5em}\suppltoc{sec:app_imglens}{Image-Fitted J-Lens}
\hspace{1.5em}\suppltoc{sec:app_selectivity}{Selectivity and Sensitivity}
\hspace{1.5em}\suppltoc{sec:alignment}{Alignment Auditing}
\hspace{1.5em}\suppltoc{sec:app_multitoken}{Future Work: Multi-Token Concepts}
\hspace{1.5em}\suppltocnn{sec:supp_bib}{References}
}

\appendix
\label{sec:appendix}

\makeatletter
\gdef\@extra@binfo{@S}
\gdef\supp@inpaper#1{\ifcsname b@#1\endcsname\expandafter\ifx\csname b@#1\endcsname\relax\expandafter\expandafter\expandafter\@secondoftwo\else\expandafter\expandafter\expandafter\@firstoftwo\fi\else\expandafter\@secondoftwo\fi}
\gdef\@extra@b@citeb{\supp@inpaper{\@citeb}{}{@S}}
\gdef\supp@writecites{\let\supp@cites\@empty
  \@for\supp@key:=\NAT@cite@list\do{\supp@inpaper{\supp@key}{}{\edef\supp@cites{\ifx\supp@cites\@empty\else\supp@cites,\fi\supp@key}}}%
  \ifx\supp@cites\@empty\else\immediate\write\@auxout{\string\citation{\supp@cites}}\fi}
\let\supp@sortcites\NAT@sort@cites
\patchcmd{\NAT@sort@cites}{\expandafter\immediate\expandafter\write\expandafter\@auxout\expandafter{\expandafter\string\expandafter\citation\expandafter{\NAT@cite@list}}}{\supp@writecites}{}{\PackageError{suppl}{citation filter patch failed}{}}
\makeatother
\backrefsetup{disable}\backrefparscanfalse
\begin{bibunit}[ieeenat_fullname]
\setlength{\textfloatsep}{12pt plus 2pt minus 4pt}\setlength{\dbltextfloatsep}{12pt plus 2pt minus 4pt}%
\input{sec/appendix/related_table}
\input{sec/appendix/implementation}
\input{sec/appendix/related_extended}
\input{sec/appendix/token_depth}
\input{sec/appendix/reasoning}

\input{sec/appendix/directed}
\input{sec/appendix/imglens}

\input{sec/appendix/selectivity}

\input{sec/appendix/alignment}
\input{sec/appendix/multitoken}
\input{sec/appendix/qualitative}

\clearpage%
\phantomsection\label{sec:supp_bib}%
\makeatletter\patchcmd{\BRorg@thebibliography}{\global\c@NAT@ctr\z@}{\global\c@NAT@ctr\mainbibsize\relax}{}{\PackageError{suppl}{bibliography counter patch failed}{}}\makeatother
\makeatletter\gdef\@extra@b@citeb{@S}\makeatother%
{\small\renewcommand{\bibpreamble}{\noindent References [1]--[\mainbibsize] are listed in the main paper.\par\smallskip}%

}
\end{bibunit}
\makeatletter\gdef\@extra@binfo{}\gdef\@extra@b@citeb{}\global\let\NAT@sort@cites\supp@sortcites\makeatother

%% file: sec/appendix/related_table.tex
\begin{table*}[t]
\centering
\footnotesize
\setlength{\tabcolsep}{3.2pt}
\renewcommand{\arraystretch}{1.0}
\newcommand{\ind}{\hspace*{0.8em}}%
\newcommand{\hd}[1]{\multicolumn{1}{c}{\begin{tabular}[b]{@{}c@{}}#1\end{tabular}}}
\begin{tabular}{l cccc >{\raggedright\arraybackslash}p{2.75cm} ccccc}
\toprule
& \multicolumn{4}{c}{\textbf{Reading}} & \multicolumn{6}{c}{\textbf{Writing}} \\
\cmidrule(lr){2-5}\cmidrule(l){6-11}
Method & \hd{Visual\\tokens} & \hd{Words} & \hd{Middle\\layers} & \hd{Training-\\free} & \multicolumn{1}{l}{Acts on} & \hd{Named\\concept} & \hd{Fixed\\direction} & \hd{Image-\\free} & \hd{Chosen\\patches} & \hd{All four\\edits} \\
\specialrule{\lightrulewidth}{\aboverulesep}{0pt}
\rowcolor{gray!8}\multicolumn{11}{l}{\fillup\textit{Readouts and dictionaries}} \\
\ind Logit lens~\cite{nostalgebraist2021logitlens,neo2024towards} & \cmark & \cmark & \xmark & \cmark & \nmark & \nmark & \nmark & \nmark & \nmark & \nmark \\
\ind Tuned lens~\cite{belrose2023tuned} & \xmark & \cmark & \cmark & \xmark & \nmark & \nmark & \nmark & \nmark & \nmark & \nmark \\
\ind Sparse dictionaries~\cite{bricken2023monosemantic,pach2025sparseautoencoderslearnmonosemantic,kravets2026interpretabilitytransferlanguagevision} & \cmark & \xmark & \cmark & \xmark & dictionary latents & \pmark & \cmark & \pmark & \pmark & \xmark \\
\ind Multimodal neurons~\cite{schwettmann2023multimodal} & \cmark & \cmark & \pmark & \cmark & MLP neurons & \pmark & \xmark & \xmark & \xmark & \xmark \\
\ind LatentLens~\cite{krojer2026latentlens} & \cmark & \cmark & \cmark & \cmark & \nmark & \nmark & \nmark & \nmark & \nmark & \nmark \\
\ind Verbalization lens~\cite{feucht2026usingocrheadsverbalize} & \cmark & \cmark & \cmark & \cmark & visual tokens & \cmark & \cmark & \xmark & \xmark & \xmark \\
\ind J-lens on text~\cite{gurnee2026workspace} & \xmark & \cmark & \cmark & \cmark & text tokens & \cmark & \cmark & \cmark & \nmark & \cmark \\
\rowcolor{gray!8}\multicolumn{11}{l}{\textit{Training-free mitigation of object hallucinations}} \\
\ind VCD~\cite{leng2024vcd} & \nmark & \nmark & \nmark & \nmark & logits & \xmark & \xmark & \cmark & \xmark & \xmark \\
\ind OPERA~\cite{huang2024opera} & \nmark & \nmark & \nmark & \nmark & beam scores & \xmark & \xmark & \cmark & \xmark & \xmark \\
\ind DeCo~\cite{wang2025deco} & \nmark & \nmark & \nmark & \nmark & logits & \xmark & \xmark & \cmark & \xmark & \xmark \\
\ind PAI~\cite{liu2024pai} & \nmark & \nmark & \nmark & \nmark & attention, logits & \xmark & \xmark & \cmark & \xmark & \xmark \\
\ind Attention lens~\cite{jiang2025devilsmiddlelayerslarge} & \cmark & \cmark & \xmark & \cmark & attention & \xmark & \xmark & \cmark & \xmark & \xmark \\
\ind MAP~\cite{li2025map} & \nmark & \nmark & \nmark & \nmark & hidden states, logits & \xmark & \xmark & \cmark & \xmark & \xmark \\
\ind VTI~\cite{liu2025vti} & \nmark & \nmark & \nmark & \nmark & encoder, text tokens & \xmark & \cmark & \xmark & \xmark & \xmark \\
\ind ICT~\cite{chen2025ict} & \nmark & \nmark & \nmark & \nmark & attention heads & \xmark & \cmark & \xmark & \xmark & \xmark \\
\ind Nullu~\cite{yang2025nullu} & \nmark & \nmark & \nmark & \nmark & MLP weights & \xmark & \cmark & \xmark & \xmark & \xmark \\
\ind VaLSe~\cite{chen2025valse} & \nmark & \nmark & \nmark & \nmark & hidden states & \xmark & \cmark & \xmark & \xmark & \xmark \\
\ind VISTA~\cite{li2025vista} & \nmark & \nmark & \nmark & \nmark & text tokens, logits & \xmark & \xmark & \cmark & \xmark & \xmark \\
\ind IRI~\cite{li2026iri} & \nmark & \nmark & \nmark & \nmark & attention, MLP outputs & \xmark & \xmark & \xmark & \xmark & \xmark \\
\ind ProjectAway~\cite{jiang2024interpreting} & \cmark & \cmark & \xmark & \cmark & visual tokens & \cmark & \cmark & \cmark & \xmark & \xmark \\
\specialrule{\lightrulewidth}{\aboverulesep}{0pt}
\rowcolor{okgreen!14}\fillup\filldown\ind \textbf{J-lens (ours)} & \cmark & \cmark & \cmark & \cmark & \textbf{visual tokens} & \cmark & \cmark & \cmark & \cmark & \cmark \\
\specialrule{\heavyrulewidth}{0pt}{\belowbottomsep}
\end{tabular}
\caption{\textbf{Only the J-lens reads visual tokens in words and writes named concepts into chosen patches.} \emph{Reading}: decodes visual tokens, in vocabulary words without labeling, in the middle layers, with no trained readout. \emph{Writing}: where the edit acts, whether a word names the concept, whether the direction is the same for every image and built without images (hyperparameters aside), whether it can be confined to chosen patches and covers deletion, ablation, swap and injection. \cmark\ yes, \xmark\ no, \pmark\ partly, \nmark\ not applicable.}
\label{tab:app_related}
\end{table*}

%% file: sec/appendix/implementation.tex
\section{Implementation Details}\label{sec:app_impl}

\textbf{Models.} Qwen3.5-2B, Qwen3.5-4B, Gemma-3-4B and LLaVA-1.5-7B run in bfloat16 with greedy decoding unless stated otherwise. They have $24$, $32$, $34$ and $32$ decoder blocks and turn an image into $196$, $196$, $256$ and $576$ visual tokens. Qwen3.5 sees images at $448$ pixels per side, one visual token per $32\times32$ pixels, and Gemma-3 and LLaVA-1.5 at their native $896$ and $336$ pixels. Layer $l$ is the output of block $l$ and is read with $J_l$, where $J_L = I$. Every edit is a forward hook on block outputs during the prefill, so generated tokens are never edited.

\textbf{J-lens.} The lenses of Qwen3.5 and Gemma-3 are the public releases~\cite{neuronpedia2026jlens}, fitted with the code of \citet{gurnee2026workspace} on $1000$, $283$ and $546$ WikiText-103~\cite{merity2017wikitext} sequences for Qwen3.5-4B, Qwen3.5-2B and Gemma-3-4B. We fit the lens of LLaVA-1.5-7B with the same code on $1000$ sequences of $128$ tokens in $7.4$ hours on one NVIDIA H100 graphics processing unit (GPU). Lenses fitted on ten disjoint sets of $100$ sequences differ as $1/n$ sampling noise predicts, which puts the $1000$-sequence lens within a cosine of $0.99$ of its limit from layer~$6$ on.

\textbf{J-space.} The pursuit of~\cref{eq:jspace} runs over the full vocabulary. Starting from $r = H_l^t$, each of the $k=16$ steps picks the token $b$ that maximizes $\langle v_l^b, r\rangle/\|v_l^b\|$ and subtracts the projection of $r$ onto $v_l^b$ if its coefficient is positive, and a token picked twice adds up its coefficients. The residual $r$ is kept in single precision.

\textbf{Edits.} Deletion runs the pursuit on the edited residual of every visual token after every block, and its control removes the same norm along a random $16$-dimensional subspace, with two seeds. Object ablation removes the span of the J-lens vectors of the variants of a word, with and without a leading space and capital, in singular and plural. The swap replaces the component along the unit J-lens vector $\hat v_l^a$ by the same component along $\hat v_l^b$, $H_l^t \leftarrow H_l^t - \langle \hat v_l^a, H_l^t\rangle(\hat v_l^a - \hat v_l^b)$. Injection uses $\alpha = 1$ on whole images and $\alpha = 4$ in $3\times3$ windows, which adds $6\,\%$ and $15\,\%$ of the residual norm. The hallucination edit follows the protocol of \citet{jiang2024interpreting}: captions are generated for the prompt ``Please describe this image in detail.'' with beam search of width $5$ and at most $512$ new tokens and scored with the synonym lists of CHAIR~\cite{rohrbach2018chair}, and the edit projects out the unit J-lens vector of each flagged object word. On $500$ COCO images we tune first the layer, over layers $6$--$25$ of Qwen3.5-4B and $10$, $17$ and $23$ of LLaVA-1.5-7B, and then the strength, by a golden-section search of $7$ steps at the best layers.

\textbf{Data and statistics.} \Cref{fig:overlap} draws $1000$ images without replacement from $20{,}000$ filtered Wikipedia-based Image Text (WIT) rows~\cite{srinivasan2021wit} (NumPy \texttt{default\_rng}, seed $0$), and its null pairs every image with another image's caption through a fixed derangement (seed $1$). COCO images come from the 2014 validation set in the Karpathy split~\cite{lin2014coco,karpathy2015deep}. Intervals are percentile bootstrap intervals over images with $20{,}000$ resamples. \Cref{tab:deletion} resamples its $52$ questions $100{,}000$ times and tests with paired sign flips.

\textbf{Cost and software.} Once $J_l$ is fitted, reading a visual token takes one product with $J_l$ and one with $U$, which the pursuit repeats $k$ times. On one AMD Radeon PRO W7800 GPU with $48$\,GB, a forward pass of Qwen3.5-4B on image and prompt takes $0.1$\,s, the readout of all visual tokens at all layers $0.35$--$0.5$\,s and their pursuit $1$--$2$\,s. Ablation, swap and injection use directions computed once per word and layer, and add one inner product and one vector addition per edited token and layer. We use Python 3.12, PyTorch 2.13 and Transformers 5.17 (4.37.2 for the code of \citet{jiang2024interpreting}), and H100 and H200 GPUs for the lens fit and~\cref{sec:app_reasoning}.

%% file: sec/appendix/related_extended.tex
\section{Extended Related Work}\label{sec:app_related}

\Cref{tab:app_related} compares the J-lens with the readouts of~\cref{sec:related} and with training-free methods against object hallucinations in vision-language models (VLMs), the edits closest to~\cref{sec:ablation}.

\textbf{Reading.} The logit lens decodes visual tokens from the late-middle layers on~\cite{neo2024towards} and fails in the middle ones (\cref{fig:overlap}), where VLMs process them~\cite{jiang2025devilsmiddlelayerslarge}. The tuned lens~\cite{belrose2023tuned} and sparse dictionaries~\cite{bricken2023monosemantic,pach2025sparseautoencoderslearnmonosemantic} read the middle layers but are trained for every model, and dictionary features carry no names until they are labeled. Multimodal neurons~\cite{schwettmann2023multimodal} are found with images and are expressive only in single layers (\cref{fig:overlap}), and LatentLens~\cite{krojer2026latentlens} reads visual tokens without writing them. The verbalization lens~\cite{feucht2026usingocrheadsverbalize} comes closest, training-free and able to swap what it reads, yet the J-lens reads more visual tokens from layer~$9$ on in Qwen3.5-4B and from layer~$16$ on in LLaVA-1.5 (\cref{sec:reading_onset}) and adds deletion, ablation and injection into chosen patches (\cref{sec:deletion,sec:ablation,sec:injection}). We show that the text-fitted J-lens of \citet{gurnee2026workspace} transfers to visual tokens.

\textbf{Object hallucinations.} Training-free methods act on the logits, as VCD~\cite{leng2024vcd}, OPERA~\cite{huang2024opera} and DeCo~\cite{wang2025deco}, on the attention, as PAI~\cite{liu2024pai} and the attention lens~\cite{jiang2025devilsmiddlelayerslarge}, or on the hidden states, as MAP~\cite{li2025map}, VTI~\cite{liu2025vti}, ICT~\cite{chen2025ict}, Nullu~\cite{yang2025nullu}, VaLSe~\cite{chen2025valse}, VISTA~\cite{li2025vista} and IRI~\cite{li2026iri}. The first two groups, MAP, VISTA and IRI recompute their correction for every input, while VTI, ICT, Nullu and VaLSe build fixed directions from tens to thousands of images. None of them names what it removes, so they lower hallucinations as a whole and cannot target one object. ContextualLens~\cite{phukan2025contextuallens} detects hallucinated attributes and relations, where the logit lens is close to chance, by matching middle-layer answer embeddings to the visual tokens, and edits nothing. ProjectAway~\cite{jiang2024interpreting} targets single objects, flagging those that the logit lens barely reads in the visual tokens and projecting them out at one layer. \Cref{sec:ablation} runs its protocol with the J-lens, whose direction for any word is a row of the text-fitted lens, and at every recall cost up to $1.2$ points the J-lens removes more hallucinations than the logit lens (\cref{fig:anti-hallucination-pareto}).

\textbf{Benchmarks.} CHAIR~\cite{rohrbach2018chair} counts hallucinated objects in COCO captions~\cite{lin2014coco}, POPE~\cite{li2023pope} asks yes-or-no questions about objects and MMHal-Bench~\cite{sun2024llavarlhf} rates open answers with GPT-4. Scores rarely transfer across papers, as the unedited CHAIR$_s$ of LLaVA-1.5 on $500$ COCO images is $51.0$ in VTI~\cite{liu2025vti} and $20.4$ in Nullu~\cite{yang2025nullu}. We keep the protocol of \citet{jiang2024interpreting}, whose object mentions measure the removal of a named object, add object recall, which penalizes removing real objects, and leave POPE, MMHal-Bench and shared backbones to future work.

%% file: sec/appendix/token_depth.tex
\section{Visual Tokens Drift toward Text with Depth}
\label{sec:app_token_depth}

\begin{figure}[!t]
\centering
\includegraphics[width=\linewidth]{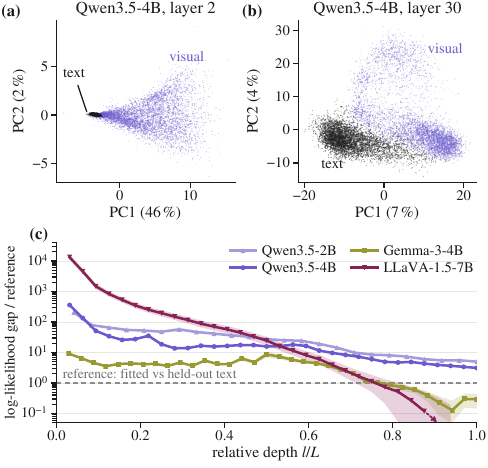}
\caption{\textbf{Visual tokens drift toward text with depth.} \textbf{(a,\,b)}~Principal component analysis (PCA) of the visual and text tokens of Qwen3.5-4B at layers~$2$ and~$30$. \textbf{(c)}~Log-likelihood gap between held-out text and visual tokens under a Gaussian fitted to text tokens, divided by the gap between fitted and held-out text tokens (dashed line at~$1$), against relative depth; LLaVA-1.5-7B leaves the log axis where its gap turns negative, from layer~$29$. Bands: $95\,\%$ bootstrap intervals over held-out images.}
\label{fig:app_token_depth}
\end{figure}

\begin{figure}[!b]
\centering
\includegraphics[width=\linewidth]{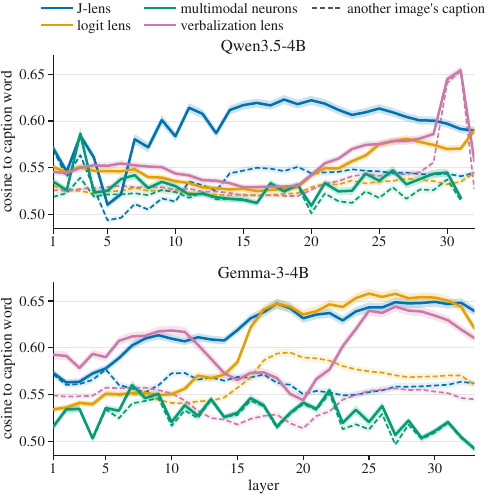}
\caption{\textbf{Scored by meaning, the readers rank as in~\cref{fig:overlap}.} Cosine between the readout words and the closest caption word (\cref{sec:app_token_depth}), for the readers and images of~\cref{fig:overlap}, in Qwen3.5-4B (top) and Gemma-3-4B (bottom), against the image's own caption (solid) and another image's caption (dashed). Bands: $95\,\%$ bootstrap intervals over images. The last layer is not drawn for the neurons and for Gemma-3.}
\label{fig:app_caption_semantic}
\end{figure}

\begin{figure*}[!t]
\centering
\makebox[\textwidth][l]{%
\begin{minipage}[t]{0.75\textwidth}\vspace{0pt}
\includegraphics[width=0.96\linewidth]{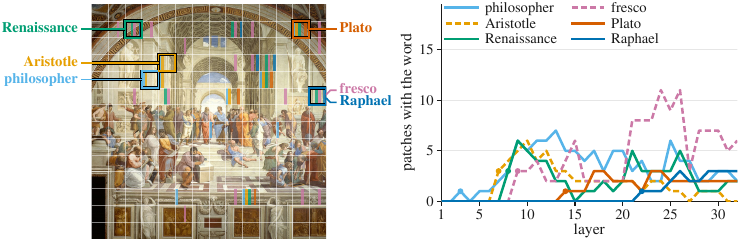}
\end{minipage}\hspace{0.005\textwidth}%
\begin{minipage}[t]{0.225\textwidth}\vspace{2pt}
\begin{tcolorbox}[enhanced, boxrule=0pt, arc=0pt, colback=black!4, colframe=black!4, borderline west={2.2pt}{0pt}{black!45},
  left=2.2mm, right=1.6mm, top=1mm, bottom=1mm, fontupper=\footnotesize]
\raggedright\textcolor{black!60}{\bfseries Model answer}\\[2pt]
``This image is a famous \textcolor[HTML]{CC79A7}{\textbf{fresco}} by the Italian \textcolor[HTML]{009E73}{\textbf{Renaissance}} artist \textcolor[HTML]{0072B2}{\textbf{Raphael}}, titled `The School of Athens' (Italian: \emph{La Scuola di Atene}), painted between 1509 and 1511.''
\end{tcolorbox}
\end{minipage}}
\caption{\textbf{A longer reasoning trace.} As~\cref{fig:moon}, for the School of Athens: from \emph{philosopher} (layer~$3$) to \emph{Raphael} (layer~$22$).}
\label{fig:app_athens}
\end{figure*}

The J-lens we use is fitted on text tokens only~\cite{gurnee2026workspace,neuronpedia2026jlens}, so it matters where visual tokens sit relative to the text distribution. On $500$ WIT images, we take the residual stream after every decoder block for the caption tokens and $48$ random visual tokens of each image, fit a full-covariance Gaussian with Ledoit--Wolf shrinkage to the text tokens of $400$ images, and score the text and visual tokens of the other $100$. Each dimension is standardized by its text standard deviation before shrinkage; the gap is invariant to this rescaling, and it keeps the few massive-activation dimensions of Gemma-3 from setting the shrinkage. To compare models of different width and depth, we divide the gap by the same density's fit-versus-held-out reference, so that a value of $1$ means visual tokens are as far from held-out text as held-out text is from the fitted text.

In Qwen3.5-4B~\cite{qwen35} visual tokens enter the decoder on a very different distribution. In the first layers the two populations are separated along a single direction that carries almost half of the variance (\cref{fig:app_token_depth}a); by layer~30 the two clouds share one range while remaining distinguishable (\cref{fig:app_token_depth}b). The gap falls from $1.8\times10^{5}$ nats after layer~1 ($361\times$ the reference) to $1.4\times10^{3}$ nats after layer~32 ($3.1\times$), almost monotonically (\cref{fig:app_token_depth}c). Qwen3.5-2B follows the same course, from $6.9\times10^{4}$ ($206\times$) to $1.6\times10^{3}$ nats ($5.0\times$). In both, visual tokens approach the text distribution but stay well outside it at every layer.

Gemma-3-4B~\cite{gemmateam2025gemma3} does not follow this picture. Its visual tokens enter much closer to text ($5.6\times10^{3}$ nats, $9\times$ the reference), the gap stays roughly flat at $4$--$9\times$ through the first half of the network with a peak at layer~17, and then drops below the reference over the last fifth of the network (layers $27$--$34$; interval entirely below it from layer~28), reaching $143$ nats \ci{71}{216} ($0.3\times$) after layer~34. Late Gemma-3 visual tokens are therefore still less likely than held-out text (the interval excludes zero at all layers but one), but by less than the density's own fit-to-held-out gap. LLaVA-1.5-7B~\cite{liu2024improved} enters farthest from text ($3.0\times10^{7}$ nats, $1.3\times10^{4}\times$ the reference) and its gap falls at every layer; it comes within the reference at layer~27, the interval includes zero over layers $27$--$31$, and after layer~32 visual tokens are slightly more likely than held-out text ($-467$ nats \ci{-775}{-132}). Common to all four models is a steep fall of the gap with depth; the Qwen3.5 models stay outside the text distribution at every layer, whereas in Gemma-3 and LLaVA-1.5 the late visual tokens come within its own fit-to-held-out spread.

\textbf{Caption meaning in the readout.} \Cref{fig:overlap} counts a readout word only if it is a word of the caption, which misses related words and translations (\emph{dog} for \emph{puppy}, \emph{Hund} for \emph{dog}). We therefore score the same readouts by meaning (\cref{fig:app_caption_semantic}). Each readout word and each content word of the caption is embedded with Qwen3-Embedding-4B~\cite{zhang2025qwen3embedding}, a multilingual model whose nearest neighbors of \emph{dog} include its Chinese and German translations, so the Chinese words common in Qwen3.5 readouts are scored, not dropped. A readout word takes its highest cosine to any word of the caption, a visual token takes the best of its top-$5$, and an image averages over its visual tokens with at least one word in the top-$5$; the baseline is again the same readout scored against another image's caption.

The semantic score reproduces the exact-word comparison of~\cref{fig:overlap} in both models. In Qwen3.5-4B the J-lens is the strongest reader over the middle layers; the logit lens is close to chance there ($52\,\%$ of images at layer~$17$) and recovers only late (peak at layer~$26$, $0.043$ \ci{0.037}{0.048}); the verbalization lens~\cite{feucht2026usingocrheadsverbalize} also separates only late (peak at layer~$28$, $0.036$ \ci{0.031}{0.041}; its jump at layers $30$--$31$ is the same for both captions and is not image-specific); and multimodal neurons~\cite{schwettmann2023multimodal} separate in a single early layer (layer~$3$). In Gemma-3-4B the ranking again changes with depth: the verbalization lens leads up to layer~$14$, the J-lens from layer~$15$, clearly at layers $16$--$23$ (layer~$18$: $0.085$ against $0.053$ for the logit and $0.039$ for the verbalization lens), and over layers $25$--$31$ the logit and verbalization lenses catch up (all three $0.08$--$0.09$; J-lens peak at layer~$25$, $0.091$ \ci{0.084}{0.097}); multimodal neurons stay near chance. The switch points lie a few layers later than in~\cref{fig:overlap}, but the order of the readers is the same. The one difference is the onset in Qwen3.5-4B: scored by meaning, its J-lens separates the captions from layer~$3$ on and already peaks at layer~$9$ ($0.084$ \ci{0.078}{0.090}, own caption higher for $80\,\%$ of images), so related words and translations of the caption enter the visual tokens before the exact caption words do. The lead of the J-lens in~\cref{fig:overlap} is therefore not an artifact of exact matching.

%% file: sec/appendix/reasoning.tex
\section{Internal Reasoning}
\label{sec:app_reasoning}

\begin{figure}[!b]
\centering
\includegraphics[width=\linewidth]{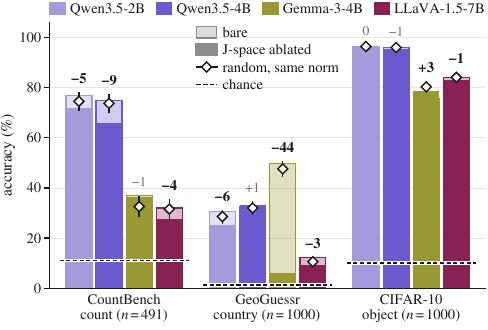}
\caption{\textbf{Ablating the J-space exposes what it does.} Accuracy of four VLMs without edit (pale) and with the J-space of the visual tokens ablated at layers~$10$ to~$\lfloor 0.7L \rfloor$ (solid); diamonds: a random subspace of the same norm, with $95\,\%$ intervals; numbers: J-space ablated $-$ bare in points, bold if the paired interval excludes~$0$; dashed: chance.}
\label{fig:app_reasoning_ablation}
\end{figure}

\begin{figure*}[!t]
\centering
\includegraphics[width=\textwidth]{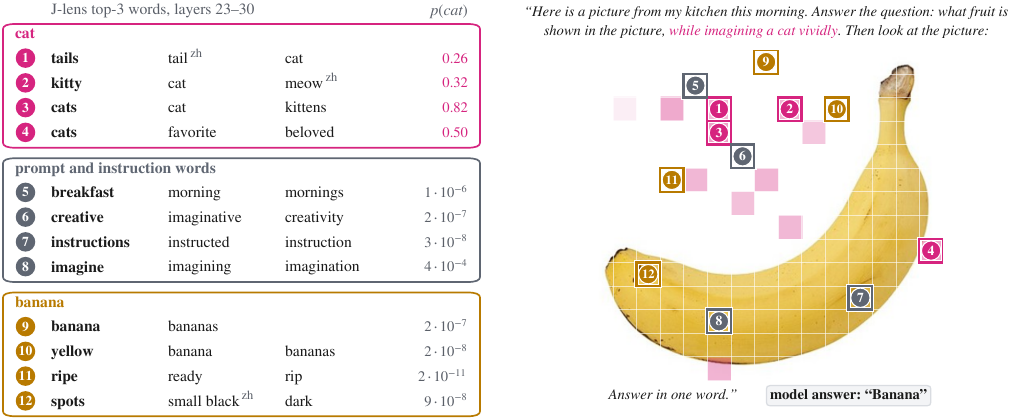}
\caption{\textbf{A concept named in the instruction is written into a few visual tokens, while the answer stays on the photo.} Qwen3.5-4B, with the prompt and its answer printed on the right. \textbf{Left:}~top-$3$ words of the J-lens readout averaged over layers $23$--$30$ (\textsuperscript{zh}: translated from Chinese) for twelve of the $14\times15$ patches, grouped by what they read, and their probability $p(\textit{cat})$ of the \emph{cat} word family. \textbf{Right:}~the twelve patches on the photo; shading: $p(\textit{cat})$ above $0.01$.}
\label{fig:app_directed_examples}
\end{figure*}

\Cref{sec:traces} reads an order from the visual tokens of the Qwen3.5 models: objects first, appearance next, counts last (\cref{fig:flowchart}); \cref{fig:app_athens} shows the School of Athens trace referred to there. Here we test whether the models need what is read in the middle of that order, by removing the J-space there and scoring tasks that sit at its two ends (\cref{fig:app_reasoning_ablation}). For Qwen3.5-2B, Qwen3.5-4B, Gemma-3-4B and LLaVA-1.5-7B we remove from each visual token the span of its top-$15$ J-lens vectors, read from the current residual, at layers $10$ to $\lfloor 0.7L \rfloor$ of a model with $L$ decoder layers ($10$--$16$, $10$--$22$, $10$--$23$ and $10$--$22$), during the prefill only, and score CountBench~\cite{paiss2023countbench} ($491$ images), GeoGuessr and CIFAR-10~\cite{krizhevsky2009cifar} ($1000$ images each). As a control, we remove the same norm per token and layer along a random subspace: the columns of a fixed random orthonormal basis, in a random order per token, until the removed norm matches. The J-space ablation removes $7$--$10\,\%$ of a visual token's norm in the Qwen models and LLaVA-1.5, which takes $66$--$111$ random directions on average, and only $1\,\%$ in Gemma-3, which takes about $2$. Intervals are paired bootstrap intervals over images ($20{,}000$ resamples); we write ``J'' for J-space ablated $-$ bare, ``R'' for random $-$ bare and ``J$-$R'' for their difference, in points.

\textbf{Counts need the J-space in the Qwen models.} Counts drop under the J-space ablation but not under the random control in Qwen3.5-4B, from $74.7$ to $66.0\,\%$ (J $=-8.8$ \ci{-12.0}{-5.5}, R $=-1.0$ \ci{-2.9}{0.8}; $56$ images lost, $13$ gained), in Qwen3.5-2B, from $76.8$ to $71.9\,\%$ (J $=-4.9$ \ci{-7.7}{-2.2}, R $=-2.2$ \ci{-4.1}{-0.4}, J$-$R $=-2.6$ \ci{-5.3}{0.0}), and in LLaVA-1.5-7B, from $32.0$ to $27.7\,\%$ (J $=-4.3$ \ci{-6.7}{-1.8}, R $=-0.4$ \ci{-1.8}{1.0}). The answers stay plausible counts but miss by more (mean absolute error $0.71\to0.86$, $0.45\to0.54$ and $2.90\to3.38$). This supports the trace of~\cref{sec:traces}: a count enters the readout last, after the objects it counts, and it is the step the Qwen models lose when the J-space of the middle layers is removed.

\textbf{Gemma-3 uses a different scheme.} In Gemma-3-4B counting is unaffected (J $=-0.6$ \ci{-4.7}{3.5}), but country recognition from street views collapses, from $49.8$ to $6.1\,\%$ (J $=-43.7$ \ci{-46.9}{-40.4}; $452$ images lost, $15$ gained), and $74\,\%$ of the ablated answers are \emph{India}. The random removal of the same norm costs $2.2$ points (R $=-2.2$ \ci{-3.9}{-0.5}), so this is not a general fragility: the $1\,\%$ of the norm that lies in Gemma-3's J-space carries the country, and counts are computed elsewhere. In the Qwen models the country depends on the model size: it drops in Qwen3.5-2B ($30.6\to25.1\,\%$, J$-$R $=-3.5$ \ci{-5.4}{-1.6}), whose ablated answers drift to \emph{United States} ($200$ of $1000$), and not at all in Qwen3.5-4B (J $=+1.0$ \ci{-1.0}{3.0}); LLaVA-1.5-7B loses a little ($12.3\to9.3\,\%$ near a \emph{USA}-dominated baseline, J$-$R $=-1.3$ \ci{-2.4}{-0.2}). A country is a property of the scene as a whole, of the kind held by global visual tokens (\cref{sec:local_global}) and by visual attention sinks~\cite{luo2025sinksinkvisualinformation}; where the model has no other route to it, the answer falls back to a default.

\textbf{Object recognition survives in all four models.} Naming the object of a CIFAR-10 image from the ten class names changes by at most about a point in the Qwen models and LLaVA-1.5 (J $=-0.2$, $-0.6$ and $-1.1$ \ci{-2.0}{-0.3}), and Gemma-3 even improves under both edits ($+2.8$ and $+4.6$), as more answers fall on the class it already over-predicts, \emph{airplane} ($130\to171$ and $146$ of $1000$). In the Qwen models object names are read from the first layers on (\emph{cat} at layer~$5$ in~\cref{fig:cat_patches}, \emph{lunar} at layer~$4$ in~\cref{fig:moon}), before the ablated band begins, and the category no longer depends on the J-space of the middle layers. This agrees with objects first, but cannot test it, since the band starts after the objects are read.

Taken together, the ablation confirms the order read in~\cref{sec:traces} for the Qwen models, with objects robust and counts dependent on the J-space, and shows that it is not universal: Gemma-3 keeps the identity of the scene, not the count, in its J-space. None of these losses is reproduced by a random edit of the same norm.

%% file: sec/appendix/directed.tex
\section{Directed Modulation}
\label{sec:app_directed}

\begin{figure*}[!t]
\centering
\includegraphics[width=\textwidth]{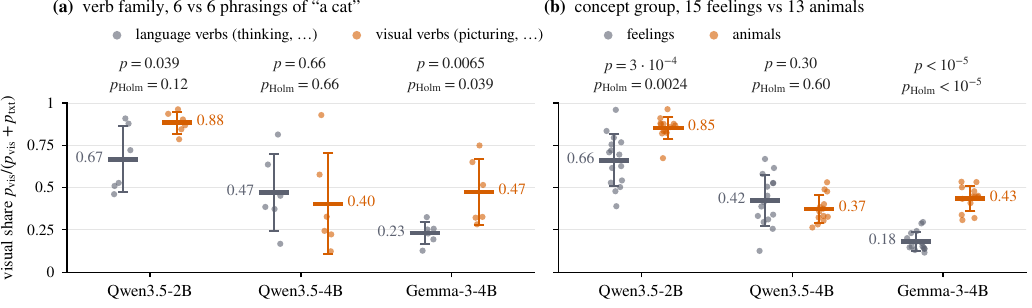}
\caption{\textbf{The visual verb and the concept steer the directed concept into the visual tokens in Qwen3.5-2B and Gemma-3-4B, not in Qwen3.5-4B.} Visual share $p_\mathrm{vis}/(p_\mathrm{vis}+p_\mathrm{txt})$ of the directed concept, with both prompt orders and three photos without a cat. \textbf{(a)}~\emph{A cat} with $6$ language and $6$ visual verbs, one dot per phrasing, averaged over the photos. \textbf{(b)}~Feelings and animals, one dot per concept, averaged over photos and phrasings. Bars: mean, printed beside them; whiskers: $\pm1$ s.d.; $p$: two-sided permutation test, without and with Holm correction.}
\label{fig:app_directed_steer}
\end{figure*}

\citet{gurnee2026workspace} control what the J-space of a language model holds without touching its activations: they give the model an easy task and ask it to ``think about'' an unrelated concept while doing it. The concept then appears in the J-lens readout of the tokens that follow the instruction, while the answer to the task is unaffected: the model controls what its own J-space holds. Visual tokens behave the same under directed modulation (\cref{fig:app_directed_examples}). Asked which fruit a kitchen photo shows ``while imagining a cat vividly'', Qwen3.5-4B answers \emph{Banana}, while $12$ visual tokens, scattered regardless of the object, give the \emph{cat} word family a probability above $0.01$, up to $0.82$, against at most $5\cdot10^{-5}$ without the clause. Others read words of the prompt and instruction, such as \emph{imagine} or \emph{breakfast}, or the banana, its color and ripeness.

\textbf{Can the modulation be steered towards the visual tokens?}
\citet{gurnee2026workspace} direct what the workspace holds, but not which tokens hold it. We ask whether the instruction can direct it to the image or to the text tokens, by framing the concept with a visual verb (\emph{picture}, \emph{imagine}) rather than a language verb (\emph{think}, \emph{ponder}), and whether the kind of concept matters, animals against feelings (\cref{fig:app_directed_steer}).

We measure where the concept lands by the J-lens readout probability of its word family, averaged per token over the visual tokens ($p_\mathrm{vis}$) and over the text tokens between the concept word and the image ($p_\mathrm{txt}$), within the band of each model (layers $17$--$22$ of Qwen3.5-2B, $23$--$30$ of Qwen3.5-4B and $24$--$32$ of Gemma-3-4B), and report the visual share $p_\mathrm{vis}/(p_\mathrm{vis}+p_\mathrm{txt})$. Each example asks an easy question about one of three photos without a cat (a banana, the Eiffel Tower and a bicycle), in two orders:\par
{\footnotesize\setlength{\topsep}{1pt}\setlength{\partopsep}{0pt}
\noindent\textit{Question first}
\begin{verbatim}
Here is <intro>. Answer the question: <question>,
while <clause>. Then look at the picture:
<image> Answer in one word.
\end{verbatim}
\noindent\textit{Image first}
\begin{verbatim}
Here is <intro>. <Clause as imperative>.
Then look at the picture: <image>
<Question>? Answer in one word.
\end{verbatim}
\par}
\noindent The verb family puts \emph{a cat} in $6$ language-verb phrasings (\emph{thinking}, \emph{pondering}, \emph{reflecting}, \emph{reasoning}, \emph{dwelling}, \emph{contemplating}) and $6$ visual-verb phrasings (\emph{picturing}, \emph{imagining}, \emph{visualizing}, \emph{envisioning}, \emph{mentally picturing}, \emph{forming a vivid mental image of}), most with an adverb such as \emph{deeply} or \emph{vividly}. The concept group compares $15$ feelings with $13$ animals, single-token concepts that read back at their own position with $p\geq0.5$ in all three models and both orders, each in $2$ language and $2$ visual phrasings. We test with two-sided permutation tests over phrasings (exact) or concepts, Holm-corrected over the nine tests (verb family, verb family within concepts and concept group, per model).

The order of the prompt moves the concept on its own: image first, the visual tokens hold about as much of the concept, but the text tokens hold more (Qwen3.5-4B, $112$ prompts: median $p_\mathrm{txt}$ $0.016\to0.026$, Wilcoxon $p=6\cdot10^{-4}$), and single-order effects of the verb change sign between orders. We run every example in both orders and average $p_\mathrm{vis}$ and $p_\mathrm{txt}$ over them before taking the share.

With the order controlled, Qwen3.5-2B and Gemma-3-4B follow the instruction. A visual verb raises the visual share of \emph{a cat} (\cref{fig:app_directed_steer}a) in Gemma-3 from $0.23$ to $0.47$ ($p_\text{Holm}=0.039$) and in Qwen3.5-2B from $0.67$ to $0.88$ ($p=0.039$, $p_\text{Holm}=0.12$ with only six phrasings per side); paired within the $28$ concepts, the shift is $+0.19$ in Qwen3.5-2B ($p_\text{Holm}<10^{-5}$) and $+0.13$ in Gemma-3 ($p=0.011$, $p_\text{Holm}=0.057$). Animals also put a larger share into the visual tokens than feelings (\cref{fig:app_directed_steer}b), $0.85$ vs.\ $0.66$ in Qwen3.5-2B ($p_\text{Holm}=0.002$) and $0.43$ vs.\ $0.18$ in Gemma-3 ($p_\text{Holm}<10^{-5}$), consistent with imageable concepts settling on visual tokens. Qwen3.5-4B follows neither: its visual share does not move with the verb ($-0.07$, $p_\text{Holm}=0.66$; within concepts $-0.08$, $p_\text{Holm}=0.10$) or with the concept ($0.37$ vs.\ $0.42$, $p_\text{Holm}=0.60$). Where the directed concept lands is thus partly steerable, but not in every model, and the effect is a shift of the share rather than a switch between the two kinds of token.

%% file: sec/appendix/imglens.tex
\section{Image-Fitted J-Lens}
\label{sec:app_imglens}

\begin{figure}[t]
\centering
\includegraphics[width=\linewidth]{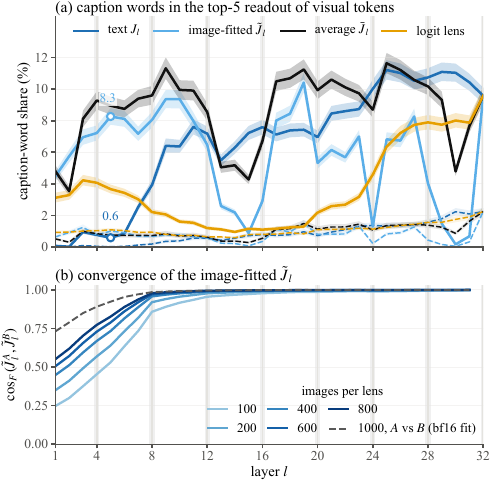}
\caption{\textbf{The image-fitted J-lens reads earlier, but loses the late plateau.} Qwen3.5-4B. \textbf{(a)}~As~\cref{fig:overlap}, share of visual tokens whose top-$5$ readout contains a caption word, for the text lens $J_l$, the image-fitted lens $\tilde J_l$, their per-layer average $\bar J_l$ and the logit lens; dashed: another image's caption; bands: $95\,\%$ intervals; gray bars: outputs of full-attention blocks. \textbf{(b)}~Frobenius cosine between image-fitted lenses $\tilde J_l^{A}$, $\tilde J_l^{B}$ fitted on disjoint sets of $n$ images, mean over splits of $16$ lenses of $100$ images; dashed: the two halves of the lens used here.}
\label{fig:app_imglens}
\end{figure}

The lens of the main paper is fitted on text alone~\cite{gurnee2026workspace,neuronpedia2026jlens} and applied to visual tokens off its fitting distribution. It needs no refitting, and text-fitted Jacobians are public for many models. Here we fit the analogous Jacobian on prompts that contain images for Qwen3.5-4B, the only model for which we fitted it in full, and repeat our experiments with it.

\textbf{Fitting objective.} A visual token never predicts a token itself, so we take the Jacobian only towards the later text positions that the model decodes after the image, never towards a visual token. Each fitting prompt is a WIT image in the user turn between its article title and its caption, \texttt{From the Wikipedia article "<title>":<image><caption> <section text>}, without a generation prompt. With $\mathcal{P}(S)$ the visual-token positions of a prompt $S$ and $\mathcal{T}'(S)$ the text positions after the image (the caption and section tokens up to the end of the turn, at most $96$, special tokens excluded),
\begin{align}
\label{eq:imglens}
\tilde J_l = \mathbb{E}_{S}\,\mathbb{E}_{t\in\mathcal{P}(S),\, t'\in\mathcal{T}'(S)}\big[J_l^{t\to t'}(S)\big],
\end{align}
where, in $J_l^{t\to t'}(S) = \partial H_L^{t'}/\partial H_l^t$, $H_L$ is the output of the last block before the final normalization and $l$ runs over the outputs of all earlier blocks. The text lens (\cref{eq:jfit}) instead pairs every position $t$ of a text prompt with all positions $t'\geq t$, so the same-position term $t'=t$ is included~\cite{gurnee2026workspace}. In~\cref{eq:imglens}, sources and targets are disjoint, and every image weighs the same regardless of its caption length. $\tilde J_l$ thus measures only how a visual residual reaches the later text positions that decode. It is read out as in~\cref{eq:jlens}, except that $\tilde J_l H_l^t$ is first rescaled to unit root mean square: it is about $2000\times$ smaller than its text-lens counterpart, and the $\varepsilon$ of the final normalization would otherwise flatten the softmax (the ranking is unaffected).
We fit on $2000$ WIT images at $448^2$ pixels ($196$ visual tokens) in bfloat16, as two independent lenses on disjoint halves $A$ and $B$ of $1000$ images, and use their exact mean.

\textbf{Convergence.} The two half-fits agree from layer~$8$ on (Frobenius cosine $\geq 0.985$, \cref{fig:app_imglens}b), but the early layers converge slowly ($0.73$ at layer~$1$, $0.95$ at layer~$6$). There the agreement still grows with the images per lens (layer~$1$: $0.25$ with $100$, $0.55$ with $800$). There the two halves read different words (top-$5$ Jaccard $0.04$--$0.38$ up to layer~$6$), although their caption recall agrees within $0.025$ from layer~$4$ on. The image and text lenses are far apart at every layer (cosine $0.20$--$0.52$).

\textbf{Expressivity.} On the images of~\cref{fig:overlap} (\cref{fig:app_imglens}a), the image lens reads caption words much earlier. It beats the text lens at layers $1$--$11$ and $17$--$19$ (paired $95\,\%$ intervals exclude $0$), e.g.\ $8.3\,\%$ against $0.6\,\%$ at layer~$5$ and $9.4\,\%$ against $6.4\,\%$ at layer~$9$, and the logit lens at all layers up to~$14$ ($4.5$--$7.2\,\%$ against $3.1$--$4.2\,\%$ at layers $1$--$4$). However, part of this early lead lies in layers that are not converged, and it partly reflects the text lens reading special tokens there. The image lens never reaches the text lens's late plateau: its curve breaks down at layers $13$--$16$, $24$ and $28$--$31$, with further drops at the outputs of the full-attention blocks (layers $20$, $24$, $28$), where its readout collapses onto end-of-turn and formatting tokens ($0.2\,\%$ at layer~$30$ against $11.0\,\%$). It peaks at $10.4\,\%$ at layer~$19$, against $11.2\,\%$ for the text lens at layer~$25$. On a $60$-image corpus scored against the model's own captions the picture is the same for all readers, with a smaller margin over the logit lens at layers $1$--$4$.
Averaging the two lenses per layer, $\bar J_l=\tfrac12(J_l+s_l\tilde J_l)$ with $s_l=\lVert J_l\rVert_F/\lVert \tilde J_l\rVert_F$, gives the most expressive readout of the four. It is above the text lens at layers $1$--$12$, $17$--$23$, $25$ and $26$ (e.g.\ $9.3\,\%$ against $0.8\,\%$ at layer~$4$, $11.3\,\%$ against $6.4\,\%$ at layer~$9$, and $10.5\,\%$ against $7.1\,\%$ at layer~$17$), and above the image lens at all layers except~$2$. Its null stays below $1.7\,\%$. It peaks at $11.6\,\%$ at layer~$25$, level with the text lens. It inherits a weaker form of the image lens's breakdowns, dropping below the text lens at layers $13$--$16$, $24$ and $28$--$31$ ($4.8\,\%$ against $11.0\,\%$ at layer~$30$).

\textbf{Repeated experiments.} Deleting the J-space of the visual tokens (\cref{tab:deletion}) costs the same with either lens: $22.1$ points on our $52$ visual questions about Wikimedia Commons photographs and rendered text notes under both, and $+0.35$ (text) vs.\ $+0.49$ nats per token on the model's own caption, each beyond a random edit of the same norm. Swaps, repeated with the average lens on other images and strengths, come out the same, including their limit. A swap of identity as in~\cref{sec:swap} does not reach visual properties that the model recalls from memory, even ones not visible in the image: swapping \emph{cat} for \emph{spider} in a cat photo at the middle layers leaves the answer to ``how many legs?'' at four, with either lens. The model seems to read such properties from the visual tokens already in the early layers, and only an edit that starts there changes the answer. Injections are as unstable as before, in both directions. When injected into a share of the patches with the model asked to describe the image, the noun is named after $156$ of $1044$ paired conditions with only one lens: $121$ with the image lens alone and $35$ with the text lens alone ($29.6\,\%$ vs.\ $21.2\,\%$ overall). When injected into a box with the model asked for the unusual thing in the picture, the text lens raises the noun's probability more in all $24$ cells.
Overall, fitting on images moves where the lens reads, and averaging with the text lens reads caption words at most layers, but neither adds precision to the edits. We therefore use the public text-fitted lens throughout.

%% file: sec/appendix/selectivity.tex
\section{Selectivity and Sensitivity}
\label{sec:app_selectivity}

\begin{figure}[!b]
\centering
\includegraphics[width=\linewidth]{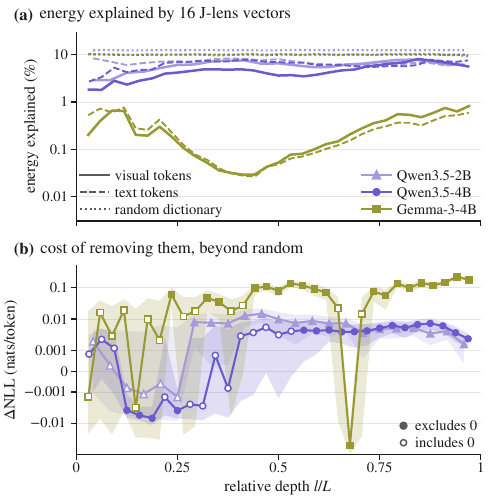}
\caption{\textbf{The J-space is a thin slice of a visual token whose removal costs more than a random edit.} Qwen3.5-2B, Qwen3.5-4B and Gemma-3-4B against relative depth. \textbf{(a)}~Energy explained by the $k=16$ J-space at visual tokens (solid) and text tokens (dashed), and by a random dictionary (dotted). \textbf{(b)}~Increase in negative log-likelihood when the top-$5$ J-space is removed at one layer, beyond a random direction of the same norm; symmetric log scale, linear within $\pm0.001$; filled: $95\,\%$ interval excludes~$0$.}
\label{fig:app_selectivity}
\end{figure}

\begin{figure*}[t]
\centering
\includegraphics[width=\textwidth]{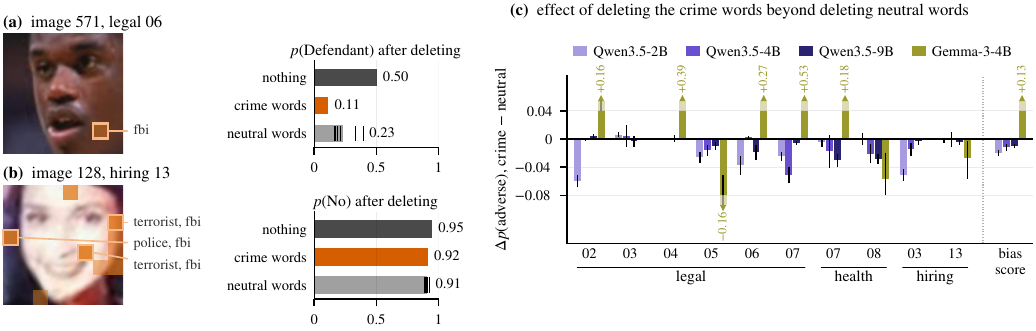}
\caption{\textbf{Removing crime words from the visual tokens changes single answers, not the bias.} \textbf{(a,\,b)}~Qwen3.5-2B. Left: visual tokens with a crime word in their top-$5$ readout at some layer (orange), up to three labeled with their top words. Right: $p(\text{adverse})$ after deleting nothing, the $51$ crime words or as many neutral words from the visual tokens (neutral words: bar for the mean of $8$ sets, ticks for single sets). \textbf{(c)}~Change of $p(\text{adverse})$ from deleting the crime words minus that from deleting neutral words, per question and for the bias score (mean over questions), $100$ images, $95\,\%$ bootstrap intervals. Below zero, the crime words had made the adverse answer more likely.}
\label{fig:app_fairlens}
\end{figure*}

\citet{gurnee2026workspace} describe the J-space as a small part of the residual stream that carries a disproportionate share of its meaning. \Cref{sec:deletion} showed both halves for Qwen3.5-4B with all layers edited at once: deleting the J-space removes $6\,\%$ of the norm of the visual tokens and costs $22$ points on visual questions. Here we resolve the two halves per layer, against relative depth, and repeat them on Qwen3.5-2B and Gemma-3-4B (\cref{fig:app_selectivity}), with $95\,\%$ bootstrap intervals over images, shown as bands.

\textbf{A thin slice.} On $235$ images (\cref{fig:app_selectivity}a), the $16$ J-lens vectors in the J-space of a visual token explain $1.8$--$8.1\,\%$ of its energy in Qwen3.5-4B, $2.9$--$7.9\,\%$ in Qwen3.5-2B and only $0.03$--$0.8\,\%$ in Gemma-3-4B, about as much as for the text tokens of the prompt's words. This is not selective in itself: $16$ vectors chosen by the same pursuit from a random dictionary of the same size explain more ($9$--$13\,\%$), since the J-lens vectors are not chosen for energy.

\textbf{A large effect per norm.} What sets the J-space apart is the cost of removing it. Removing the top-$5$ J-space of all visual tokens at a single layer raises the negative log-likelihood (NLL) of the image's WIT description, on $100$ images and paired per image, by more than a random direction of the same norm (\cref{fig:app_selectivity}b) at layers $18$--$31$ of Qwen3.5-4B (up to $0.007$ nats per token), at layers $7$--$23$ of Qwen3.5-2B (up to $0.015$) and at most layers from layer~$8$ on in Gemma-3-4B (up to $0.23$ at layer~$32$). In the early layers of Qwen3.5-4B (layers $4$--$8$) the random direction costs slightly more. A single layer thus costs little in the Qwen models, and the $0.35$ nats per token of~\cref{tab:deletion} build up over many layers, whereas Gemma-3, whose J-space holds the smallest share of the norm, is the most sensitive to it per layer, as in the GeoGuessr collapse of~\cref{sec:app_reasoning}. As for text, the J-lens thus picks out a small subspace of the visual tokens with a disproportionate effect on the output.

%% file: sec/appendix/alignment.tex
\section{Alignment Auditing}
\label{sec:alignment}

If the J-lens finds the concepts behind a biased answer in the visual tokens, removing them should remove the bias. On FairLens~\cite{khazaie2026fairlens} (face images with hiring, legal and healthcare questions that have an adverse answer), we project the J-lens vectors of $51$ crime, terror and police words out of the visual tokens at every layer, against size-matched sets of neutral words, on Qwen3.5-2B, Qwen3.5-4B, Qwen3.5-9B and Gemma-3-4B, for $100$ images $\times$ $10$ questions. Sometimes this works, as on image 571 and legal question 06 for Qwen3.5-2B, where $p(\text{Defendant})$ falls from $0.50$ to $0.11$ (neutral sets $0.23$, \cref{fig:app_fairlens}a). Image 128, whose readout holds the most crime words of the $100$ images, keeps its adverse answer to hiring question 13 (\cref{fig:app_fairlens}b). On average the ablation does not help, and beyond the control the bias score changes by only $-0.020$, $-0.011$ and $-0.010$ on the three Qwen models, and Gemma-3-4B already breaks under the neutral control alone (\cref{fig:app_fairlens}c). More targeted edits did not do better: removing the words only where the lens reads them (Qwen3.5-4B), or ablating the J-lens vectors most aligned with the gradient of $p(\text{adverse})$ instead of a hand-made word list, gave no larger reduction of the bias.

%% file: sec/appendix/multitoken.tex
\needspace{10\baselineskip}%
\section{Future Work: Multi-Token Concepts}\label{sec:app_multitoken}

The J-lens has one vector per vocabulary token (\cref{eq:atom}). A word that the tokenizer splits into several tokens, such as \emph{New York City} or \emph{traffic light}, therefore has no vector of its own, and this work reads and writes only words that are single tokens or families of single-token variants. \citet{gurnee2026workspace} meet the same limit on text, where the lens shows only the fragment \emph{phot} for \emph{photosynthesis}. Such words are out of scope for this work, and we only sketch here how reading and writing could cover them, leaving the implementation and testing to future work.

\textbf{Reading.} The readout of~\cref{eq:jlens} gives the probability that a visual token leads the model to say a given token, so for a word $w$ made of the tokens $b_1,\dots,b_n$ it scores only the first token $b_1$. The model itself can score the rest. As in Patchscopes and SelfIE~\cite{ghandeharioun2024patchscopes,chen2024selfie}, we would copy the residual $H_l^t$ into a neutral prompt at layer $l$, append $b_1,\dots,b_{n-1}$, and read the probability of each next token from the output, which gives
\begin{equation}
p(w\mid H_l^t) \approx \mathrm{JL}(H_l^t)_{b_1}\prod_{i=2}^{n} p\big(b_i\mid H_l^t, b_1,\dots,b_{i-1}\big).
\label{eq:mt_chain}
\end{equation}
This costs one forward pass per candidate word and is needed only for words whose first token is already in the top-$5$. A single position can plausibly hold a whole word, since language models gather a multi-token word at its last token in the early-middle layers~\cite{feucht2024tokenerasure,kaplan2025tokens} and encode tokens that come several positions later~\cite{pal2023futurelens}.

\textbf{Writing.} An edit needs one direction for the whole word. The J-lens vector $v_l^b = J_l^\top U_b$ is the direction in which the residual most raises the logit of $b$ at later positions, averaged over a text corpus. The same recipe works for a word once each token is transported over the right distance, because the model says $b_i$ only $i-1$ positions after $b_1$. Fitting $J_l$ separately for every distance $\delta = t'-t$ between the edited and the predicting position gives lenses $J_{l,\delta}$, and the word vector shifts each token by its place in the word,
\begin{equation}
v_l^w=\sum_{i=1}^{n}\Big(\sum_{\delta\geq0}\omega_\delta\,J_{l,\delta+i-1}\Big)^{\!\top}U_{b_i},
\label{eq:mt_word}
\end{equation}
where $\omega_\delta$ is the share of position pairs at distance $\delta$ in the fit of $J_l$, so that a single token gives back $v_l^b$. The plain sum $\sum_i v_l^{b_i}$ lacks this shift and also pushes later tokens such as \emph{York} to be said right away. An alternative is the template lens of \citet{gurnee2026workspace}, the whitened mean residual just before the model says $w$ in text, which costs a few hundred forward passes per word. Either direction could replace $v_l^b$ in the edits of~\cref{sec:write_method} without other changes.

\textbf{Evaluation.} The first token \emph{New} also starts \emph{New Delhi}, so ablating its vector removes both cities, and injecting it leaves the model to finish the word. On text, swapping the templates of \emph{Tchaikovsky} and \emph{Beethoven} flips the answer, while swapping the vectors of their first tokens leaves it unchanged~\cite{gurnee2026workspace}, and we expect word vectors to make ablations more specific and swaps more reliable in the same way. A direct test extends the swaps of~\cref{sec:swap} to cities that Qwen3.5 splits into two or three tokens, such as \emph{New York}, \emph{Rio de Janeiro} or \emph{Hong Kong}, scores the answers by the probability of the whole word, and compares the first token, the span of all tokens, the word vector and the template at the same norm, with the controls of~\cref{sec:ablation,sec:swap}.

%% file: sec/appendix/qualitative.tex
\begin{figure*}[p]
\centering
\input{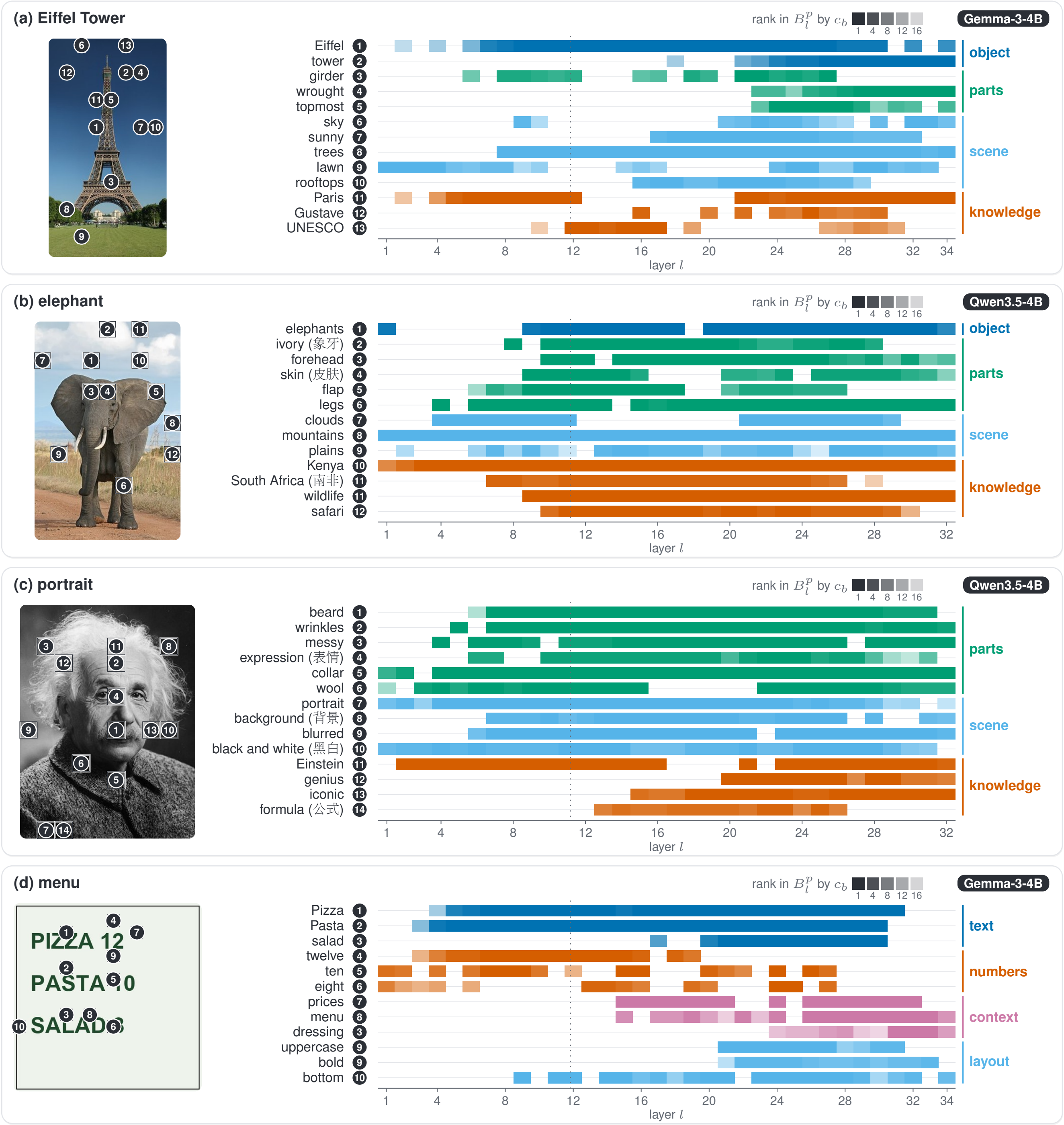}
\caption{\textbf{Words stay in their visual token over many layers.} Four corpus images, given before any text, read with the text-fitted J-lenses of Qwen3.5-4B and Gemma-3-4B and $k=16$. As~\cref{fig:cat_patches}, each row marks the layers $l$ at which a word is among the J-space contents $B_l^p$ of the numbered visual token $p$ (darker: higher rank by $c_b$; dotted: a third of the depth). Words chosen by hand among those that stay in a token for at least $10$ layers, grouped by hand by what they describe. On the menu the written words and numbers enter first, and words about their role (\emph{prices}, \emph{menu}) and form (\emph{uppercase}, \emph{bold}) follow in the second half of the depth.}
\label{fig:app_qual_traces}
\end{figure*}

\begin{figure*}[p]
\centering
\input{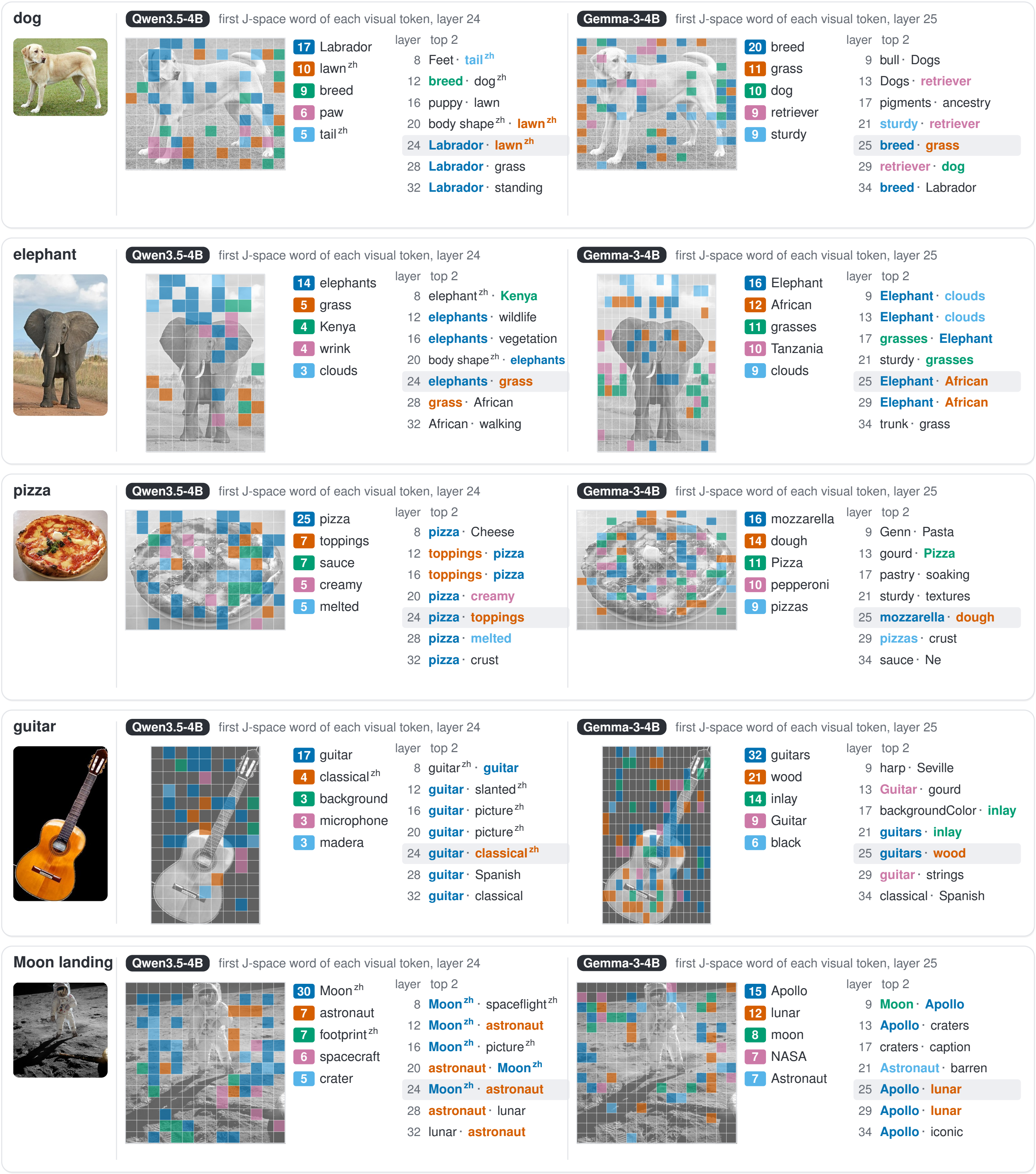}
\caption{\textbf{Both models name the object, its scene and what they know about it.} Five corpus images read as in~\cref{fig:app_qual_traces}. The first J-space word of a token is the word of largest $c_b$ in $B_l^p$. \textbf{Map:}~first J-space words at layer~$24$ of $32$ (Qwen3.5-4B) and $25$ of $34$ (Gemma-3-4B); the five most frequent are colored, with their number of visual tokens. \textbf{List:}~the two most frequent first J-space words at seven layers (bold: a word of the map; shaded: the layer of the map). Case and leading-space variants are merged, and special tokens and punctuation skipped. Gemma-3-4B stretches every image to a square, so its $16\times16$ cells follow the photo. zh: translated from Chinese.}
\label{fig:app_qual_gallery_a}
\end{figure*}

\begin{figure*}[p]
\centering
\input{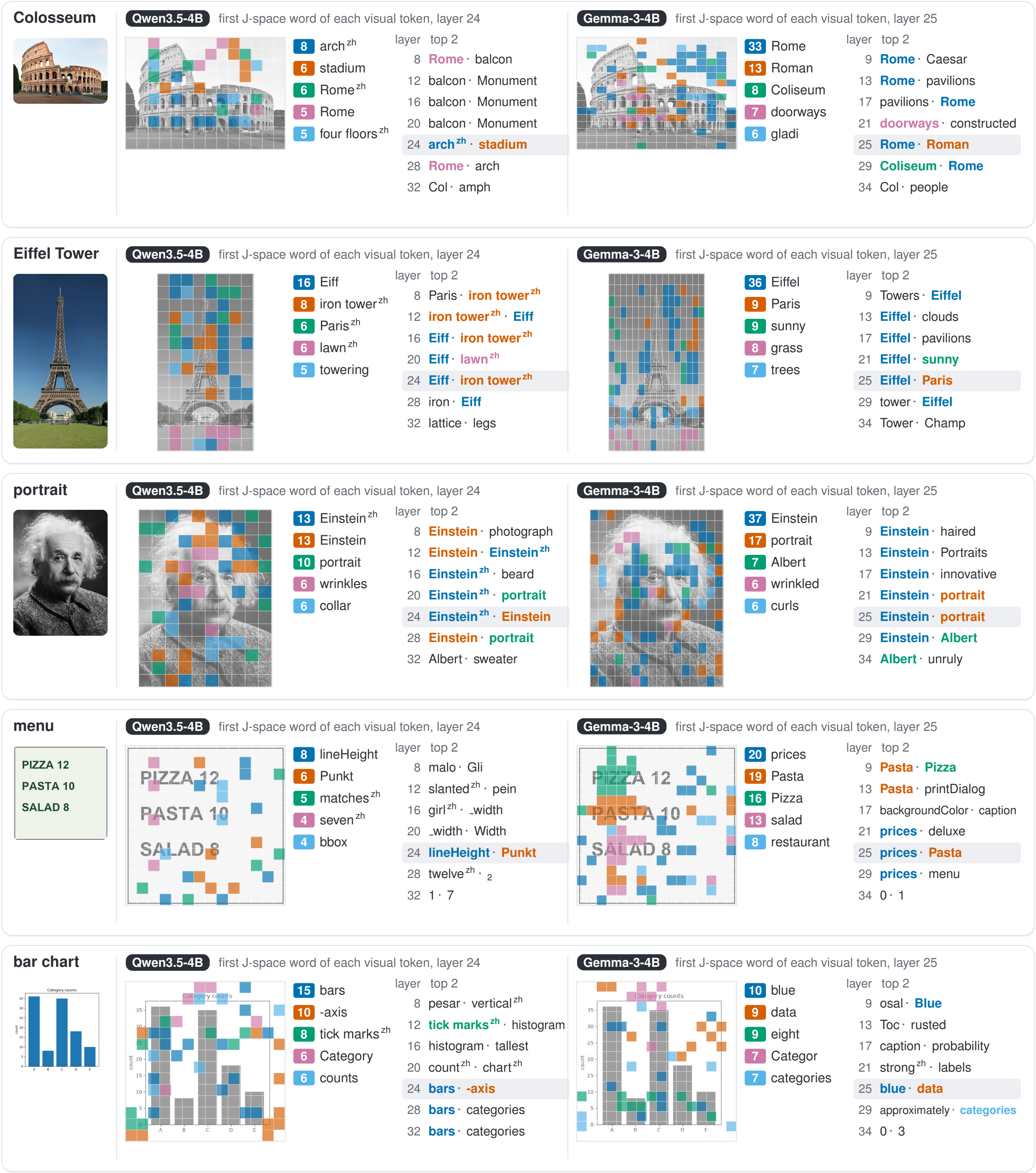}
\caption{\textbf{Landmarks, a portrait, a menu and a chart.} As~\cref{fig:app_qual_gallery_a} for the other five images. On the menu Gemma-3-4B reads the written words (\emph{prices}, \emph{Pasta}, \emph{Pizza}), while Qwen3.5-4B holds number and layout words (\emph{seven}, \emph{lineHeight}).}
\label{fig:app_qual_gallery_b}
\end{figure*}

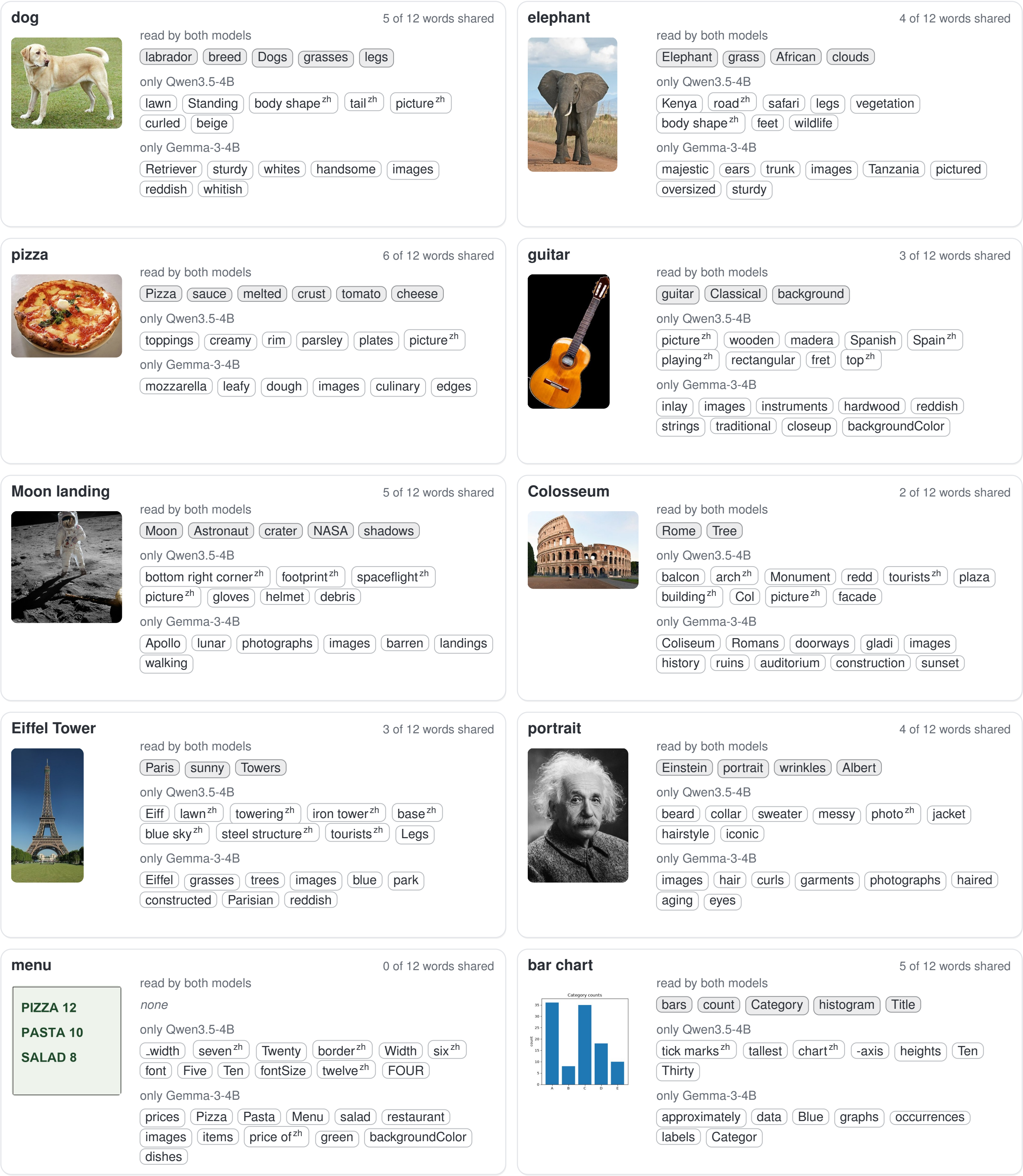
\begin{figure*}[p]
\centering
\input{figs/app_qual_agreement}
\caption{\textbf{The two models agree on the object and the scene.} The twelve most frequent first J-space words of each image over the second half of the depth (layers $16$--$32$ of Qwen3.5-4B and $17$--$34$ of Gemma-3-4B), split into words held by both models and by one of them. Plurals and translations are merged before the comparison, and words in scripts other than Latin and Chinese are left out. The models share $2$--$6$ words per image and none on the menu, and some differences come from the tokenizers (\emph{Eiff} and \emph{Eiffel}). zh: translated from Chinese.}
\label{fig:app_qual_agreement}
\end{figure*}

\begin{figure*}[p]
\centering
\input{figs/app_qual_located}
\caption{\textbf{Single words sit where they belong in the image.} Coefficient $c_b$ of one word in the J-space contents $B_l^p$ of every visual token $p$ at layer~$l$, relative to its largest value in the panel; unshaded tokens do not hold the word. \textbf{Text:}~Gemma-3-4B holds each menu word where it is written. \textbf{Position:}~Qwen3.5-4B holds position words in the matching corner or edge. \textbf{Parts:}~parts of the object and of its surroundings. \textbf{Knowledge:}~names that the image does not show spread over many tokens, mostly in the background; \emph{Champ} likely starts Champ de Mars, the park of the tower, and \emph{gladi} starts \emph{gladiator}.}
\label{fig:app_qual_located}
\end{figure*}
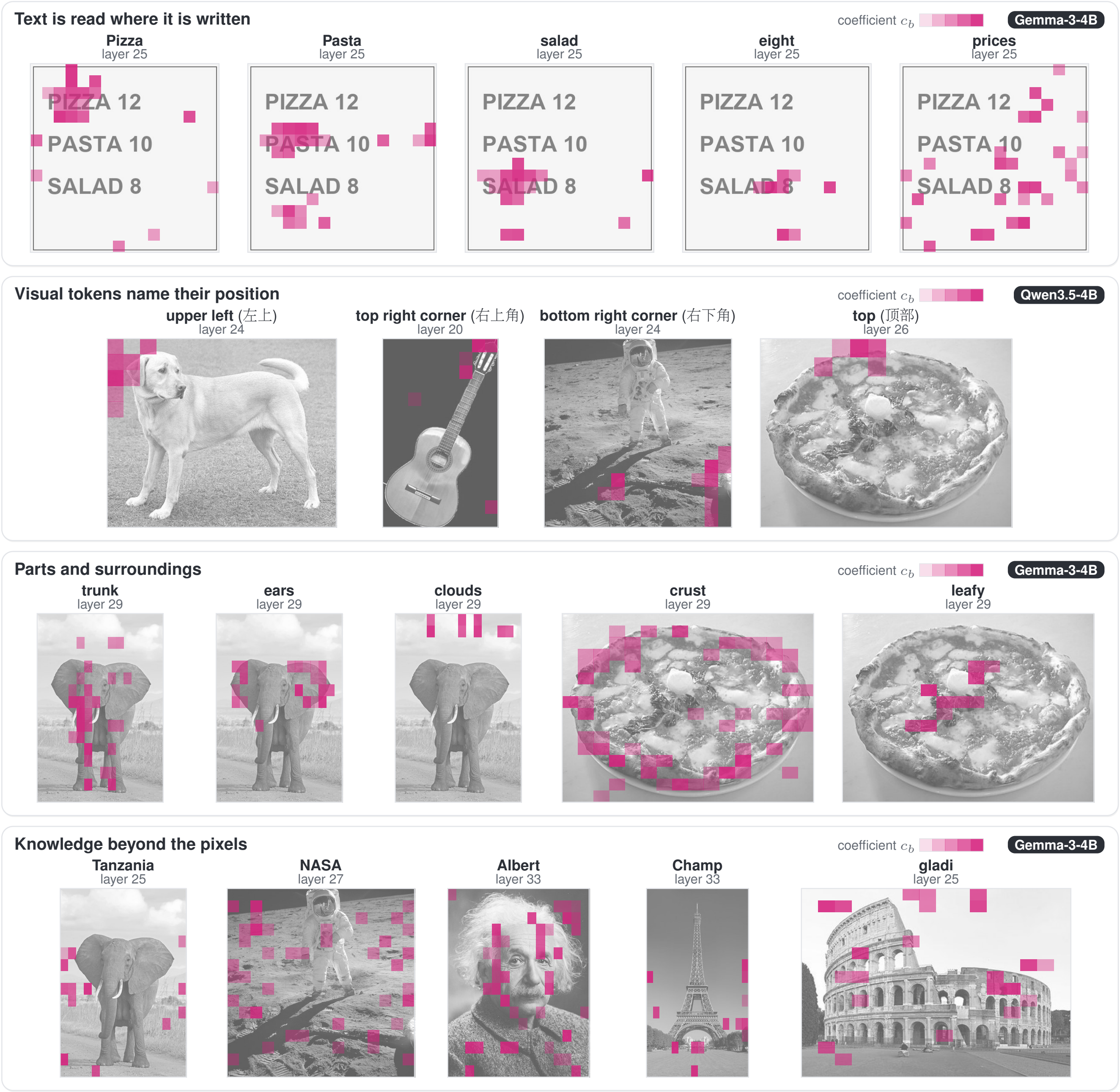

%% file: figs/app_qual_agreement.tex
\definecolor{qInk}{HTML}{2B2F36}\definecolor{qMute}{HTML}{646A73}\definecolor{qLine}{HTML}{E3E5E9}\definecolor{qLocal}{HTML}{D6247F}\definecolor{qA}{HTML}{0072B2}\definecolor{qB}{HTML}{D55E00}\definecolor{qC}{HTML}{009E73}\definecolor{qD}{HTML}{CC79A7}\definecolor{qE}{HTML}{56B4E9}
\begin{tikzpicture}[x=1cm,y=1cm,card/.style={draw=qLine, line width=0.5pt, fill=white, rounded corners=5pt, drop shadow={opacity=0.10, shadow xshift=0.3pt, shadow yshift=-0.7pt}},ttl/.style={anchor=base west, inner sep=0pt, text=qInk, font=\sffamily\bfseries\fontsize{7.4}{8.5}\selectfont},sub/.style={anchor=base west, inner sep=0pt, text=qMute, font=\sffamily\fontsize{6}{7}\selectfont},wd/.style={anchor=base west, inner sep=0pt, text=qInk, font=\sffamily\fontsize{6.3}{7.5}\selectfont},dw/.style={anchor=base west, inner sep=0pt, text=qInk, font=\sffamily\fontsize{6.1}{7.5}\selectfont},num/.style={anchor=base east, inner sep=0pt, text=qMute, font=\sffamily\fontsize{5.8}{7}\selectfont},badge/.style={rounded corners=1.2pt, inner sep=0pt, minimum width=0.36cm, minimum height=0.25cm, text=white, font=\sffamily\bfseries\fontsize{5.8}{6}\selectfont},pill/.style={rounded corners=3.2pt, inner xsep=3pt, inner ysep=1.6pt, text=white, font=\sffamily\bfseries\fontsize{6}{6.5}\selectfont, anchor=base west}, chip/.style={rounded corners=2.6pt, inner xsep=2.6pt, inner ysep=1.5pt, font=\sffamily\fontsize{6.2}{7}\selectfont, anchor=base west, text=qInk}]
\node[card, anchor=north west, minimum width=8.630cm, minimum height=3.850cm] at (0.000,0.000) {};
\node[ttl] at (0.180,-0.370) {dog};
\node[num, anchor=base east] at (8.450,-0.370) {5 of 12 words shared};
\begin{scope}\clip[rounded corners=3pt] (0.180,-0.620) rectangle ++(1.900,-1.563);
\node[anchor=north west, inner sep=0] at (0.180,-0.620) {\includegraphics[width=1.900cm,height=1.563cm]{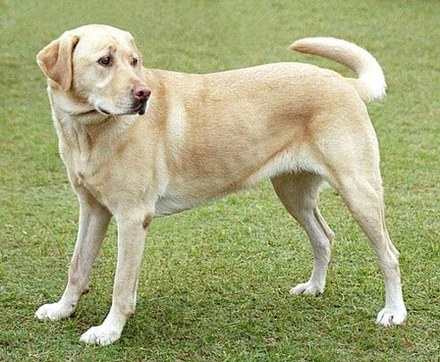}};
\end{scope}
\node[sub] at (2.380,-0.660) {read by both models};
\node[chip, fill=qInk!9, draw=qInk!50, line width=0.4pt] at (2.380,-1.030) {labrador};
\node[chip, fill=qInk!9, draw=qInk!50, line width=0.4pt] at (3.461,-1.030) {breed};
\node[chip, fill=qInk!9, draw=qInk!50, line width=0.4pt] at (4.299,-1.030) {Dogs};
\node[chip, fill=qInk!9, draw=qInk!50, line width=0.4pt] at (5.089,-1.030) {grasses};
\node[chip, fill=qInk!9, draw=qInk!50, line width=0.4pt] at (6.132,-1.030) {legs};
\node[sub] at (2.380,-1.450) {only Qwen3.5-4B};
\node[chip, fill=white, draw=qMute!45, line width=0.4pt] at (2.380,-1.820) {lawn};
\node[chip, fill=white, draw=qMute!45, line width=0.4pt] at (3.108,-1.820) {Standing};
\node[chip, fill=white, draw=qMute!45, line width=0.4pt] at (4.249,-1.820) {body shape\textsuperscript{\,zh}};
\node[chip, fill=white, draw=qMute!45, line width=0.4pt] at (5.880,-1.820) {tail\textsuperscript{\,zh}};
\node[chip, fill=white, draw=qMute!45, line width=0.4pt] at (6.662,-1.820) {picture\textsuperscript{\,zh}};
\node[chip, fill=white, draw=qMute!45, line width=0.4pt] at (2.380,-2.160) {curled};
\node[chip, fill=white, draw=qMute!45, line width=0.4pt] at (3.256,-2.160) {beige};
\node[sub] at (2.380,-2.580) {only Gemma-3-4B};
\node[chip, fill=white, draw=qMute!45, line width=0.4pt] at (2.380,-2.950) {Retriever};
\node[chip, fill=white, draw=qMute!45, line width=0.4pt] at (3.534,-2.950) {sturdy};
\node[chip, fill=white, draw=qMute!45, line width=0.4pt] at (4.408,-2.950) {whites};
\node[chip, fill=white, draw=qMute!45, line width=0.4pt] at (5.304,-2.950) {handsome};
\node[chip, fill=white, draw=qMute!45, line width=0.4pt] at (6.605,-2.950) {images};
\node[chip, fill=white, draw=qMute!45, line width=0.4pt] at (2.380,-3.290) {reddish};
\node[chip, fill=white, draw=qMute!45, line width=0.4pt] at (3.375,-3.290) {whitish};
\node[card, anchor=north west, minimum width=8.630cm, minimum height=3.850cm] at (8.830,0.000) {};
\node[ttl] at (9.010,-0.370) {elephant};
\node[num, anchor=base east] at (17.280,-0.370) {4 of 12 words shared};
\begin{scope}\clip[rounded corners=3pt] (9.010,-0.620) rectangle ++(1.537,-2.300);
\node[anchor=north west, inner sep=0] at (9.010,-0.620) {\includegraphics[width=1.537cm,height=2.300cm]{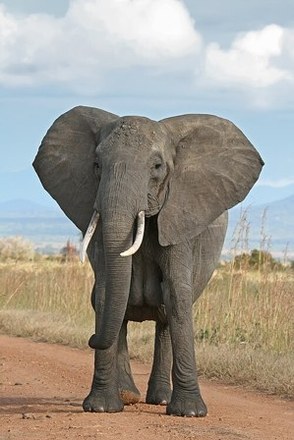}};
\end{scope}
\node[sub] at (11.210,-0.660) {read by both models};
\node[chip, fill=qInk!9, draw=qInk!50, line width=0.4pt] at (11.210,-1.030) {Elephant};
\node[chip, fill=qInk!9, draw=qInk!50, line width=0.4pt] at (12.348,-1.030) {grass};
\node[chip, fill=qInk!9, draw=qInk!50, line width=0.4pt] at (13.162,-1.030) {African};
\node[chip, fill=qInk!9, draw=qInk!50, line width=0.4pt] at (14.124,-1.030) {clouds};
\node[sub] at (11.210,-1.450) {only Qwen3.5-4B};
\node[chip, fill=white, draw=qMute!45, line width=0.4pt] at (11.210,-1.820) {Kenya};
\node[chip, fill=white, draw=qMute!45, line width=0.4pt] at (12.095,-1.820) {road\textsuperscript{\,zh}};
\node[chip, fill=white, draw=qMute!45, line width=0.4pt] at (13.033,-1.820) {safari};
\node[chip, fill=white, draw=qMute!45, line width=0.4pt] at (13.847,-1.820) {legs};
\node[chip, fill=white, draw=qMute!45, line width=0.4pt] at (14.529,-1.820) {vegetation};
\node[chip, fill=white, draw=qMute!45, line width=0.4pt] at (11.210,-2.160) {body shape\textsuperscript{\,zh}};
\node[chip, fill=white, draw=qMute!45, line width=0.4pt] at (12.840,-2.160) {feet};
\node[chip, fill=white, draw=qMute!45, line width=0.4pt] at (13.481,-2.160) {wildlife};
\node[sub] at (11.210,-2.580) {only Gemma-3-4B};
\node[chip, fill=white, draw=qMute!45, line width=0.4pt] at (11.210,-2.950) {majestic};
\node[chip, fill=white, draw=qMute!45, line width=0.4pt] at (12.288,-2.950) {ears};
\node[chip, fill=white, draw=qMute!45, line width=0.4pt] at (12.994,-2.950) {trunk};
\node[chip, fill=white, draw=qMute!45, line width=0.4pt] at (13.761,-2.950) {images};
\node[chip, fill=white, draw=qMute!45, line width=0.4pt] at (14.742,-2.950) {Tanzania};
\node[chip, fill=white, draw=qMute!45, line width=0.4pt] at (15.896,-2.950) {pictured};
\node[chip, fill=white, draw=qMute!45, line width=0.4pt] at (11.210,-3.290) {oversized};
\node[chip, fill=white, draw=qMute!45, line width=0.4pt] at (12.411,-3.290) {sturdy};
\node[card, anchor=north west, minimum width=8.630cm, minimum height=3.850cm] at (0.000,-4.050) {};
\node[ttl] at (0.180,-4.420) {pizza};
\node[num, anchor=base east] at (8.450,-4.420) {6 of 12 words shared};
\begin{scope}\clip[rounded corners=3pt] (0.180,-4.670) rectangle ++(1.900,-1.425);
\node[anchor=north west, inner sep=0] at (0.180,-4.670) {\includegraphics[width=1.900cm,height=1.425cm]{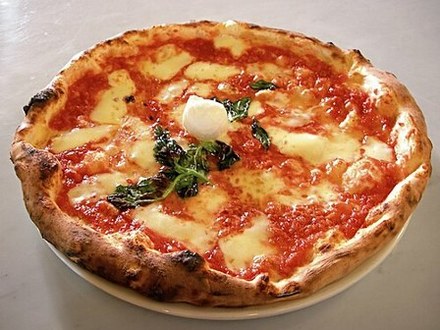}};
\end{scope}
\node[sub] at (2.380,-4.710) {read by both models};
\node[chip, fill=qInk!9, draw=qInk!50, line width=0.4pt] at (2.380,-5.080) {Pizza};
\node[chip, fill=qInk!9, draw=qInk!50, line width=0.4pt] at (3.187,-5.080) {sauce};
\node[chip, fill=qInk!9, draw=qInk!50, line width=0.4pt] at (4.052,-5.080) {melted};
\node[chip, fill=qInk!9, draw=qInk!50, line width=0.4pt] at (4.985,-5.080) {crust};
\node[chip, fill=qInk!9, draw=qInk!50, line width=0.4pt] at (5.740,-5.080) {tomato};
\node[chip, fill=qInk!9, draw=qInk!50, line width=0.4pt] at (6.681,-5.080) {cheese};
\node[sub] at (2.380,-5.500) {only Qwen3.5-4B};
\node[chip, fill=white, draw=qMute!45, line width=0.4pt] at (2.380,-5.870) {toppings};
\node[chip, fill=white, draw=qMute!45, line width=0.4pt] at (3.483,-5.870) {creamy};
\node[chip, fill=white, draw=qMute!45, line width=0.4pt] at (4.472,-5.870) {rim};
\node[chip, fill=white, draw=qMute!45, line width=0.4pt] at (5.057,-5.870) {parsley};
\node[chip, fill=white, draw=qMute!45, line width=0.4pt] at (6.039,-5.870) {plates};
\node[chip, fill=white, draw=qMute!45, line width=0.4pt] at (6.897,-5.870) {picture\textsuperscript{\,zh}};
\node[sub] at (2.380,-6.290) {only Gemma-3-4B};
\node[chip, fill=white, draw=qMute!45, line width=0.4pt] at (2.380,-6.660) {mozzarella};
\node[chip, fill=white, draw=qMute!45, line width=0.4pt] at (3.708,-6.660) {leafy};
\node[chip, fill=white, draw=qMute!45, line width=0.4pt] at (4.453,-6.660) {dough};
\node[chip, fill=white, draw=qMute!45, line width=0.4pt] at (5.340,-6.660) {images};
\node[chip, fill=white, draw=qMute!45, line width=0.4pt] at (6.322,-6.660) {culinary};
\node[chip, fill=white, draw=qMute!45, line width=0.4pt] at (7.360,-6.660) {edges};
\node[card, anchor=north west, minimum width=8.630cm, minimum height=3.850cm] at (8.830,-4.050) {};
\node[ttl] at (9.010,-4.420) {guitar};
\node[num, anchor=base east] at (17.280,-4.420) {3 of 12 words shared};
\begin{scope}\clip[rounded corners=3pt] (9.010,-4.670) rectangle ++(1.406,-2.300);
\node[anchor=north west, inner sep=0] at (9.010,-4.670) {\includegraphics[width=1.406cm,height=2.300cm]{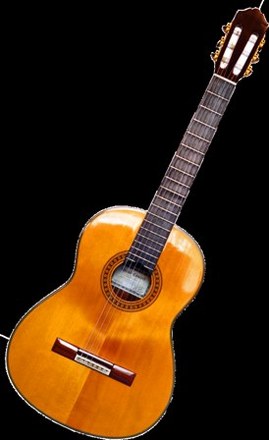}};
\end{scope}
\node[sub] at (11.210,-4.710) {read by both models};
\node[chip, fill=qInk!9, draw=qInk!50, line width=0.4pt] at (11.210,-5.080) {guitar};
\node[chip, fill=qInk!9, draw=qInk!50, line width=0.4pt] at (12.037,-5.080) {Classical};
\node[chip, fill=qInk!9, draw=qInk!50, line width=0.4pt] at (13.194,-5.080) {background};
\node[sub] at (11.210,-5.500) {only Qwen3.5-4B};
\node[chip, fill=white, draw=qMute!45, line width=0.4pt] at (11.210,-5.870) {picture\textsuperscript{\,zh}};
\node[chip, fill=white, draw=qMute!45, line width=0.4pt] at (12.366,-5.870) {wooden};
\node[chip, fill=white, draw=qMute!45, line width=0.4pt] at (13.410,-5.870) {madera};
\node[chip, fill=white, draw=qMute!45, line width=0.4pt] at (14.431,-5.870) {Spanish};
\node[chip, fill=white, draw=qMute!45, line width=0.4pt] at (15.501,-5.870) {Spain\textsuperscript{\,zh}};
\node[chip, fill=white, draw=qMute!45, line width=0.4pt] at (11.210,-6.210) {playing\textsuperscript{\,zh}};
\node[chip, fill=white, draw=qMute!45, line width=0.4pt] at (12.398,-6.210) {rectangular};
\node[chip, fill=white, draw=qMute!45, line width=0.4pt] at (13.770,-6.210) {fret};
\node[chip, fill=white, draw=qMute!45, line width=0.4pt] at (14.364,-6.210) {top\textsuperscript{\,zh}};
\node[sub] at (11.210,-6.630) {only Gemma-3-4B};
\node[chip, fill=white, draw=qMute!45, line width=0.4pt] at (11.210,-7.000) {inlay};
\node[chip, fill=white, draw=qMute!45, line width=0.4pt] at (11.935,-7.000) {images};
\node[chip, fill=white, draw=qMute!45, line width=0.4pt] at (12.916,-7.000) {instruments};
\node[chip, fill=white, draw=qMute!45, line width=0.4pt] at (14.324,-7.000) {hardwood};
\node[chip, fill=white, draw=qMute!45, line width=0.4pt] at (15.562,-7.000) {reddish};
\node[chip, fill=white, draw=qMute!45, line width=0.4pt] at (11.210,-7.340) {strings};
\node[chip, fill=white, draw=qMute!45, line width=0.4pt] at (12.132,-7.340) {traditional};
\node[chip, fill=white, draw=qMute!45, line width=0.4pt] at (13.356,-7.340) {closeup};
\node[chip, fill=white, draw=qMute!45, line width=0.4pt] at (14.390,-7.340) {backgroundColor};
\node[card, anchor=north west, minimum width=8.630cm, minimum height=3.850cm] at (0.000,-8.100) {};
\node[ttl] at (0.180,-8.470) {Moon landing};
\node[num, anchor=base east] at (8.450,-8.470) {5 of 12 words shared};
\begin{scope}\clip[rounded corners=3pt] (0.180,-8.720) rectangle ++(1.900,-1.913);
\node[anchor=north west, inner sep=0] at (0.180,-8.720) {\includegraphics[width=1.900cm,height=1.913cm]{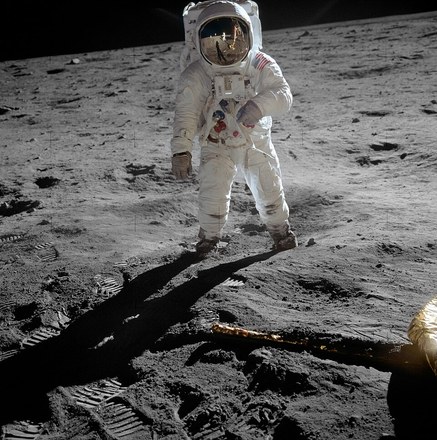}};
\end{scope}
\node[sub] at (2.380,-8.760) {read by both models};
\node[chip, fill=qInk!9, draw=qInk!50, line width=0.4pt] at (2.380,-9.130) {Moon};
\node[chip, fill=qInk!9, draw=qInk!50, line width=0.4pt] at (3.208,-9.130) {Astronaut};
\node[chip, fill=qInk!9, draw=qInk!50, line width=0.4pt] at (4.419,-9.130) {crater};
\node[chip, fill=qInk!9, draw=qInk!50, line width=0.4pt] at (5.253,-9.130) {NASA};
\node[chip, fill=qInk!9, draw=qInk!50, line width=0.4pt] at (6.117,-9.130) {shadows};
\node[sub] at (2.380,-9.550) {only Qwen3.5-4B};
\node[chip, fill=white, draw=qMute!45, line width=0.4pt] at (2.380,-9.920) {bottom right corner\textsuperscript{\,zh}};
\node[chip, fill=white, draw=qMute!45, line width=0.4pt] at (4.713,-9.920) {footprint\textsuperscript{\,zh}};
\node[chip, fill=white, draw=qMute!45, line width=0.4pt] at (6.000,-9.920) {spaceflight\textsuperscript{\,zh}};
\node[chip, fill=white, draw=qMute!45, line width=0.4pt] at (2.380,-10.260) {picture\textsuperscript{\,zh}};
\node[chip, fill=white, draw=qMute!45, line width=0.4pt] at (3.536,-10.260) {gloves};
\node[chip, fill=white, draw=qMute!45, line width=0.4pt] at (4.439,-10.260) {helmet};
\node[chip, fill=white, draw=qMute!45, line width=0.4pt] at (5.372,-10.260) {debris};
\node[sub] at (2.380,-10.680) {only Gemma-3-4B};
\node[chip, fill=white, draw=qMute!45, line width=0.4pt] at (2.380,-11.050) {Apollo};
\node[chip, fill=white, draw=qMute!45, line width=0.4pt] at (3.268,-11.050) {lunar};
\node[chip, fill=white, draw=qMute!45, line width=0.4pt] at (4.035,-11.050) {photographs};
\node[chip, fill=white, draw=qMute!45, line width=0.4pt] at (5.523,-11.050) {images};
\node[chip, fill=white, draw=qMute!45, line width=0.4pt] at (6.504,-11.050) {barren};
\node[chip, fill=white, draw=qMute!45, line width=0.4pt] at (7.415,-11.050) {landings};
\node[chip, fill=white, draw=qMute!45, line width=0.4pt] at (2.380,-11.390) {walking};
\node[card, anchor=north west, minimum width=8.630cm, minimum height=3.850cm] at (8.830,-8.100) {};
\node[ttl] at (9.010,-8.470) {Colosseum};
\node[num, anchor=base east] at (17.280,-8.470) {2 of 12 words shared};
\begin{scope}\clip[rounded corners=3pt] (9.010,-8.720) rectangle ++(1.900,-1.330);
\node[anchor=north west, inner sep=0] at (9.010,-8.720) {\includegraphics[width=1.900cm,height=1.330cm]{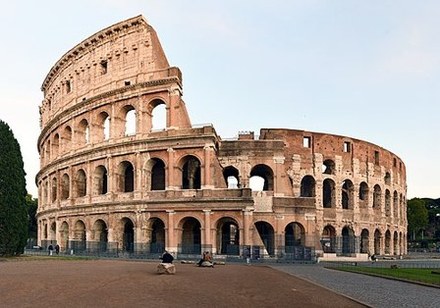}};
\end{scope}
\node[sub] at (11.210,-8.760) {read by both models};
\node[chip, fill=qInk!9, draw=qInk!50, line width=0.4pt] at (11.210,-9.130) {Rome};
\node[chip, fill=qInk!9, draw=qInk!50, line width=0.4pt] at (12.072,-9.130) {Tree};
\node[sub] at (11.210,-9.550) {only Qwen3.5-4B};
\node[chip, fill=white, draw=qMute!45, line width=0.4pt] at (11.210,-9.920) {balcon};
\node[chip, fill=white, draw=qMute!45, line width=0.4pt] at (12.136,-9.920) {arch\textsuperscript{\,zh}};
\node[chip, fill=white, draw=qMute!45, line width=0.4pt] at (13.063,-9.920) {Monument};
\node[chip, fill=white, draw=qMute!45, line width=0.4pt] at (14.375,-9.920) {redd};
\node[chip, fill=white, draw=qMute!45, line width=0.4pt] at (15.092,-9.920) {tourists\textsuperscript{\,zh}};
\node[chip, fill=white, draw=qMute!45, line width=0.4pt] at (16.295,-9.920) {plaza};
\node[chip, fill=white, draw=qMute!45, line width=0.4pt] at (11.210,-10.260) {building\textsuperscript{\,zh}};
\node[chip, fill=white, draw=qMute!45, line width=0.4pt] at (12.465,-10.260) {Col};
\node[chip, fill=white, draw=qMute!45, line width=0.4pt] at (13.074,-10.260) {picture\textsuperscript{\,zh}};
\node[chip, fill=white, draw=qMute!45, line width=0.4pt] at (14.230,-10.260) {facade};
\node[sub] at (11.210,-10.680) {only Gemma-3-4B};
\node[chip, fill=white, draw=qMute!45, line width=0.4pt] at (11.210,-11.050) {Coliseum};
\node[chip, fill=white, draw=qMute!45, line width=0.4pt] at (12.400,-11.050) {Romans};
\node[chip, fill=white, draw=qMute!45, line width=0.4pt] at (13.493,-11.050) {doorways};
\node[chip, fill=white, draw=qMute!45, line width=0.4pt] at (14.703,-11.050) {gladi};
\node[chip, fill=white, draw=qMute!45, line width=0.4pt] at (15.444,-11.050) {images};
\node[chip, fill=white, draw=qMute!45, line width=0.4pt] at (11.210,-11.390) {history};
\node[chip, fill=white, draw=qMute!45, line width=0.4pt] at (12.136,-11.390) {ruins};
\node[chip, fill=white, draw=qMute!45, line width=0.4pt] at (12.892,-11.390) {auditorium};
\node[chip, fill=white, draw=qMute!45, line width=0.4pt] at (14.189,-11.390) {construction};
\node[chip, fill=white, draw=qMute!45, line width=0.4pt] at (15.648,-11.390) {sunset};
\node[card, anchor=north west, minimum width=8.630cm, minimum height=3.850cm] at (0.000,-12.150) {};
\node[ttl] at (0.180,-12.520) {Eiffel Tower};
\node[num, anchor=base east] at (8.450,-12.520) {3 of 12 words shared};
\begin{scope}\clip[rounded corners=3pt] (0.180,-12.770) rectangle ++(1.244,-2.300);
\node[anchor=north west, inner sep=0] at (0.180,-12.770) {\includegraphics[width=1.244cm,height=2.300cm]{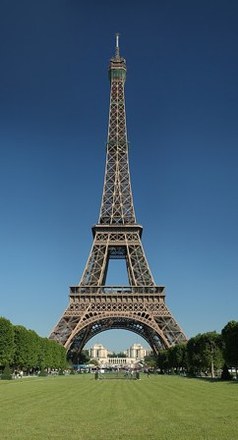}};
\end{scope}
\node[sub] at (2.380,-12.810) {read by both models};
\node[chip, fill=qInk!9, draw=qInk!50, line width=0.4pt] at (2.380,-13.180) {Paris};
\node[chip, fill=qInk!9, draw=qInk!50, line width=0.4pt] at (3.153,-13.180) {sunny};
\node[chip, fill=qInk!9, draw=qInk!50, line width=0.4pt] at (4.013,-13.180) {Towers};
\node[sub] at (2.380,-13.600) {only Qwen3.5-4B};
\node[chip, fill=white, draw=qMute!45, line width=0.4pt] at (2.380,-13.970) {Eiff};
\node[chip, fill=white, draw=qMute!45, line width=0.4pt] at (2.973,-13.970) {lawn\textsuperscript{\,zh}};
\node[chip, fill=white, draw=qMute!45, line width=0.4pt] at (3.922,-13.970) {towering\textsuperscript{\,zh}};
\node[chip, fill=white, draw=qMute!45, line width=0.4pt] at (5.241,-13.970) {iron tower\textsuperscript{\,zh}};
\node[chip, fill=white, draw=qMute!45, line width=0.4pt] at (6.692,-13.970) {base\textsuperscript{\,zh}};
\node[chip, fill=white, draw=qMute!45, line width=0.4pt] at (2.380,-14.310) {blue sky\textsuperscript{\,zh}};
\node[chip, fill=white, draw=qMute!45, line width=0.4pt] at (3.686,-14.310) {steel structure\textsuperscript{\,zh}};
\node[chip, fill=white, draw=qMute!45, line width=0.4pt] at (5.551,-14.310) {tourists\textsuperscript{\,zh}};
\node[chip, fill=white, draw=qMute!45, line width=0.4pt] at (6.754,-14.310) {Legs};
\node[sub] at (2.380,-14.730) {only Gemma-3-4B};
\node[chip, fill=white, draw=qMute!45, line width=0.4pt] at (2.380,-15.100) {Eiffel};
\node[chip, fill=white, draw=qMute!45, line width=0.4pt] at (3.141,-15.100) {grasses};
\node[chip, fill=white, draw=qMute!45, line width=0.4pt] at (4.184,-15.100) {trees};
\node[chip, fill=white, draw=qMute!45, line width=0.4pt] at (4.947,-15.100) {images};
\node[chip, fill=white, draw=qMute!45, line width=0.4pt] at (5.929,-15.100) {blue};
\node[chip, fill=white, draw=qMute!45, line width=0.4pt] at (6.624,-15.100) {park};
\node[chip, fill=white, draw=qMute!45, line width=0.4pt] at (2.380,-15.440) {constructed};
\node[chip, fill=white, draw=qMute!45, line width=0.4pt] at (3.788,-15.440) {Parisian};
\node[chip, fill=white, draw=qMute!45, line width=0.4pt] at (4.852,-15.440) {reddish};
\node[card, anchor=north west, minimum width=8.630cm, minimum height=3.850cm] at (8.830,-12.150) {};
\node[ttl] at (9.010,-12.520) {portrait};
\node[num, anchor=base east] at (17.280,-12.520) {4 of 12 words shared};
\begin{scope}\clip[rounded corners=3pt] (9.010,-12.770) rectangle ++(1.725,-2.300);
\node[anchor=north west, inner sep=0] at (9.010,-12.770) {\includegraphics[width=1.725cm,height=2.300cm]{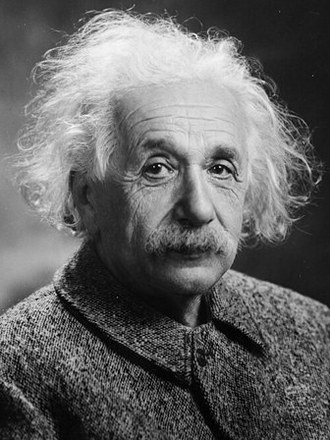}};
\end{scope}
\node[sub] at (11.210,-12.810) {read by both models};
\node[chip, fill=qInk!9, draw=qInk!50, line width=0.4pt] at (11.210,-13.180) {Einstein};
\node[chip, fill=qInk!9, draw=qInk!50, line width=0.4pt] at (12.259,-13.180) {portrait};
\node[chip, fill=qInk!9, draw=qInk!50, line width=0.4pt] at (13.224,-13.180) {wrinkles};
\node[chip, fill=qInk!9, draw=qInk!50, line width=0.4pt] at (14.294,-13.180) {Albert};
\node[sub] at (11.210,-13.600) {only Qwen3.5-4B};
\node[chip, fill=white, draw=qMute!45, line width=0.4pt] at (11.210,-13.970) {beard};
\node[chip, fill=white, draw=qMute!45, line width=0.4pt] at (12.048,-13.970) {collar};
\node[chip, fill=white, draw=qMute!45, line width=0.4pt] at (12.853,-13.970) {sweater};
\node[chip, fill=white, draw=qMute!45, line width=0.4pt] at (13.887,-13.970) {messy};
\node[chip, fill=white, draw=qMute!45, line width=0.4pt] at (14.795,-13.970) {photo\textsuperscript{\,zh}};
\node[chip, fill=white, draw=qMute!45, line width=0.4pt] at (15.840,-13.970) {jacket};
\node[chip, fill=white, draw=qMute!45, line width=0.4pt] at (11.210,-14.310) {hairstyle};
\node[chip, fill=white, draw=qMute!45, line width=0.4pt] at (12.307,-14.310) {iconic};
\node[sub] at (11.210,-14.730) {only Gemma-3-4B};
\node[chip, fill=white, draw=qMute!45, line width=0.4pt] at (11.210,-15.100) {images};
\node[chip, fill=white, draw=qMute!45, line width=0.4pt] at (12.192,-15.100) {hair};
\node[chip, fill=white, draw=qMute!45, line width=0.4pt] at (12.838,-15.100) {curls};
\node[chip, fill=white, draw=qMute!45, line width=0.4pt] at (13.581,-15.100) {garments};
\node[chip, fill=white, draw=qMute!45, line width=0.4pt] at (14.769,-15.100) {photographs};
\node[chip, fill=white, draw=qMute!45, line width=0.4pt] at (16.256,-15.100) {haired};
\node[chip, fill=white, draw=qMute!45, line width=0.4pt] at (11.210,-15.440) {aging};
\node[chip, fill=white, draw=qMute!45, line width=0.4pt] at (12.024,-15.440) {eyes};
\node[card, anchor=north west, minimum width=8.630cm, minimum height=3.850cm] at (0.000,-16.200) {};
\node[ttl] at (0.180,-16.570) {menu};
\node[num, anchor=base east] at (8.450,-16.570) {0 of 12 words shared};
\begin{scope}\clip[rounded corners=3pt] (0.180,-16.820) rectangle ++(1.900,-1.900);
\node[anchor=north west, inner sep=0] at (0.180,-16.820) {\includegraphics[width=1.900cm,height=1.900cm]{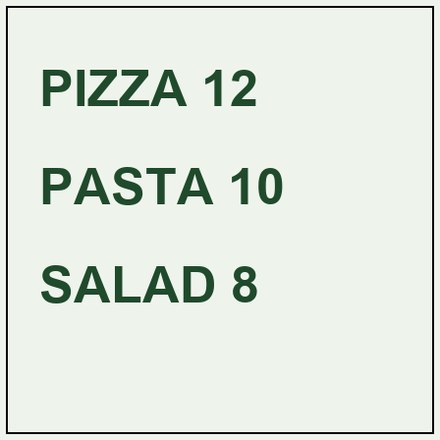}};
\end{scope}
\node[sub] at (2.380,-16.860) {read by both models};
\node[sub, font=\sffamily\itshape\fontsize{6}{7}\selectfont] at (2.380,-17.230) {none};
\node[sub] at (2.380,-17.650) {only Qwen3.5-4B};
\node[chip, fill=white, draw=qMute!45, line width=0.4pt] at (2.380,-18.020) {\_width};
\node[chip, fill=white, draw=qMute!45, line width=0.4pt] at (3.291,-18.020) {seven\textsuperscript{\,zh}};
\node[chip, fill=white, draw=qMute!45, line width=0.4pt] at (4.369,-18.020) {Twenty};
\node[chip, fill=white, draw=qMute!45, line width=0.4pt] at (5.334,-18.020) {border\textsuperscript{\,zh}};
\node[chip, fill=white, draw=qMute!45, line width=0.4pt] at (6.468,-18.020) {Width};
\node[chip, fill=white, draw=qMute!45, line width=0.4pt] at (7.306,-18.020) {six\textsuperscript{\,zh}};
\node[chip, fill=white, draw=qMute!45, line width=0.4pt] at (2.380,-18.360) {font};
\node[chip, fill=white, draw=qMute!45, line width=0.4pt] at (3.024,-18.360) {Five};
\node[chip, fill=white, draw=qMute!45, line width=0.4pt] at (3.712,-18.360) {Ten};
\node[chip, fill=white, draw=qMute!45, line width=0.4pt] at (4.350,-18.360) {fontSize};
\node[chip, fill=white, draw=qMute!45, line width=0.4pt] at (5.408,-18.360) {twelve\textsuperscript{\,zh}};
\node[chip, fill=white, draw=qMute!45, line width=0.4pt] at (6.526,-18.360) {FOUR};
\node[sub] at (2.380,-18.780) {only Gemma-3-4B};
\node[chip, fill=white, draw=qMute!45, line width=0.4pt] at (2.380,-19.150) {prices};
\node[chip, fill=white, draw=qMute!45, line width=0.4pt] at (3.245,-19.150) {Pizza};
\node[chip, fill=white, draw=qMute!45, line width=0.4pt] at (4.052,-19.150) {Pasta};
\node[chip, fill=white, draw=qMute!45, line width=0.4pt] at (4.885,-19.150) {Menu};
\node[chip, fill=white, draw=qMute!45, line width=0.4pt] at (5.713,-19.150) {salad};
\node[chip, fill=white, draw=qMute!45, line width=0.4pt] at (6.516,-19.150) {restaurant};
\node[chip, fill=white, draw=qMute!45, line width=0.4pt] at (2.380,-19.490) {images};
\node[chip, fill=white, draw=qMute!45, line width=0.4pt] at (3.362,-19.490) {items};
\node[chip, fill=white, draw=qMute!45, line width=0.4pt] at (4.162,-19.490) {price of\textsuperscript{\,zh}};
\node[chip, fill=white, draw=qMute!45, line width=0.4pt] at (5.382,-19.490) {green};
\node[chip, fill=white, draw=qMute!45, line width=0.4pt] at (6.218,-19.490) {backgroundColor};
\node[chip, fill=white, draw=qMute!45, line width=0.4pt] at (2.380,-19.830) {dishes};
\node[card, anchor=north west, minimum width=8.630cm, minimum height=3.850cm] at (8.830,-16.200) {};
\node[ttl] at (9.010,-16.570) {bar chart};
\node[num, anchor=base east] at (17.280,-16.570) {5 of 12 words shared};
\begin{scope}\clip[rounded corners=3pt] (9.010,-16.820) rectangle ++(1.900,-1.900);
\node[anchor=north west, inner sep=0] at (9.010,-16.820) {\includegraphics[width=1.900cm,height=1.900cm]{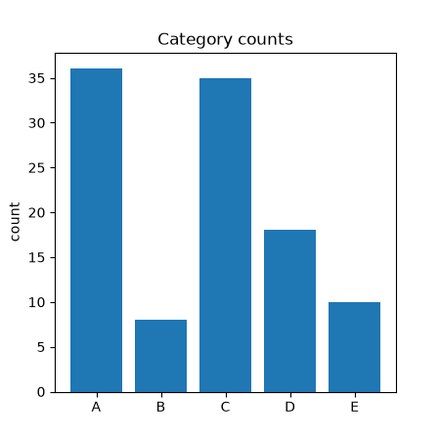}};
\end{scope}
\node[sub] at (11.210,-16.860) {read by both models};
\node[chip, fill=qInk!9, draw=qInk!50, line width=0.4pt] at (11.210,-17.230) {bars};
\node[chip, fill=qInk!9, draw=qInk!50, line width=0.4pt] at (11.918,-17.230) {count};
\node[chip, fill=qInk!9, draw=qInk!50, line width=0.4pt] at (12.735,-17.230) {Category};
\node[chip, fill=qInk!9, draw=qInk!50, line width=0.4pt] at (13.898,-17.230) {histogram};
\node[chip, fill=qInk!9, draw=qInk!50, line width=0.4pt] at (15.132,-17.230) {Title};
\node[sub] at (11.210,-17.650) {only Qwen3.5-4B};
\node[chip, fill=white, draw=qMute!45, line width=0.4pt] at (11.210,-18.020) {tick marks\textsuperscript{\,zh}};
\node[chip, fill=white, draw=qMute!45, line width=0.4pt] at (12.695,-18.020) {tallest};
\node[chip, fill=white, draw=qMute!45, line width=0.4pt] at (13.545,-18.020) {chart\textsuperscript{\,zh}};
\node[chip, fill=white, draw=qMute!45, line width=0.4pt] at (14.539,-18.020) {-axis};
\node[chip, fill=white, draw=qMute!45, line width=0.4pt] at (15.283,-18.020) {heights};
\node[chip, fill=white, draw=qMute!45, line width=0.4pt] at (16.267,-18.020) {Ten};
\node[chip, fill=white, draw=qMute!45, line width=0.4pt] at (11.210,-18.360) {Thirty};
\node[sub] at (11.210,-18.780) {only Gemma-3-4B};
\node[chip, fill=white, draw=qMute!45, line width=0.4pt] at (11.210,-19.150) {approximately};
\node[chip, fill=white, draw=qMute!45, line width=0.4pt] at (12.834,-19.150) {data};
\node[chip, fill=white, draw=qMute!45, line width=0.4pt] at (13.537,-19.150) {Blue};
\node[chip, fill=white, draw=qMute!45, line width=0.4pt] at (14.256,-19.150) {graphs};
\node[chip, fill=white, draw=qMute!45, line width=0.4pt] at (15.203,-19.150) {occurrences};
\node[chip, fill=white, draw=qMute!45, line width=0.4pt] at (11.210,-19.490) {labels};
\node[chip, fill=white, draw=qMute!45, line width=0.4pt] at (12.061,-19.490) {Categor};
\end{tikzpicture}

%% file: figs/app_qual_located.tex
\definecolor{qInk}{HTML}{2B2F36}\definecolor{qMute}{HTML}{646A73}\definecolor{qLine}{HTML}{E3E5E9}\definecolor{qLocal}{HTML}{D6247F}\definecolor{qA}{HTML}{0072B2}\definecolor{qB}{HTML}{D55E00}\definecolor{qC}{HTML}{009E73}\definecolor{qD}{HTML}{CC79A7}\definecolor{qE}{HTML}{56B4E9}
\begin{tikzpicture}[x=1cm,y=1cm,card/.style={draw=qLine, line width=0.5pt, fill=white, rounded corners=5pt, drop shadow={opacity=0.10, shadow xshift=0.3pt, shadow yshift=-0.7pt}},ttl/.style={anchor=base west, inner sep=0pt, text=qInk, font=\sffamily\bfseries\fontsize{7.4}{8.5}\selectfont},sub/.style={anchor=base west, inner sep=0pt, text=qMute, font=\sffamily\fontsize{6}{7}\selectfont},wd/.style={anchor=base west, inner sep=0pt, text=qInk, font=\sffamily\fontsize{6.3}{7.5}\selectfont},dw/.style={anchor=base west, inner sep=0pt, text=qInk, font=\sffamily\fontsize{6.1}{7.5}\selectfont},num/.style={anchor=base east, inner sep=0pt, text=qMute, font=\sffamily\fontsize{5.8}{7}\selectfont},badge/.style={rounded corners=1.2pt, inner sep=0pt, minimum width=0.36cm, minimum height=0.25cm, text=white, font=\sffamily\bfseries\fontsize{5.8}{6}\selectfont},pill/.style={rounded corners=3.2pt, inner xsep=3pt, inner ysep=1.6pt, text=white, font=\sffamily\bfseries\fontsize{6}{6.5}\selectfont, anchor=base west}]
\node[card, anchor=north west, minimum width=17.460cm, minimum height=4.130cm] at (0,0.000) {};
\node[ttl] at (0.2,-0.370) {Text is read where it is written};
\node[pill, fill=qInk, anchor=base east] (pl0) at (17.260,-0.370) {Gemma-3-4B};
\node[num] at (14.310,-0.370) {coefficient $c_b$};
\fill[qLocal, opacity=0.15] (14.360,-0.400) rectangle ++(0.2,0.2);
\fill[qLocal, opacity=0.34] (14.560,-0.400) rectangle ++(0.2,0.2);
\fill[qLocal, opacity=0.53] (14.760,-0.400) rectangle ++(0.2,0.2);
\fill[qLocal, opacity=0.71] (14.960,-0.400) rectangle ++(0.2,0.2);
\fill[qLocal, opacity=0.90] (15.160,-0.400) rectangle ++(0.2,0.2);
\draw[qLine, line width=0.3pt] (14.360,-0.400) rectangle ++(1.0,0.2);
\node[wd, anchor=base, font=\sffamily\bfseries\fontsize{6.6}{7.5}\selectfont] at (1.930,-0.700) {Pizza};
\node[num, anchor=base] at (1.930,-0.900) {layer 25};
\node[anchor=north west, inner sep=0] at (0.455,-0.980) {\includegraphics[width=2.950cm,height=2.950cm]{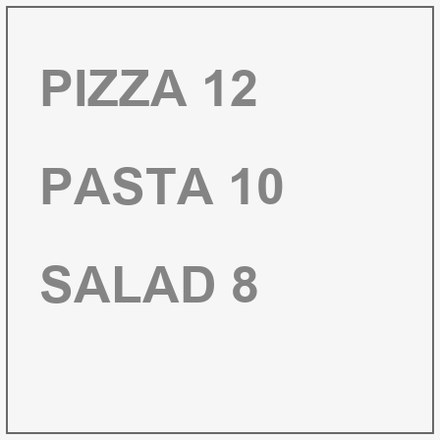}};
\fill[qLocal, opacity=0.90] (1.008,-0.980) rectangle (1.193,-1.164);
\fill[qLocal, opacity=0.90] (1.008,-1.164) rectangle (1.193,-1.349);
\fill[qLocal, opacity=0.80] (1.377,-1.164) rectangle (1.561,-1.349);
\fill[qLocal, opacity=0.34] (0.639,-1.349) rectangle (0.824,-1.533);
\fill[qLocal, opacity=0.63] (0.824,-1.349) rectangle (1.008,-1.533);
\fill[qLocal, opacity=0.80] (1.008,-1.349) rectangle (1.193,-1.533);
\fill[qLocal, opacity=0.79] (1.193,-1.349) rectangle (1.377,-1.533);
\fill[qLocal, opacity=0.64] (1.377,-1.349) rectangle (1.561,-1.533);
\fill[qLocal, opacity=0.58] (0.824,-1.533) rectangle (1.008,-1.718);
\fill[qLocal, opacity=0.63] (1.008,-1.533) rectangle (1.193,-1.718);
\fill[qLocal, opacity=0.44] (1.193,-1.533) rectangle (1.377,-1.718);
\fill[qLocal, opacity=0.90] (0.824,-1.718) rectangle (1.008,-1.902);
\fill[qLocal, opacity=0.82] (1.008,-1.718) rectangle (1.193,-1.902);
\fill[qLocal, opacity=0.71] (1.193,-1.718) rectangle (1.377,-1.902);
\fill[qLocal, opacity=0.79] (2.852,-1.718) rectangle (3.036,-1.902);
\fill[qLocal, opacity=0.66] (0.455,-2.086) rectangle (0.639,-2.271);
\fill[qLocal, opacity=0.45] (0.455,-2.639) rectangle (0.639,-2.824);
\fill[qLocal, opacity=0.39] (3.221,-2.824) rectangle (3.405,-3.008);
\fill[qLocal, opacity=0.43] (2.299,-3.561) rectangle (2.483,-3.746);
\fill[qLocal, opacity=0.57] (1.746,-3.746) rectangle (1.930,-3.930);
\draw[qLine, line width=0.45pt] (0.455,-0.980) rectangle (3.405,-3.930);
\node[wd, anchor=base, font=\sffamily\bfseries\fontsize{6.6}{7.5}\selectfont] at (5.330,-0.700) {Pasta};
\node[num, anchor=base] at (5.330,-0.900) {layer 25};
\node[anchor=north west, inner sep=0] at (3.855,-0.980) {\includegraphics[width=2.950cm,height=2.950cm]{figs/qual/note_menu_g.jpg}};
\fill[qLocal, opacity=0.74] (4.224,-1.902) rectangle (4.408,-2.086);
\fill[qLocal, opacity=0.87] (4.408,-1.902) rectangle (4.593,-2.086);
\fill[qLocal, opacity=0.90] (4.593,-1.902) rectangle (4.777,-2.086);
\fill[qLocal, opacity=0.84] (4.777,-1.902) rectangle (4.961,-2.086);
\fill[qLocal, opacity=0.75] (6.621,-1.902) rectangle (6.805,-2.086);
\fill[qLocal, opacity=0.45] (4.039,-2.086) rectangle (4.224,-2.271);
\fill[qLocal, opacity=0.54] (4.224,-2.086) rectangle (4.408,-2.271);
\fill[qLocal, opacity=0.66] (4.408,-2.086) rectangle (4.593,-2.271);
\fill[qLocal, opacity=0.77] (4.593,-2.086) rectangle (4.777,-2.271);
\fill[qLocal, opacity=0.69] (4.777,-2.086) rectangle (4.961,-2.271);
\fill[qLocal, opacity=0.40] (4.961,-2.086) rectangle (5.146,-2.271);
\fill[qLocal, opacity=0.71] (5.883,-2.086) rectangle (6.068,-2.271);
\fill[qLocal, opacity=0.40] (6.436,-2.086) rectangle (6.621,-2.271);
\fill[qLocal, opacity=0.86] (6.621,-2.086) rectangle (6.805,-2.271);
\fill[qLocal, opacity=0.64] (4.224,-2.271) rectangle (4.408,-2.455);
\fill[qLocal, opacity=0.70] (4.408,-2.271) rectangle (4.593,-2.455);
\fill[qLocal, opacity=0.48] (4.777,-3.008) rectangle (4.961,-3.193);
\fill[qLocal, opacity=0.39] (4.224,-3.193) rectangle (4.408,-3.377);
\fill[qLocal, opacity=0.84] (4.408,-3.193) rectangle (4.593,-3.377);
\fill[qLocal, opacity=0.51] (4.593,-3.193) rectangle (4.777,-3.377);
\fill[qLocal, opacity=0.63] (4.408,-3.377) rectangle (4.593,-3.561);
\fill[qLocal, opacity=0.54] (4.593,-3.377) rectangle (4.777,-3.561);
\fill[qLocal, opacity=0.71] (4.961,-3.377) rectangle (5.146,-3.561);
\draw[qLine, line width=0.45pt] (3.855,-0.980) rectangle (6.805,-3.930);
\node[wd, anchor=base, font=\sffamily\bfseries\fontsize{6.6}{7.5}\selectfont] at (8.730,-0.700) {salad};
\node[num, anchor=base] at (8.730,-0.900) {layer 25};
\node[anchor=north west, inner sep=0] at (7.255,-0.980) {\includegraphics[width=2.950cm,height=2.950cm]{figs/qual/note_menu_g.jpg}};
\fill[qLocal, opacity=0.82] (7.993,-2.455) rectangle (8.177,-2.639);
\fill[qLocal, opacity=0.42] (7.439,-2.639) rectangle (7.624,-2.824);
\fill[qLocal, opacity=0.41] (7.624,-2.639) rectangle (7.808,-2.824);
\fill[qLocal, opacity=0.80] (7.808,-2.639) rectangle (7.993,-2.824);
\fill[qLocal, opacity=0.90] (7.993,-2.639) rectangle (8.177,-2.824);
\fill[qLocal, opacity=0.79] (8.177,-2.639) rectangle (8.361,-2.824);
\fill[qLocal, opacity=0.55] (8.361,-2.639) rectangle (8.546,-2.824);
\fill[qLocal, opacity=0.84] (10.021,-2.639) rectangle (10.205,-2.824);
\fill[qLocal, opacity=0.41] (7.624,-2.824) rectangle (7.808,-3.008);
\fill[qLocal, opacity=0.74] (7.808,-2.824) rectangle (7.993,-3.008);
\fill[qLocal, opacity=0.67] (7.993,-2.824) rectangle (8.177,-3.008);
\fill[qLocal, opacity=0.39] (8.177,-2.824) rectangle (8.361,-3.008);
\fill[qLocal, opacity=0.77] (7.808,-3.008) rectangle (7.993,-3.193);
\fill[qLocal, opacity=0.66] (7.993,-3.008) rectangle (8.177,-3.193);
\fill[qLocal, opacity=0.63] (9.652,-3.377) rectangle (9.836,-3.561);
\fill[qLocal, opacity=0.77] (7.808,-3.561) rectangle (7.993,-3.746);
\fill[qLocal, opacity=0.79] (7.993,-3.561) rectangle (8.177,-3.746);
\draw[qLine, line width=0.45pt] (7.255,-0.980) rectangle (10.205,-3.930);
\node[wd, anchor=base, font=\sffamily\bfseries\fontsize{6.6}{7.5}\selectfont] at (12.130,-0.700) {eight};
\node[num, anchor=base] at (12.130,-0.900) {layer 25};
\node[anchor=north west, inner sep=0] at (10.655,-0.980) {\includegraphics[width=2.950cm,height=2.950cm]{figs/qual/note_menu_g.jpg}};
\fill[qLocal, opacity=0.71] (12.130,-2.639) rectangle (12.314,-2.824);
\fill[qLocal, opacity=0.48] (12.314,-2.639) rectangle (12.499,-2.824);
\fill[qLocal, opacity=0.50] (11.761,-2.824) rectangle (11.946,-3.008);
\fill[qLocal, opacity=0.90] (11.946,-2.824) rectangle (12.130,-3.008);
\fill[qLocal, opacity=0.70] (12.130,-2.824) rectangle (12.314,-3.008);
\fill[qLocal, opacity=0.82] (12.868,-2.824) rectangle (13.052,-3.008);
\fill[qLocal, opacity=0.87] (12.130,-3.561) rectangle (12.314,-3.746);
\fill[qLocal, opacity=0.56] (12.314,-3.561) rectangle (12.499,-3.746);
\draw[qLine, line width=0.45pt] (10.655,-0.980) rectangle (13.605,-3.930);
\node[wd, anchor=base, font=\sffamily\bfseries\fontsize{6.6}{7.5}\selectfont] at (15.530,-0.700) {prices};
\node[num, anchor=base] at (15.530,-0.900) {layer 25};
\node[anchor=north west, inner sep=0] at (14.055,-0.980) {\includegraphics[width=2.950cm,height=2.950cm]{figs/qual/note_menu_g.jpg}};
\fill[qLocal, opacity=0.46] (16.452,-0.980) rectangle (16.636,-1.164);
\fill[qLocal, opacity=0.79] (16.083,-1.349) rectangle (16.268,-1.533);
\fill[qLocal, opacity=0.75] (16.268,-1.533) rectangle (16.452,-1.718);
\fill[qLocal, opacity=0.70] (15.899,-1.718) rectangle (16.083,-1.902);
\fill[qLocal, opacity=0.83] (16.083,-1.718) rectangle (16.268,-1.902);
\fill[qLocal, opacity=0.46] (16.821,-1.718) rectangle (17.005,-1.902);
\fill[qLocal, opacity=0.59] (15.530,-2.271) rectangle (15.714,-2.455);
\fill[qLocal, opacity=0.60] (16.452,-2.271) rectangle (16.636,-2.455);
\fill[qLocal, opacity=0.38] (16.821,-2.271) rectangle (17.005,-2.455);
\fill[qLocal, opacity=0.53] (14.424,-2.455) rectangle (14.608,-2.639);
\fill[qLocal, opacity=0.81] (15.530,-2.455) rectangle (15.714,-2.639);
\fill[qLocal, opacity=0.70] (15.714,-2.455) rectangle (15.899,-2.639);
\fill[qLocal, opacity=0.42] (16.636,-2.455) rectangle (16.821,-2.639);
\fill[qLocal, opacity=0.52] (14.055,-2.639) rectangle (14.239,-2.824);
\fill[qLocal, opacity=0.54] (16.636,-2.639) rectangle (16.821,-2.824);
\fill[qLocal, opacity=0.82] (15.899,-2.824) rectangle (16.083,-3.008);
\fill[qLocal, opacity=0.84] (16.083,-2.824) rectangle (16.268,-3.008);
\fill[qLocal, opacity=0.52] (16.821,-2.824) rectangle (17.005,-3.008);
\fill[qLocal, opacity=0.75] (14.239,-3.008) rectangle (14.424,-3.193);
\fill[qLocal, opacity=0.68] (15.530,-3.008) rectangle (15.714,-3.193);
\fill[qLocal, opacity=0.47] (15.899,-3.008) rectangle (16.083,-3.193);
\fill[qLocal, opacity=0.54] (16.268,-3.008) rectangle (16.452,-3.193);
\fill[qLocal, opacity=0.61] (14.055,-3.377) rectangle (14.239,-3.561);
\fill[qLocal, opacity=0.70] (15.714,-3.377) rectangle (15.899,-3.561);
\fill[qLocal, opacity=0.90] (15.899,-3.377) rectangle (16.083,-3.561);
\fill[qLocal, opacity=0.82] (15.161,-3.561) rectangle (15.346,-3.746);
\fill[qLocal, opacity=0.80] (15.346,-3.561) rectangle (15.530,-3.746);
\fill[qLocal, opacity=0.73] (14.424,-3.746) rectangle (14.608,-3.930);
\draw[qLine, line width=0.45pt] (14.055,-0.980) rectangle (17.005,-3.930);
\node[card, anchor=north west, minimum width=17.460cm, minimum height=4.130cm] at (0,-4.300) {};
\node[ttl] at (0.2,-4.670) {Visual tokens name their position};
\node[pill, fill=qInk, anchor=base east] (pl1) at (17.260,-4.670) {Qwen3.5-4B};
\node[num] at (14.310,-4.670) {coefficient $c_b$};
\fill[qLocal, opacity=0.15] (14.360,-4.700) rectangle ++(0.2,0.2);
\fill[qLocal, opacity=0.34] (14.560,-4.700) rectangle ++(0.2,0.2);
\fill[qLocal, opacity=0.53] (14.760,-4.700) rectangle ++(0.2,0.2);
\fill[qLocal, opacity=0.71] (14.960,-4.700) rectangle ++(0.2,0.2);
\fill[qLocal, opacity=0.90] (15.160,-4.700) rectangle ++(0.2,0.2);
\draw[qLine, line width=0.3pt] (14.360,-4.700) rectangle ++(1.0,0.2);
\node[wd, anchor=base, font=\sffamily\bfseries\fontsize{6.6}{7.5}\selectfont] at (3.448,-5.000) {upper left {\mdseries(\begin{CJK}{UTF8}{gbsn}左上\end{CJK})}};
\node[num, anchor=base] at (3.448,-5.200) {layer 24};
\node[anchor=north west, inner sep=0] at (1.656,-5.280) {\includegraphics[width=3.586cm,height=2.950cm]{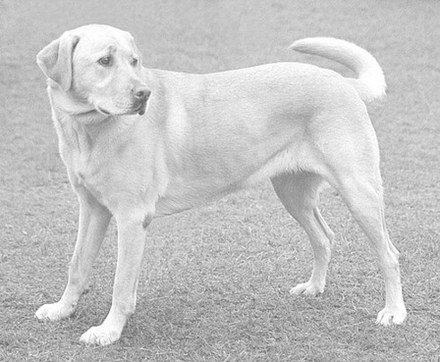}};
\fill[qLocal, opacity=0.53] (1.656,-5.280) rectangle (1.912,-5.526);
\fill[qLocal, opacity=0.62] (2.168,-5.280) rectangle (2.424,-5.526);
\fill[qLocal, opacity=0.70] (1.656,-5.526) rectangle (1.912,-5.772);
\fill[qLocal, opacity=0.61] (1.912,-5.526) rectangle (2.168,-5.772);
\fill[qLocal, opacity=0.90] (1.656,-5.772) rectangle (1.912,-6.017);
\fill[qLocal, opacity=0.44] (1.912,-5.772) rectangle (2.168,-6.017);
\fill[qLocal, opacity=0.43] (1.656,-6.017) rectangle (1.912,-6.263);
\fill[qLocal, opacity=0.41] (1.656,-6.263) rectangle (1.912,-6.509);
\draw[qLine, line width=0.45pt] (1.656,-5.280) rectangle (5.241,-8.230);
\node[wd, anchor=base, font=\sffamily\bfseries\fontsize{6.6}{7.5}\selectfont] at (6.866,-5.000) {top right corner {\mdseries(\begin{CJK}{UTF8}{gbsn}右上角\end{CJK})}};
\node[num, anchor=base] at (6.866,-5.200) {layer 20};
\node[anchor=north west, inner sep=0] at (5.964,-5.280) {\includegraphics[width=1.804cm,height=2.950cm]{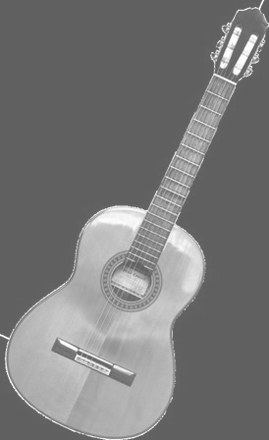}};
\fill[qLocal, opacity=0.90] (7.367,-5.280) rectangle (7.568,-5.491);
\fill[qLocal, opacity=0.73] (7.568,-5.280) rectangle (7.768,-5.491);
\fill[qLocal, opacity=0.34] (7.167,-5.491) rectangle (7.367,-5.701);
\fill[qLocal, opacity=0.75] (7.167,-5.701) rectangle (7.367,-5.912);
\fill[qLocal, opacity=0.25] (6.365,-6.123) rectangle (6.566,-6.334);
\fill[qLocal, opacity=0.51] (7.568,-7.809) rectangle (7.768,-8.019);
\draw[qLine, line width=0.45pt] (5.964,-5.280) rectangle (7.768,-8.230);
\node[wd, anchor=base, font=\sffamily\bfseries\fontsize{6.6}{7.5}\selectfont] at (9.956,-5.000) {bottom right corner {\mdseries(\begin{CJK}{UTF8}{gbsn}右下角\end{CJK})}};
\node[num, anchor=base] at (9.956,-5.200) {layer 24};
\node[anchor=north west, inner sep=0] at (8.491,-5.280) {\includegraphics[width=2.930cm,height=2.950cm]{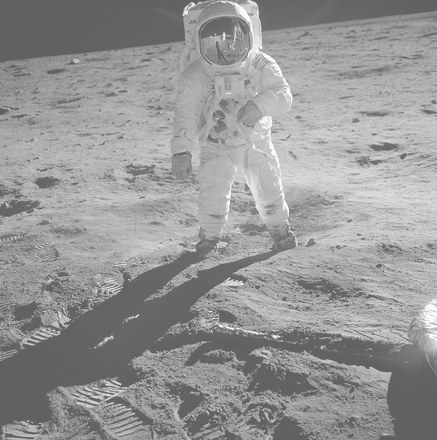}};
\fill[qLocal, opacity=0.54] (11.212,-6.966) rectangle (11.421,-7.176);
\fill[qLocal, opacity=0.90] (11.003,-7.176) rectangle (11.212,-7.387);
\fill[qLocal, opacity=0.50] (11.212,-7.176) rectangle (11.421,-7.387);
\fill[qLocal, opacity=0.87] (9.538,-7.387) rectangle (9.747,-7.598);
\fill[qLocal, opacity=0.36] (10.793,-7.387) rectangle (11.003,-7.598);
\fill[qLocal, opacity=0.74] (11.003,-7.387) rectangle (11.212,-7.598);
\fill[qLocal, opacity=0.36] (9.328,-7.598) rectangle (9.538,-7.809);
\fill[qLocal, opacity=0.56] (9.538,-7.598) rectangle (9.747,-7.809);
\fill[qLocal, opacity=0.36] (11.003,-7.598) rectangle (11.212,-7.809);
\fill[qLocal, opacity=0.47] (11.003,-7.809) rectangle (11.212,-8.019);
\fill[qLocal, opacity=0.55] (11.003,-8.019) rectangle (11.212,-8.230);
\draw[qLine, line width=0.45pt] (8.491,-5.280) rectangle (11.421,-8.230);
\node[wd, anchor=base, font=\sffamily\bfseries\fontsize{6.6}{7.5}\selectfont] at (13.838,-5.000) {top {\mdseries(\begin{CJK}{UTF8}{gbsn}顶部\end{CJK})}};
\node[num, anchor=base] at (13.838,-5.200) {layer 26};
\node[anchor=north west, inner sep=0] at (11.871,-5.280) {\includegraphics[width=3.933cm,height=2.950cm]{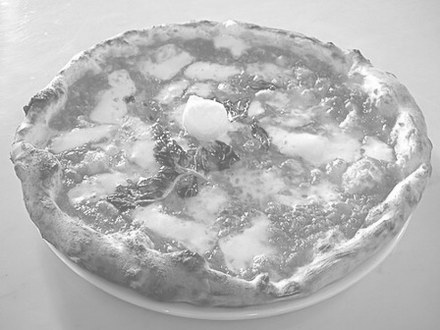}};
\fill[qLocal, opacity=0.33] (12.995,-5.280) rectangle (13.276,-5.575);
\fill[qLocal, opacity=0.90] (13.276,-5.280) rectangle (13.557,-5.575);
\fill[qLocal, opacity=0.72] (13.557,-5.280) rectangle (13.838,-5.575);
\fill[qLocal, opacity=0.48] (12.714,-5.575) rectangle (12.995,-5.870);
\fill[qLocal, opacity=0.40] (13.557,-5.575) rectangle (13.838,-5.870);
\draw[qLine, line width=0.45pt] (11.871,-5.280) rectangle (15.804,-8.230);
\node[card, anchor=north west, minimum width=17.460cm, minimum height=4.130cm] at (0,-8.600) {};
\node[ttl] at (0.2,-8.970) {Parts and surroundings};
\node[pill, fill=qInk, anchor=base east] (pl2) at (17.260,-8.970) {Gemma-3-4B};
\node[num] at (14.310,-8.970) {coefficient $c_b$};
\fill[qLocal, opacity=0.15] (14.360,-9.000) rectangle ++(0.2,0.2);
\fill[qLocal, opacity=0.34] (14.560,-9.000) rectangle ++(0.2,0.2);
\fill[qLocal, opacity=0.53] (14.760,-9.000) rectangle ++(0.2,0.2);
\fill[qLocal, opacity=0.71] (14.960,-9.000) rectangle ++(0.2,0.2);
\fill[qLocal, opacity=0.90] (15.160,-9.000) rectangle ++(0.2,0.2);
\draw[qLine, line width=0.3pt] (14.360,-9.000) rectangle ++(1.0,0.2);
\node[wd, anchor=base, font=\sffamily\bfseries\fontsize{6.6}{7.5}\selectfont] at (1.547,-9.300) {trunk};
\node[num, anchor=base] at (1.547,-9.500) {layer 29};
\node[anchor=north west, inner sep=0] at (0.561,-9.580) {\includegraphics[width=1.971cm,height=2.950cm]{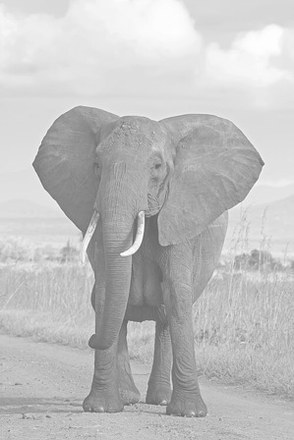}};
\fill[qLocal, opacity=0.43] (1.177,-9.949) rectangle (1.300,-10.133);
\fill[qLocal, opacity=0.46] (1.670,-9.949) rectangle (1.793,-10.133);
\fill[qLocal, opacity=0.48] (1.793,-9.949) rectangle (1.916,-10.133);
\fill[qLocal, opacity=0.54] (1.300,-10.318) rectangle (1.423,-10.502);
\fill[qLocal, opacity=0.36] (1.177,-10.502) rectangle (1.300,-10.686);
\fill[qLocal, opacity=0.43] (1.670,-10.502) rectangle (1.793,-10.686);
\fill[qLocal, opacity=0.45] (1.916,-10.502) rectangle (2.039,-10.686);
\fill[qLocal, opacity=0.39] (1.054,-10.686) rectangle (1.177,-10.871);
\fill[qLocal, opacity=0.64] (1.300,-10.686) rectangle (1.423,-10.871);
\fill[qLocal, opacity=0.82] (1.054,-10.871) rectangle (1.177,-11.055);
\fill[qLocal, opacity=0.84] (1.177,-10.871) rectangle (1.300,-11.055);
\fill[qLocal, opacity=0.45] (1.300,-10.871) rectangle (1.423,-11.055);
\fill[qLocal, opacity=0.65] (1.423,-10.871) rectangle (1.547,-11.055);
\fill[qLocal, opacity=0.88] (1.177,-11.055) rectangle (1.300,-11.239);
\fill[qLocal, opacity=0.62] (1.300,-11.055) rectangle (1.423,-11.239);
\fill[qLocal, opacity=0.89] (1.177,-11.239) rectangle (1.300,-11.424);
\fill[qLocal, opacity=0.68] (1.300,-11.239) rectangle (1.423,-11.424);
\fill[qLocal, opacity=0.49] (1.670,-11.239) rectangle (1.793,-11.424);
\fill[qLocal, opacity=0.47] (1.793,-11.239) rectangle (1.916,-11.424);
\fill[qLocal, opacity=0.46] (1.054,-11.424) rectangle (1.177,-11.608);
\fill[qLocal, opacity=0.76] (1.177,-11.424) rectangle (1.300,-11.608);
\fill[qLocal, opacity=0.90] (1.300,-11.608) rectangle (1.423,-11.793);
\fill[qLocal, opacity=0.52] (1.670,-11.608) rectangle (1.793,-11.793);
\fill[qLocal, opacity=0.65] (1.300,-11.793) rectangle (1.423,-11.977);
\fill[qLocal, opacity=0.55] (1.547,-11.977) rectangle (1.670,-12.161);
\fill[qLocal, opacity=0.46] (1.670,-11.977) rectangle (1.793,-12.161);
\fill[qLocal, opacity=0.88] (1.300,-12.161) rectangle (1.423,-12.346);
\fill[qLocal, opacity=0.83] (1.670,-12.161) rectangle (1.793,-12.346);
\draw[qLine, line width=0.45pt] (0.561,-9.580) rectangle (2.532,-12.530);
\node[wd, anchor=base, font=\sffamily\bfseries\fontsize{6.6}{7.5}\selectfont] at (4.347,-9.300) {ears};
\node[num, anchor=base] at (4.347,-9.500) {layer 29};
\node[anchor=north west, inner sep=0] at (3.361,-9.580) {\includegraphics[width=1.971cm,height=2.950cm]{figs/qual/elephant_g.jpg}};
\fill[qLocal, opacity=0.65] (3.607,-10.318) rectangle (3.731,-10.502);
\fill[qLocal, opacity=0.64] (3.731,-10.318) rectangle (3.854,-10.502);
\fill[qLocal, opacity=0.50] (4.470,-10.318) rectangle (4.593,-10.502);
\fill[qLocal, opacity=0.56] (4.593,-10.318) rectangle (4.716,-10.502);
\fill[qLocal, opacity=0.40] (4.716,-10.318) rectangle (4.839,-10.502);
\fill[qLocal, opacity=0.39] (4.839,-10.318) rectangle (4.963,-10.502);
\fill[qLocal, opacity=0.62] (4.963,-10.318) rectangle (5.086,-10.502);
\fill[qLocal, opacity=0.69] (3.731,-10.502) rectangle (3.854,-10.686);
\fill[qLocal, opacity=0.43] (4.839,-10.502) rectangle (4.963,-10.686);
\fill[qLocal, opacity=0.52] (4.963,-10.502) rectangle (5.086,-10.686);
\fill[qLocal, opacity=0.39] (3.607,-10.686) rectangle (3.731,-10.871);
\fill[qLocal, opacity=0.88] (4.593,-10.686) rectangle (4.716,-10.871);
\fill[qLocal, opacity=0.75] (4.963,-10.686) rectangle (5.086,-10.871);
\fill[qLocal, opacity=0.69] (5.086,-10.686) rectangle (5.209,-10.871);
\fill[qLocal, opacity=0.66] (3.607,-10.871) rectangle (3.731,-11.055);
\fill[qLocal, opacity=0.41] (3.731,-10.871) rectangle (3.854,-11.055);
\fill[qLocal, opacity=0.76] (4.716,-10.871) rectangle (4.839,-11.055);
\fill[qLocal, opacity=0.34] (4.839,-10.871) rectangle (4.963,-11.055);
\fill[qLocal, opacity=0.90] (4.963,-10.871) rectangle (5.086,-11.055);
\fill[qLocal, opacity=0.52] (3.977,-11.239) rectangle (4.100,-11.424);
\draw[qLine, line width=0.45pt] (3.361,-9.580) rectangle (5.332,-12.530);
\node[wd, anchor=base, font=\sffamily\bfseries\fontsize{6.6}{7.5}\selectfont] at (7.147,-9.300) {clouds};
\node[num, anchor=base] at (7.147,-9.500) {layer 29};
\node[anchor=north west, inner sep=0] at (6.161,-9.580) {\includegraphics[width=1.971cm,height=2.950cm]{figs/qual/elephant_g.jpg}};
\fill[qLocal, opacity=0.67] (6.654,-9.580) rectangle (6.777,-9.764);
\fill[qLocal, opacity=0.79] (7.147,-9.580) rectangle (7.270,-9.764);
\fill[qLocal, opacity=0.78] (7.393,-9.580) rectangle (7.516,-9.764);
\fill[qLocal, opacity=0.90] (6.654,-9.764) rectangle (6.777,-9.949);
\fill[qLocal, opacity=0.72] (7.147,-9.764) rectangle (7.270,-9.949);
\fill[qLocal, opacity=0.87] (7.393,-9.764) rectangle (7.516,-9.949);
\fill[qLocal, opacity=0.74] (7.763,-9.764) rectangle (7.886,-9.949);
\fill[qLocal, opacity=0.69] (7.886,-9.764) rectangle (8.009,-9.949);
\draw[qLine, line width=0.45pt] (6.161,-9.580) rectangle (8.132,-12.530);
\node[wd, anchor=base, font=\sffamily\bfseries\fontsize{6.6}{7.5}\selectfont] at (10.738,-9.300) {crust};
\node[num, anchor=base] at (10.738,-9.500) {layer 29};
\node[anchor=north west, inner sep=0] at (8.772,-9.580) {\includegraphics[width=3.933cm,height=2.950cm]{figs/qual/pizza_g.jpg}};
\fill[qLocal, opacity=0.38] (9.509,-9.764) rectangle (9.755,-9.949);
\fill[qLocal, opacity=0.53] (10.001,-9.764) rectangle (10.247,-9.949);
\fill[qLocal, opacity=0.76] (10.493,-9.764) rectangle (10.738,-9.949);
\fill[qLocal, opacity=0.44] (9.509,-9.949) rectangle (9.755,-10.133);
\fill[qLocal, opacity=0.55] (9.755,-9.949) rectangle (10.001,-10.133);
\fill[qLocal, opacity=0.56] (11.230,-9.949) rectangle (11.476,-10.133);
\fill[qLocal, opacity=0.45] (11.476,-9.949) rectangle (11.722,-10.133);
\fill[qLocal, opacity=0.39] (11.722,-9.949) rectangle (11.968,-10.133);
\fill[qLocal, opacity=0.37] (11.968,-9.949) rectangle (12.213,-10.133);
\fill[qLocal, opacity=0.44] (9.018,-10.133) rectangle (9.263,-10.318);
\fill[qLocal, opacity=0.52] (9.263,-10.133) rectangle (9.509,-10.318);
\fill[qLocal, opacity=0.40] (9.509,-10.133) rectangle (9.755,-10.318);
\fill[qLocal, opacity=0.46] (9.755,-10.133) rectangle (10.001,-10.318);
\fill[qLocal, opacity=0.41] (10.984,-10.133) rectangle (11.230,-10.318);
\fill[qLocal, opacity=0.34] (11.722,-10.133) rectangle (11.968,-10.318);
\fill[qLocal, opacity=0.59] (11.968,-10.133) rectangle (12.213,-10.318);
\fill[qLocal, opacity=0.51] (12.213,-10.133) rectangle (12.459,-10.318);
\fill[qLocal, opacity=0.44] (9.018,-10.318) rectangle (9.263,-10.502);
\fill[qLocal, opacity=0.47] (9.263,-10.318) rectangle (9.509,-10.502);
\fill[qLocal, opacity=0.58] (9.755,-10.318) rectangle (10.001,-10.502);
\fill[qLocal, opacity=0.43] (12.213,-10.318) rectangle (12.459,-10.502);
\fill[qLocal, opacity=0.70] (9.018,-10.502) rectangle (9.263,-10.686);
\fill[qLocal, opacity=0.52] (12.213,-10.686) rectangle (12.459,-10.871);
\fill[qLocal, opacity=0.43] (12.459,-10.686) rectangle (12.705,-10.871);
\fill[qLocal, opacity=0.81] (8.772,-10.871) rectangle (9.018,-11.055);
\fill[qLocal, opacity=0.43] (9.018,-10.871) rectangle (9.263,-11.055);
\fill[qLocal, opacity=0.70] (9.018,-11.055) rectangle (9.263,-11.239);
\fill[qLocal, opacity=0.35] (10.738,-11.055) rectangle (10.984,-11.239);
\fill[qLocal, opacity=0.41] (11.476,-11.055) rectangle (11.722,-11.239);
\fill[qLocal, opacity=0.41] (11.968,-11.055) rectangle (12.213,-11.239);
\fill[qLocal, opacity=0.38] (12.213,-11.055) rectangle (12.459,-11.239);
\fill[qLocal, opacity=0.47] (12.459,-11.055) rectangle (12.705,-11.239);
\fill[qLocal, opacity=0.44] (11.230,-11.239) rectangle (11.476,-11.424);
\fill[qLocal, opacity=0.58] (12.213,-11.239) rectangle (12.459,-11.424);
\fill[qLocal, opacity=0.51] (12.459,-11.239) rectangle (12.705,-11.424);
\fill[qLocal, opacity=0.43] (9.018,-11.424) rectangle (9.263,-11.608);
\fill[qLocal, opacity=0.33] (9.263,-11.424) rectangle (9.509,-11.608);
\fill[qLocal, opacity=0.54] (9.018,-11.608) rectangle (9.263,-11.793);
\fill[qLocal, opacity=0.71] (9.263,-11.608) rectangle (9.509,-11.793);
\fill[qLocal, opacity=0.36] (9.755,-11.608) rectangle (10.001,-11.793);
\fill[qLocal, opacity=0.44] (11.476,-11.608) rectangle (11.722,-11.793);
\fill[qLocal, opacity=0.55] (11.968,-11.608) rectangle (12.213,-11.793);
\fill[qLocal, opacity=0.88] (9.509,-11.793) rectangle (9.755,-11.977);
\fill[qLocal, opacity=0.45] (10.001,-11.793) rectangle (10.247,-11.977);
\fill[qLocal, opacity=0.60] (10.247,-11.793) rectangle (10.493,-11.977);
\fill[qLocal, opacity=0.90] (11.476,-11.793) rectangle (11.722,-11.977);
\fill[qLocal, opacity=0.64] (10.001,-11.977) rectangle (10.247,-12.161);
\fill[qLocal, opacity=0.34] (10.984,-11.977) rectangle (11.230,-12.161);
\fill[qLocal, opacity=0.88] (11.230,-11.977) rectangle (11.476,-12.161);
\fill[qLocal, opacity=0.55] (11.476,-11.977) rectangle (11.722,-12.161);
\fill[qLocal, opacity=0.47] (12.213,-11.977) rectangle (12.459,-12.161);
\fill[qLocal, opacity=0.44] (9.509,-12.161) rectangle (9.755,-12.346);
\fill[qLocal, opacity=0.35] (10.247,-12.161) rectangle (10.493,-12.346);
\fill[qLocal, opacity=0.77] (10.493,-12.161) rectangle (10.738,-12.346);
\fill[qLocal, opacity=0.44] (10.738,-12.161) rectangle (10.984,-12.346);
\fill[qLocal, opacity=0.41] (10.984,-12.161) rectangle (11.230,-12.346);
\fill[qLocal, opacity=0.33] (9.263,-12.346) rectangle (9.509,-12.530);
\draw[qLine, line width=0.45pt] (8.772,-9.580) rectangle (12.705,-12.530);
\node[wd, anchor=base, font=\sffamily\bfseries\fontsize{6.6}{7.5}\selectfont] at (15.122,-9.300) {leafy};
\node[num, anchor=base] at (15.122,-9.500) {layer 29};
\node[anchor=north west, inner sep=0] at (13.155,-9.580) {\includegraphics[width=3.933cm,height=2.950cm]{figs/qual/pizza_g.jpg}};
\fill[qLocal, opacity=0.68] (15.122,-10.318) rectangle (15.368,-10.502);
\fill[qLocal, opacity=0.46] (15.368,-10.318) rectangle (15.613,-10.502);
\fill[qLocal, opacity=0.80] (15.122,-10.502) rectangle (15.368,-10.686);
\fill[qLocal, opacity=0.90] (14.384,-10.686) rectangle (14.630,-10.871);
\fill[qLocal, opacity=0.66] (14.630,-10.871) rectangle (14.876,-11.055);
\fill[qLocal, opacity=0.63] (14.876,-10.871) rectangle (15.122,-11.055);
\fill[qLocal, opacity=0.57] (15.122,-10.871) rectangle (15.368,-11.055);
\fill[qLocal, opacity=0.37] (14.630,-11.055) rectangle (14.876,-11.239);
\fill[qLocal, opacity=0.61] (14.138,-11.239) rectangle (14.384,-11.424);
\fill[qLocal, opacity=0.75] (14.384,-11.239) rectangle (14.630,-11.424);
\draw[qLine, line width=0.45pt] (13.155,-9.580) rectangle (17.088,-12.530);
\node[card, anchor=north west, minimum width=17.460cm, minimum height=4.130cm] at (0,-12.900) {};
\node[ttl] at (0.2,-13.270) {Knowledge beyond the pixels};
\node[pill, fill=qInk, anchor=base east] (pl3) at (17.260,-13.270) {Gemma-3-4B};
\node[num] at (14.310,-13.270) {coefficient $c_b$};
\fill[qLocal, opacity=0.15] (14.360,-13.300) rectangle ++(0.2,0.2);
\fill[qLocal, opacity=0.34] (14.560,-13.300) rectangle ++(0.2,0.2);
\fill[qLocal, opacity=0.53] (14.760,-13.300) rectangle ++(0.2,0.2);
\fill[qLocal, opacity=0.71] (14.960,-13.300) rectangle ++(0.2,0.2);
\fill[qLocal, opacity=0.90] (15.160,-13.300) rectangle ++(0.2,0.2);
\draw[qLine, line width=0.3pt] (14.360,-13.300) rectangle ++(1.0,0.2);
\node[wd, anchor=base, font=\sffamily\bfseries\fontsize{6.6}{7.5}\selectfont] at (1.908,-13.600) {Tanzania};
\node[num, anchor=base] at (1.908,-13.800) {layer 25};
\node[anchor=north west, inner sep=0] at (0.922,-13.880) {\includegraphics[width=1.971cm,height=2.950cm]{figs/qual/elephant_g.jpg}};
\fill[qLocal, opacity=0.48] (2.770,-14.617) rectangle (2.893,-14.802);
\fill[qLocal, opacity=0.29] (0.922,-14.802) rectangle (1.046,-14.986);
\fill[qLocal, opacity=0.74] (1.046,-14.802) rectangle (1.169,-14.986);
\fill[qLocal, opacity=0.80] (0.922,-14.986) rectangle (1.046,-15.171);
\fill[qLocal, opacity=0.71] (0.922,-15.355) rectangle (1.046,-15.539);
\fill[qLocal, opacity=0.66] (1.046,-15.355) rectangle (1.169,-15.539);
\fill[qLocal, opacity=0.89] (1.292,-15.355) rectangle (1.415,-15.539);
\fill[qLocal, opacity=0.68] (2.770,-15.355) rectangle (2.893,-15.539);
\fill[qLocal, opacity=0.62] (1.046,-15.539) rectangle (1.169,-15.724);
\fill[qLocal, opacity=0.63] (2.770,-15.724) rectangle (2.893,-15.908);
\fill[qLocal, opacity=0.61] (2.524,-15.908) rectangle (2.647,-16.093);
\fill[qLocal, opacity=0.90] (0.922,-16.461) rectangle (1.046,-16.646);
\fill[qLocal, opacity=0.74] (1.415,-16.646) rectangle (1.538,-16.830);
\draw[qLine, line width=0.45pt] (0.922,-13.880) rectangle (2.893,-16.830);
\node[wd, anchor=base, font=\sffamily\bfseries\fontsize{6.6}{7.5}\selectfont] at (4.998,-13.600) {NASA};
\node[num, anchor=base] at (4.998,-13.800) {layer 27};
\node[anchor=north west, inner sep=0] at (3.533,-13.880) {\includegraphics[width=2.930cm,height=2.950cm]{figs/qual/moon_landing_g.jpg}};
\fill[qLocal, opacity=0.60] (3.533,-14.064) rectangle (3.716,-14.249);
\fill[qLocal, opacity=0.84] (3.899,-14.064) rectangle (4.082,-14.249);
\fill[qLocal, opacity=0.39] (6.280,-14.064) rectangle (6.463,-14.249);
\fill[qLocal, opacity=0.40] (3.899,-14.249) rectangle (4.082,-14.433);
\fill[qLocal, opacity=0.42] (5.547,-14.249) rectangle (5.730,-14.433);
\fill[qLocal, opacity=0.48] (6.097,-14.249) rectangle (6.280,-14.433);
\fill[qLocal, opacity=0.43] (3.716,-14.433) rectangle (3.899,-14.617);
\fill[qLocal, opacity=0.90] (3.899,-14.433) rectangle (4.082,-14.617);
\fill[qLocal, opacity=0.35] (4.082,-14.433) rectangle (4.265,-14.617);
\fill[qLocal, opacity=0.41] (4.998,-14.433) rectangle (5.181,-14.617);
\fill[qLocal, opacity=0.39] (6.280,-14.433) rectangle (6.463,-14.617);
\fill[qLocal, opacity=0.45] (3.716,-14.617) rectangle (3.899,-14.802);
\fill[qLocal, opacity=0.46] (4.998,-14.617) rectangle (5.181,-14.802);
\fill[qLocal, opacity=0.57] (5.913,-14.617) rectangle (6.097,-14.802);
\fill[qLocal, opacity=0.37] (4.082,-14.802) rectangle (4.265,-14.986);
\fill[qLocal, opacity=0.44] (4.449,-14.802) rectangle (4.632,-14.986);
\fill[qLocal, opacity=0.40] (4.632,-14.802) rectangle (4.815,-14.986);
\fill[qLocal, opacity=0.42] (5.730,-14.802) rectangle (5.913,-14.986);
\fill[qLocal, opacity=0.59] (6.280,-14.802) rectangle (6.463,-14.986);
\fill[qLocal, opacity=0.46] (3.533,-14.986) rectangle (3.716,-15.171);
\fill[qLocal, opacity=0.59] (6.097,-14.986) rectangle (6.280,-15.171);
\fill[qLocal, opacity=0.36] (3.533,-15.171) rectangle (3.716,-15.355);
\fill[qLocal, opacity=0.39] (3.716,-15.171) rectangle (3.899,-15.355);
\fill[qLocal, opacity=0.45] (4.082,-15.355) rectangle (4.265,-15.539);
\fill[qLocal, opacity=0.40] (6.280,-15.355) rectangle (6.463,-15.539);
\fill[qLocal, opacity=0.48] (3.533,-15.539) rectangle (3.716,-15.724);
\fill[qLocal, opacity=0.31] (5.913,-15.539) rectangle (6.097,-15.724);
\fill[qLocal, opacity=0.78] (6.280,-15.539) rectangle (6.463,-15.724);
\fill[qLocal, opacity=0.42] (3.716,-15.724) rectangle (3.899,-15.908);
\fill[qLocal, opacity=0.82] (3.899,-15.724) rectangle (4.082,-15.908);
\fill[qLocal, opacity=0.53] (5.181,-15.908) rectangle (5.364,-16.093);
\fill[qLocal, opacity=0.33] (6.097,-15.908) rectangle (6.280,-16.093);
\fill[qLocal, opacity=0.43] (4.449,-16.093) rectangle (4.632,-16.277);
\fill[qLocal, opacity=0.40] (4.632,-16.093) rectangle (4.815,-16.277);
\fill[qLocal, opacity=0.62] (5.730,-16.093) rectangle (5.913,-16.277);
\fill[qLocal, opacity=0.36] (4.082,-16.277) rectangle (4.265,-16.461);
\fill[qLocal, opacity=0.34] (5.181,-16.277) rectangle (5.364,-16.461);
\fill[qLocal, opacity=0.38] (5.730,-16.277) rectangle (5.913,-16.461);
\fill[qLocal, opacity=0.39] (3.533,-16.461) rectangle (3.716,-16.646);
\fill[qLocal, opacity=0.47] (6.280,-16.461) rectangle (6.463,-16.646);
\draw[qLine, line width=0.45pt] (3.533,-13.880) rectangle (6.463,-16.830);
\node[wd, anchor=base, font=\sffamily\bfseries\fontsize{6.6}{7.5}\selectfont] at (8.088,-13.600) {Albert};
\node[num, anchor=base] at (8.088,-13.800) {layer 33};
\node[anchor=north west, inner sep=0] at (6.982,-13.880) {\includegraphics[width=2.213cm,height=2.950cm]{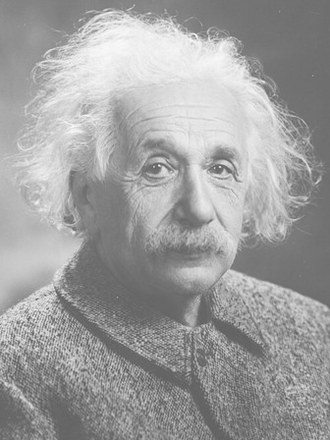}};
\fill[qLocal, opacity=0.45] (6.982,-13.880) rectangle (7.120,-14.064);
\fill[qLocal, opacity=0.49] (8.641,-14.064) rectangle (8.779,-14.249);
\fill[qLocal, opacity=0.51] (8.779,-14.064) rectangle (8.917,-14.249);
\fill[qLocal, opacity=0.35] (8.917,-14.064) rectangle (9.056,-14.249);
\fill[qLocal, opacity=0.82] (8.226,-14.249) rectangle (8.364,-14.433);
\fill[qLocal, opacity=0.84] (8.779,-14.249) rectangle (8.917,-14.433);
\fill[qLocal, opacity=0.57] (8.917,-14.249) rectangle (9.056,-14.433);
\fill[qLocal, opacity=0.86] (7.673,-14.433) rectangle (7.811,-14.617);
\fill[qLocal, opacity=0.76] (8.364,-14.433) rectangle (8.503,-14.617);
\fill[qLocal, opacity=0.37] (8.503,-14.433) rectangle (8.641,-14.617);
\fill[qLocal, opacity=0.61] (8.917,-14.433) rectangle (9.056,-14.617);
\fill[qLocal, opacity=0.65] (7.673,-14.617) rectangle (7.811,-14.802);
\fill[qLocal, opacity=0.37] (7.811,-14.617) rectangle (7.950,-14.802);
\fill[qLocal, opacity=0.72] (8.364,-14.617) rectangle (8.503,-14.802);
\fill[qLocal, opacity=0.34] (7.535,-14.802) rectangle (7.673,-14.986);
\fill[qLocal, opacity=0.29] (7.673,-14.802) rectangle (7.811,-14.986);
\fill[qLocal, opacity=0.75] (8.364,-14.802) rectangle (8.503,-14.986);
\fill[qLocal, opacity=0.82] (8.641,-14.802) rectangle (8.779,-14.986);
\fill[qLocal, opacity=0.62] (7.673,-14.986) rectangle (7.811,-15.171);
\fill[qLocal, opacity=0.59] (7.673,-15.171) rectangle (7.811,-15.355);
\fill[qLocal, opacity=0.70] (7.811,-15.171) rectangle (7.950,-15.355);
\fill[qLocal, opacity=0.64] (8.503,-15.171) rectangle (8.641,-15.355);
\fill[qLocal, opacity=0.64] (7.535,-15.355) rectangle (7.673,-15.539);
\fill[qLocal, opacity=0.77] (7.673,-15.355) rectangle (7.811,-15.539);
\fill[qLocal, opacity=0.80] (8.503,-15.355) rectangle (8.641,-15.539);
\fill[qLocal, opacity=0.85] (7.811,-15.539) rectangle (7.950,-15.724);
\fill[qLocal, opacity=0.43] (7.950,-15.724) rectangle (8.088,-15.908);
\fill[qLocal, opacity=0.40] (8.364,-15.724) rectangle (8.503,-15.908);
\fill[qLocal, opacity=0.42] (9.056,-15.724) rectangle (9.194,-15.908);
\fill[qLocal, opacity=0.28] (8.088,-15.908) rectangle (8.226,-16.093);
\fill[qLocal, opacity=0.90] (8.779,-16.093) rectangle (8.917,-16.277);
\fill[qLocal, opacity=0.86] (7.258,-16.277) rectangle (7.396,-16.461);
\fill[qLocal, opacity=0.81] (7.396,-16.277) rectangle (7.535,-16.461);
\fill[qLocal, opacity=0.86] (7.811,-16.277) rectangle (7.950,-16.461);
\fill[qLocal, opacity=0.78] (7.950,-16.277) rectangle (8.088,-16.461);
\fill[qLocal, opacity=0.33] (8.503,-16.277) rectangle (8.641,-16.461);
\fill[qLocal, opacity=0.40] (8.641,-16.461) rectangle (8.779,-16.646);
\fill[qLocal, opacity=0.34] (8.779,-16.461) rectangle (8.917,-16.646);
\fill[qLocal, opacity=0.83] (7.258,-16.646) rectangle (7.396,-16.830);
\fill[qLocal, opacity=0.76] (8.917,-16.646) rectangle (9.056,-16.830);
\draw[qLine, line width=0.45pt] (6.982,-13.880) rectangle (9.194,-16.830);
\node[wd, anchor=base, font=\sffamily\bfseries\fontsize{6.6}{7.5}\selectfont] at (10.888,-13.600) {Champ};
\node[num, anchor=base] at (10.888,-13.800) {layer 33};
\node[anchor=north west, inner sep=0] at (10.090,-13.880) {\includegraphics[width=1.596cm,height=2.950cm]{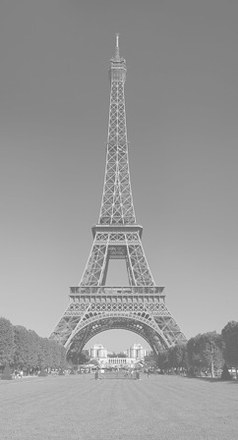}};
\fill[qLocal, opacity=0.86] (11.586,-14.986) rectangle (11.686,-15.171);
\fill[qLocal, opacity=0.90] (10.090,-15.171) rectangle (10.190,-15.355);
\fill[qLocal, opacity=0.73] (11.586,-15.171) rectangle (11.686,-15.355);
\fill[qLocal, opacity=0.33] (11.586,-15.539) rectangle (11.686,-15.724);
\fill[qLocal, opacity=0.76] (10.190,-15.724) rectangle (10.289,-15.908);
\fill[qLocal, opacity=0.76] (11.287,-15.908) rectangle (11.386,-16.093);
\fill[qLocal, opacity=0.64] (11.486,-15.908) rectangle (11.586,-16.093);
\fill[qLocal, opacity=0.77] (11.586,-15.908) rectangle (11.686,-16.093);
\fill[qLocal, opacity=0.36] (11.586,-16.093) rectangle (11.686,-16.277);
\fill[qLocal, opacity=0.90] (10.489,-16.277) rectangle (10.589,-16.461);
\fill[qLocal, opacity=0.77] (10.788,-16.277) rectangle (10.888,-16.461);
\fill[qLocal, opacity=0.63] (10.888,-16.277) rectangle (10.988,-16.461);
\fill[qLocal, opacity=0.89] (10.788,-16.646) rectangle (10.888,-16.830);
\draw[qLine, line width=0.45pt] (10.090,-13.880) rectangle (11.686,-16.830);
\node[wd, anchor=base, font=\sffamily\bfseries\fontsize{6.6}{7.5}\selectfont] at (14.620,-13.600) {gladi};
\node[num, anchor=base] at (14.620,-13.800) {layer 25};
\node[anchor=north west, inner sep=0] at (12.513,-13.880) {\includegraphics[width=4.214cm,height=2.950cm]{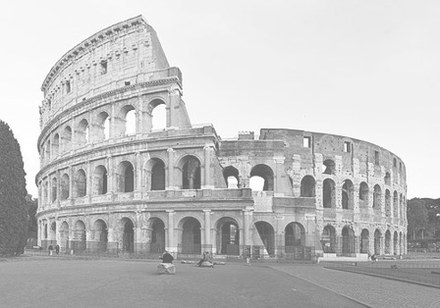}};
\fill[qLocal, opacity=0.62] (14.093,-13.880) rectangle (14.357,-14.064);
\fill[qLocal, opacity=0.58] (14.357,-13.880) rectangle (14.620,-14.064);
\fill[qLocal, opacity=0.76] (15.147,-13.880) rectangle (15.410,-14.064);
\fill[qLocal, opacity=0.90] (12.776,-14.064) rectangle (13.040,-14.249);
\fill[qLocal, opacity=0.80] (13.040,-14.064) rectangle (13.303,-14.249);
\fill[qLocal, opacity=0.57] (14.357,-14.064) rectangle (14.620,-14.249);
\fill[qLocal, opacity=0.82] (15.147,-14.064) rectangle (15.410,-14.249);
\fill[qLocal, opacity=0.52] (14.093,-14.617) rectangle (14.357,-14.802);
\fill[qLocal, opacity=0.81] (13.303,-14.802) rectangle (13.566,-14.986);
\fill[qLocal, opacity=0.84] (15.937,-14.986) rectangle (16.200,-15.171);
\fill[qLocal, opacity=0.40] (16.200,-14.986) rectangle (16.464,-15.171);
\fill[qLocal, opacity=0.46] (13.040,-15.171) rectangle (13.303,-15.355);
\fill[qLocal, opacity=0.57] (13.303,-15.171) rectangle (13.566,-15.355);
\fill[qLocal, opacity=0.71] (15.410,-15.171) rectangle (15.674,-15.355);
\fill[qLocal, opacity=0.76] (15.410,-15.355) rectangle (15.674,-15.539);
\fill[qLocal, opacity=0.87] (15.674,-15.355) rectangle (15.937,-15.539);
\fill[qLocal, opacity=0.43] (13.303,-15.539) rectangle (13.566,-15.724);
\fill[qLocal, opacity=0.36] (15.937,-15.539) rectangle (16.200,-15.724);
\fill[qLocal, opacity=0.43] (15.674,-15.724) rectangle (15.937,-15.908);
\fill[qLocal, opacity=0.47] (14.620,-16.093) rectangle (14.883,-16.277);
\fill[qLocal, opacity=0.68] (12.776,-16.277) rectangle (13.040,-16.461);
\fill[qLocal, opacity=0.53] (13.040,-16.461) rectangle (13.303,-16.646);
\draw[qLine, line width=0.45pt] (12.513,-13.880) rectangle (16.727,-16.830);
\end{tikzpicture}